\documentclass{article}
\usepackage[T1]{fontenc}
\usepackage{iclr2027_conference,times}
\iclrfinalcopy
\usepackage{amsmath,amsfonts,bm}

\def\eqref#1{equation~\ref{#1}}
\def\1{\bm{1}}

\DeclareMathAlphabet{\mathsfit}{\encodingdefault}{\sfdefault}{m}{sl}
\SetMathAlphabet{\mathsfit}{bold}{\encodingdefault}{\sfdefault}{bx}{n}

\usepackage{booktabs}
\usepackage{graphicx}
\usepackage{amsmath,amssymb,amsthm}
\usepackage{xcolor}
\usepackage{float}
\usepackage{enumitem}
\setlist{nosep,leftmargin=1.4em}
\usepackage[hidelinks]{hyperref}
\hypersetup{pdfauthor={Jungwon Choi}}
\usepackage{url}
\usepackage[capitalize,noabbrev]{cleveref}
\newtheorem{proposition}{Proposition}

\newcommand{\BatAvgFprBu}{16.6}
\newcommand{\BatAvgWbeAll}{18.5}

\newcommand{\BestBaselineAvgWbeAll}{19.8}

\newcommand{\HypCiHeld}{4}
\newcommand{\HypCiTotal}{6}

\newcommand{\HypRegisteredTotal}{8}

\newcommand{\LtaTenAvgFprBu}{7.1}
\newcommand{\LtaTenAvgWbeAll}{17.3}

\newcommand{\MvPcAucRawClean}{98.6}

\newcommand{\MvRnAucRawClean}{95.4}

\newcommand{\MvWrnAucRawClean}{97.0}

\newcommand{\ViPcAucRawClean}{90.9}

\newcommand{\ViRnAucRawClean}{88.7}

\newcommand{\ViWrnAucRawClean}{88.1}

\newcommand{\CatsAutovi}{6}
\newcommand{\CatsBtad}{3}
\newcommand{\CatsLoco}{5}
\newcommand{\ConfAucDarkPcstd}{83.7}

\newcommand{\ConfAucPcstd}{88.2}
\newcommand{\ConfAucRnOneEight}{78.8}
\newcommand{\ConfAucWrnFiveZero}{83.5}

\newcommand{\ConfAutoviCtaWbe}{34.7}

\newcommand{\ConfAutoviFixedWbe}{31.9}

\newcommand{\ConfAutoviOracleWbe}{36.9}

\newcommand{\ConfBatFprBn}{6.1}
\newcommand{\ConfBatFprBu}{8.9}

\newcommand{\ConfBatWbe}{29.2}

\newcommand{\ConfBoundedWbe}{32.2}

\newcommand{\ConfBtadCtaWbe}{14.9}

\newcommand{\ConfBtadFixedWbe}{25.3}

\newcommand{\ConfCategories}{14}

\newcommand{\ConfCtaFnrB}{52.7}
\newcommand{\ConfCtaFnrBn}{52.7}

\newcommand{\ConfCtaFnrCx}{46.8}

\newcommand{\ConfCtaFprB}{3.7}
\newcommand{\ConfCtaFprBn}{3.1}
\newcommand{\ConfCtaFprBu}{4.9}

\newcommand{\ConfCtaFprContrastHi}{2.7}
\newcommand{\ConfCtaFprContrastLo}{2.1}

\newcommand{\ConfCtaOracleWbeMaxGap}{2.1}

\newcommand{\ConfCtaRise}{1.7}
\newcommand{\ConfCtaWbe}{28.9}

\newcommand{\ConfFixedFnrA}{43.3}
\newcommand{\ConfFixedFnrB}{33.7}

\newcommand{\ConfFixedFprB}{28.4}
\newcommand{\ConfFixedFprBn}{21.7}

\newcommand{\ConfFixedWbe}{31.0}

\newcommand{\ConfLocoCtaWbe}{30.8}

\newcommand{\ConfLocoFixedWbe}{34.3}

\newcommand{\ConfOracleFnrB}{52.3}
\newcommand{\ConfOracleFnrBn}{47.5}

\newcommand{\ConfOracleFprB}{5.2}
\newcommand{\ConfOracleFprBn}{5.9}

\newcommand{\ConfOracleFprContrastHi}{7.0}
\newcommand{\ConfOracleFprContrastLo}{5.7}

\newcommand{\ConfOracleWbe}{28.8}

\newcommand{\ConfQuantFnrC}{84.1}
\newcommand{\ConfQuantFnrCx}{91.8}

\newcommand{\ConfQuantRise}{38.5}

\newcommand{\ConfTailRise}{3.5}

\newcommand{\ConfTailWbe}{29.6}

\newcommand{\DevBatFprBu}{17.4}

\newcommand{\DevBatWbe}{19.1}

\newcommand{\DevCtaFprBu}{7.4}

\newcommand{\DevCtaWbe}{17.5}

\newcommand{\DevFixedWbe}{24.2}

\newcommand{\DevQuantFnrCx}{92.5}

\newcommand{\ExCtaFnr}{95.7}
\newcommand{\ExCtaFpr}{0.2}
\newcommand{\ExFixedFnr}{0.0}
\newcommand{\ExFixedFpr}{72.6}
\newcommand{\ExOracleFnr}{78.0}
\newcommand{\ExOracleFpr}{6.6}
\newcommand{\HypCiHeldVTwo}{10}
\newcommand{\HypHeld}{16}

\newcommand{\HypTotal}{18}

\newcommand{\AebadAuditNormalsIllumination}{38}

\newcommand{\AebadCtaFnrBIllumination}{95.6}

\newcommand{\AebadCtaFprBIllumination}{0.5}

\newcommand{\AebadCtaOdBBackground}{8.9}
\newcommand{\AebadCtaOdBIllumination}{6.2}
\newcommand{\AebadCtaOdBView}{13.8}

\newcommand{\AebadFixedFprA}{13.3}

\newcommand{\AebadFixedFprBIllumination}{28.1}

\newcommand{\AebadOracleFnrBIllumination}{87.9}

\newcommand{\AebadOracleFprBIllumination}{5.3}

\newcommand{\AebadOtherOdHiBackground}{16.0}
\newcommand{\AebadOtherOdHiIllumination}{4.7}
\newcommand{\AebadOtherOdHiView}{14.1}
\newcommand{\AebadOtherOdLoBackground}{2.1}
\newcommand{\AebadOtherOdLoIllumination}{0.8}
\newcommand{\AebadOtherOdLoView}{3.0}

\newcommand{\AebadPoolRatioBackground}{1.06}
\newcommand{\AebadPoolRatioIllumination}{0.75}
\newcommand{\AebadPoolRatioView}{0.72}

\newcommand{\RealAucCross}{57.0}

\newcommand{\RealAucIn}{71.8}

\newcommand{\RealBaseRatio}{1.26}
\newcommand{\RealBaseRatioPcstd}{1.32}
\newcommand{\RealBaseRatioRnOneEight}{1.23}
\newcommand{\RealBaseRatioWrnFiveZero}{1.22}
\newcommand{\RealBaseTranslateFpr}{9.1}

\newcommand{\RealBatFprB}{70.2}

\newcommand{\RealBoundedFprB}{66.2}

\newcommand{\RealBoundedOd}{61.6}

\newcommand{\RealCategories}{10}
\newcommand{\RealCompFprCost}{2.2}
\newcommand{\RealCompRiseGain}{1.3}

\newcommand{\RealCtaFnrB}{70.0}

\newcommand{\RealCtaFprA}{9.1}
\newcommand{\RealCtaFprB}{23.2}
\newcommand{\RealCtaFprBCatHi}{53.5}
\newcommand{\RealCtaFprBCatLo}{1.3}

\newcommand{\RealCtaOd}{21.5}
\newcommand{\RealCtaOdA}{9.2}

\newcommand{\RealCtaRise}{3.5}
\newcommand{\RealCtaWbe}{46.8}

\newcommand{\RealExcludedImages}{2{,}945}

\newcommand{\RealFixedFnrB}{9.3}

\newcommand{\RealFixedFprA}{8.7}
\newcommand{\RealFixedFprB}{86.6}
\newcommand{\RealFixedFprBLarge}{97.2}

\newcommand{\RealFixedOd}{81.0}

\newcommand{\RealHalfOd}{10.2}

\newcommand{\RealHypCiHeld}{16}

\newcommand{\RealHypTotal}{27}

\newcommand{\RealNormalViewShare}{27}

\newcommand{\RealOdCloser}{7}
\newcommand{\RealOdOthers}{14}

\newcommand{\RealOracleFnrB}{89.7}

\newcommand{\RealOracleFprA}{5.2}

\newcommand{\RealOracleWbe}{47.3}

\newcommand{\RealPairSlope}{-0.77}

\newcommand{\RealPairSlopeSq}{-0.72}

\newcommand{\RealPoolRatioHi}{1.97}
\newcommand{\RealPoolRatioLo}{0.68}
\newcommand{\RealPoolRatioMedianPcstd}{0.89}
\newcommand{\RealPoolRatioMedianRnOneEight}{1.14}
\newcommand{\RealPoolRatioMedianWrnFiveZero}{1.17}

\newcommand{\RealPoolRatioPcstd}{1.08}
\newcommand{\RealPoolRatioRnOneEight}{1.30}
\newcommand{\RealPoolRatioWrnFiveZero}{1.28}

\newcommand{\RealPoolShiftHighPcstd}{15.2}
\newcommand{\RealPoolShiftHighRnOneEight}{9.3}
\newcommand{\RealPoolShiftHighWrnFiveZero}{11.2}

\newcommand{\RealPoolShiftLowPcstd}{14.8}
\newcommand{\RealPoolShiftLowRnOneEight}{7.7}
\newcommand{\RealPoolShiftLowWrnFiveZero}{9.7}
\newcommand{\RealPoolShiftMax}{15}
\newcommand{\RealPoolShiftMin}{8}
\newcommand{\RealPoolTranslateFpr}{15.4}

\newcommand{\RealPoolWider}{56}
\newcommand{\RealPoolWiderPcstd}{40}
\newcommand{\RealPoolWiderRnOneEight}{66}
\newcommand{\RealPoolWiderWrnFiveZero}{62}

\newcommand{\RealQuantFnrCx}{92.2}

\newcommand{\RealQuantOd}{11.4}
\newcommand{\RealQuantOdA}{3.0}

\newcommand{\RealQuantRise}{16.3}

\newcommand{\RealRobustOd}{11.6}

\newcommand{\RealShareLarge}{80}

\newcommand{\RealTailOd}{19.3}

\newcommand{\RealTestImages}{83{,}880}

\newcommand{\RealUnits}{100}

\newcommand{\RealWbeGapMax}{1.9}
\newcommand{\RealWbeHi}{48.3}
\newcommand{\RealWbeLo}{46.8}

\newcommand{\RealAHypHeld}{25}

\newcommand{\RealAHypTotal}{27}

\newcommand{\RealAQuantFnrCx}{91.1}

\newcommand{\RealBHypHeld}{24}

\newcommand{\RealBHypTotal}{27}

\newcommand{\RealBPoolWider}{73}

\newcommand{\TradeCtaFprA}{10.2}
\newcommand{\TradeCtaFprB}{31.5}
\newcommand{\TradeCtaOd}{26.8}
\newcommand{\TradeCtaRise}{4.5}
\newcommand{\TradeCtaRiseC}{1.2}

\newcommand{\TradeCtaSynthRise}{1.6}

\newcommand{\TradeLsaCFprA}{7.7}
\newcommand{\TradeLsaCFprB}{11.7}

\newcommand{\TradeLsaFprA}{6.1}
\newcommand{\TradeLsaFprB}{7.6}
\newcommand{\TradeLsaOd}{11.2}
\newcommand{\TradeLsaRise}{17.0}
\newcommand{\TradeLsaRiseC}{9.4}

\newcommand{\TradeLsaSynthRise}{25.0}

\newcommand{\TradeTotal}{12}

\newcommand{\CapCapAebadFnrIllumination}{87.4}

\newcommand{\CapCapAebadFprIllumination}{6.3}

\newcommand{\CapCapDevFprB}{16.4}
\newcommand{\CapCapDevOd}{15.0}

\newcommand{\CapCapFnrCx}{63.6}

\newcommand{\CapCapOd}{26.5}

\newcommand{\CapCapSynthFprShift}{7.2}

\newcommand{\CapCiHeld}{8}

\newcommand{\CapCtaDevFprB}{14.8}
\newcommand{\CapCtaDevOd}{16.2}

\newcommand{\CapCtaOd}{26.8}

\newcommand{\CapCtaSynthFprShift}{5.2}

\newcommand{\CapTotal}{9}

\newcommand{\WinRealCtaFnrBurstEnd}{67.3}
\newcommand{\WinRealCtaFnrBurstStart}{63.9}
\newcommand{\WinRealCtaFprAtHalf}{86.3}
\newcommand{\WinRealCtaFprAtLate}{76.0}
\newcommand{\WinRealCtaFprBefore}{87.3}
\newcommand{\WinRealCtaFprShiftMax}{23.8}
\newcommand{\WinRealCtaFprShiftMin}{19.9}

\newcommand{\WinRealCtaOnlineFprFourZeroZero}{43.9}

\newcommand{\WinRealCtaWOneTwoEightFprShift}{23.2}

\newcommand{\WinRealCtaWOneTwoEightSd}{0.18}
\newcommand{\WinRealCtaWOneTwoEightSdCx}{0.21}

\newcommand{\WinRealCtaWTwoFiveSixOd}{22.1}

\newcommand{\WinRealCtaWThreeTwoOd}{18.5}
\newcommand{\WinRealCtaWThreeTwoOnline}{25.9}

\newcommand{\WinRealFixedOnlineFprFourZeroZero}{87.1}

\newcommand{\WinRealQuantFnrBurstEnd}{92.2}
\newcommand{\WinRealQuantFnrBurstStart}{76.6}

\newcommand{\WinRealQuantOnlineFprFourZeroZero}{10.3}

\newcommand{\WinRunsReal}{300,000}
\newcommand{\WinRunsSyn}{41,160}
\newcommand{\WinSynCtaFnrBurstEarly}{45.8}
\newcommand{\WinSynCtaFnrBurstEnd}{46.8}
\newcommand{\WinSynCtaFnrBurstStart}{45.3}
\newcommand{\WinSynCtaFprAtHalf}{18.1}
\newcommand{\WinSynCtaFprAtLate}{9.5}
\newcommand{\WinSynCtaFprBefore}{20.0}
\newcommand{\WinSynCtaFprShiftMax}{3.3}
\newcommand{\WinSynCtaFprShiftMin}{2.7}

\newcommand{\WinSynCtaOnlineFprFourZeroZero}{8.2}
\newcommand{\WinSynCtaRiseMax}{3.5}
\newcommand{\WinSynCtaRiseMin}{1.7}

\newcommand{\WinSynCtaWOneTwoEightDelay}{136}

\newcommand{\WinSynCtaWOneTwoEightFprShift}{3.1}

\newcommand{\WinSynCtaWOneTwoEightRise}{1.7}
\newcommand{\WinSynCtaWOneTwoEightSd}{0.15}
\newcommand{\WinSynCtaWOneTwoEightSdCx}{0.23}

\newcommand{\WinSynCtaWTwoFiveSixDelay}{264}

\newcommand{\WinSynCtaWThreeTwoDelay}{40}

\newcommand{\WinSynCtaWThreeTwoOnline}{4.6}
\newcommand{\WinSynCtaWThreeTwoRise}{3.5}
\newcommand{\WinSynCtaWThreeTwoSd}{0.26}
\newcommand{\WinSynCtaWThreeTwoSdCx}{0.47}

\newcommand{\WinSynCtaWSixFourDelay}{72}

\newcommand{\WinSynCtaWbeMax}{29.9}
\newcommand{\WinSynCtaWbeMin}{28.7}

\newcommand{\WinSynFixedOnlineFprFourZeroZero}{21.9}
\newcommand{\WinSynQuantFnrBurstEarly}{84.8}
\newcommand{\WinSynQuantFnrBurstEnd}{91.8}
\newcommand{\WinSynQuantFnrBurstStart}{54.8}

\newcommand{\WinSynQuantOnlineFprFourZeroZero}{3.4}
\newcommand{\WinSynQuantWOneTwoEightDelay}{40}

\newcommand{\WinSynQuantWOneTwoEightSd}{1.04}

\newcommand{\WinSynTailWTwoFiveSixDelay}{248}

\newcommand{\PadAebadAucIllumination}{51.9}
\newcommand{\PadAebadAucSame}{54.1}

\newcommand{\PadAebadCtaFnrIllumination}{99.0}

\newcommand{\PadAebadCtaFprIllumination}{0.0}

\newcommand{\PadAebadOracleFnrIllumination}{82.8}

\newcommand{\PadAebadOracleFprIllumination}{10.5}

\newcommand{\PadRealAucCross}{59.6}
\newcommand{\PadRealAucIn}{72.8}

\newcommand{\PadRealCtaFprB}{10.3}
\newcommand{\PadRealCtaOd}{9.5}
\newcommand{\PadRealCtaRise}{4.8}
\newcommand{\PadRealCtaWbe}{48.1}

\newcommand{\PadRealFixedFnrB}{37.4}

\newcommand{\PadRealFixedFprB}{54.9}

\newcommand{\PadRealFixedWbe}{46.1}

\newcommand{\PadRealOdCloser}{2}
\newcommand{\PadRealOdOthers}{4}

\newcommand{\PadRealOracleWbe}{47.3}

\newcommand{\PadRealQuantOd}{9.7}
\newcommand{\PadRealQuantRise}{12.8}

\newcommand{\PadRealTailRise}{6.0}

\newcommand{\PadSynAucClean}{74.3}

\newcommand{\PadSynCategories}{14}

\newcommand{\PadSynCtaFprBn}{3.1}
\newcommand{\PadSynCtaRise}{1.8}

\newcommand{\PadSynFixedFprBn}{13.0}

\newcommand{\PadSynOracleFprBn}{5.4}

\newcommand{\PadSynQuantRise}{24.3}

\newcommand{\PadSynTailRise}{2.6}

\newcommand{\PadTestBOne}{$+$2.0}

\newcommand{\PadTestsCiHeld}{8}
\newcommand{\PadTestsHeld}{10}
\newcommand{\PadTestsTotal}{11}

\newcommand{\SepPadGapHigh}{+10.6}
\newcommand{\SepPadGapLow}{+1.3}
\newcommand{\SepPadGapMid}{+7.2}
\newcommand{\SepPadOracleFnrHigh}{76.3}

\newcommand{\SepPadShareHigh}{13}

\newcommand{\SepRegCtaOdHigh}{22.8}
\newcommand{\SepRegCtaOdLow}{22.9}
\newcommand{\SepRegCtaOdMid}{16.2}

\newcommand{\SepRegGapHigh}{-0.2}
\newcommand{\SepRegGapLow}{+0.3}
\newcommand{\SepRegGapMid}{+3.7}
\newcommand{\SepRegOracleFnrHigh}{86.2}

\newcommand{\SepRegShareHigh}{8}

\newcommand{\RstConfirmPadPrimaryHeld}{8}

\newcommand{\RstConfirmPadSecondaryHeld}{7}

\newcommand{\RstConfirmPrimaryHeld}{9}

\newcommand{\RstConfirmPrimaryTotal}{10}

\newcommand{\RstConfirmSecondaryTotal}{8}

\newcommand{\RstDevSynCategories}{14}

\newcommand{\RstDevSynCtaRFalseRestart}{0.2}

\newcommand{\RstMpddCtaFnrA}{44.7}
\newcommand{\RstMpddCtaFnrDx}{52.8}

\newcommand{\RstMpddCtaFprA}{1.5}
\newcommand{\RstMpddCtaFprShift}{1.7}

\newcommand{\RstMpddCtaRRealBe}{26.0}
\newcommand{\RstMpddCtaRRealFnr}{47.7}
\newcommand{\RstMpddCtaRRealFpr}{4.6}
\newcommand{\RstMpddCtaRRestartShift}{16.4}
\newcommand{\RstMpddCtaRRise}{4.1}

\newcommand{\RstMpddCtaRSFnrDx}{55.9}

\newcommand{\RstMpddCtaRSFprShift}{2.2}

\newcommand{\RstMpddCtaRSWbe}{28.7}

\newcommand{\RstMpddCtaRealBe}{25.7}
\newcommand{\RstMpddCtaRealFnr}{46.8}
\newcommand{\RstMpddCtaRealFpr}{5.1}

\newcommand{\RstMpddCtaRise}{4.1}

\newcommand{\RstMpddCtaShortRealFpr}{3.8}

\newcommand{\RstMpddCtaShortRise}{4.9}

\newcommand{\RstMpddCtaWbe}{28.3}

\newcommand{\RstMpddFixedFnrA}{34.2}

\newcommand{\RstMpddFixedFprA}{6.1}
\newcommand{\RstMpddFixedFprShift}{15.3}

\newcommand{\RstMpddFixedWbe}{22.5}

\newcommand{\RstMpddOracleFprShift}{3.5}

\newcommand{\RstMpddOracleWbe}{22.8}

\newcommand{\RstMpddPadAucIn}{65.5}

\newcommand{\RstMpddPadCtaRRestartShift}{0.3}

\newcommand{\RstMpddPostCalCell}{$-0.1$ [$-0.5$, $+0.4$]}

\newcommand{\RstMpddPostCalCellCta}{4.4}
\newcommand{\RstMpddPostCalCellCtaRS}{4.3}

\newcommand{\RstMpddQuantRise}{49.7}
\newcommand{\RstMpddQuantWbe}{44.5}
\newcommand{\RstMpddRunsChecked}{23{,}520}

\newcommand{\RstMpddStillRuns}{450}

\newcommand{\RstMpddTailRise}{6.5}

\newcommand{\RstRobAucCross}{60.5}
\newcommand{\RstRobAucIn}{88.0}

\newcommand{\RstRobCells}{33}
\newcommand{\RstRobCellsQuietAuc}{87.7}
\newcommand{\RstRobCellsRSCloser}{16}
\newcommand{\RstRobCellsRSEqual}{12}
\newcommand{\RstRobCellsRSFurther}{5}

\newcommand{\RstRobCellsRestart}{23}
\newcommand{\RstRobCellsRestartAuc}{48.7}
\newcommand{\RstRobCellsScaleAbove}{11}
\newcommand{\RstRobCellsScaleBelow}{12}
\newcommand{\RstRobCellsScaleMax}{2.00}
\newcommand{\RstRobCellsScaleMin}{0.50}
\newcommand{\RstRobChanges}{11}

\newcommand{\RstRobChangesScaleSplit}{2}

\newcommand{\RstRobCtaDelay}{136}

\newcommand{\RstRobCtaFnrDx}{64.3}

\newcommand{\RstRobCtaFprShift}{17.7}
\newcommand{\RstRobCtaOd}{16.7}

\newcommand{\RstRobCtaRDelay}{40}

\newcommand{\RstRobCtaRRealFnr}{58.7}
\newcommand{\RstRobCtaRRealFpr}{24.2}
\newcommand{\RstRobCtaRRestartShift}{71.7}
\newcommand{\RstRobCtaRRise}{3.7}

\newcommand{\RstRobCtaRSFnrDx}{68.1}

\newcommand{\RstRobCtaRSFprShift}{14.0}
\newcommand{\RstRobCtaRSOd}{12.2}

\newcommand{\RstRobCtaRSPreFnrDx}{72.1}

\newcommand{\RstRobCtaRSPreOd}{10.4}

\newcommand{\RstRobCtaRSWbe}{41.7}

\newcommand{\RstRobCtaRealBe}{42.2}
\newcommand{\RstRobCtaRealFnr}{43.1}
\newcommand{\RstRobCtaRealFpr}{37.6}

\newcommand{\RstRobCtaRise}{3.7}

\newcommand{\RstRobCtaShortRealFpr}{21.5}

\newcommand{\RstRobCtaShortRise}{8.4}

\newcommand{\RstRobCtaWbe}{40.1}

\newcommand{\RstRobDiffRFive}{0.1}

\newcommand{\RstRobFirstRestart}{41}

\newcommand{\RstRobFixedFprA}{16.7}
\newcommand{\RstRobFixedFprShift}{79.9}

\newcommand{\RstRobFixedRealBe}{43.2}

\newcommand{\RstRobFixedWbe}{42.9}

\newcommand{\RstRobOracleFprShift}{5.5}

\newcommand{\RstRobOracleWbe}{41.0}

\newcommand{\RstRobPadAucCross}{50.7}

\newcommand{\RstRobPadCtaCalErr}{30.9}

\newcommand{\RstRobPadCtaFnrDx}{48.8}

\newcommand{\RstRobPadCtaFprShift}{35.9}

\newcommand{\RstRobPadCtaRRealFpr}{42.6}

\newcommand{\RstRobPadCtaRSCalErr}{15.9}

\newcommand{\RstRobPadCtaRSFnrDx}{67.1}

\newcommand{\RstRobPadCtaRealFpr}{56.4}

\newcommand{\RstRobPadCtaWbe}{49.8}

\newcommand{\RstRobPadFixedWbe}{45.8}

\newcommand{\RstRobPadOracleWbe}{42.5}

\newcommand{\RstRobPadTailFprShift}{29.0}

\newcommand{\RstRobPostBeB}{$+1.1$ [$+0.6$, $+1.7$]}
\newcommand{\RstRobPostBeBAbs}{1.1}
\newcommand{\RstRobPostBeBCta}{40.4}
\newcommand{\RstRobPostBeBCtaR}{41.5}

\newcommand{\RstRobPostBeDAbs}{0.7}

\newcommand{\RstRobPostCalCell}{$-4.8$ [$-11.5$, $+0.0$]}

\newcommand{\RstRobPostCalCellCta}{15.8}
\newcommand{\RstRobPostCalCellCtaRS}{11.0}
\newcommand{\RstRobPostFprTail}{$+2.6$ [$+0.5$, $+5.5$]}

\newcommand{\RstRobPostWbeRS}{$+1.7$ [$+0.6$, $+2.7$]}

\newcommand{\RstRobQuantRise}{53.6}
\newcommand{\RstRobQuantWbe}{48.8}
\newcommand{\RstRobRunsChecked}{6{,}500}

\newcommand{\RstRobStillRuns}{150}

\newcommand{\RstRobTailFnrDx}{67.2}

\newcommand{\RstRobTailFprShift}{15.1}
\newcommand{\RstRobTailOd}{14.3}

\newcommand{\RstRobTailRise}{8.7}

\title{Adapt to the Light, Not to the Defects:\\Anchored Threshold Recalibration\\for Visual Anomaly Detection}
\author{Jungwon Choi}

\begin{document}
\maketitle
% The official style sets its header in \maketitle; override it for this preprint.
\lhead{Preprint}
\begin{abstract}
Anomaly detectors for visual inspection are benchmarked with threshold-free metrics, but a production line acts on a threshold, which becomes miscalibrated when lighting or exposure drifts. Re-estimating it online from unlabeled scores is unsafe. Any policy that tracks the $(1-\alpha)$ quantile of the score stream misses at least a fraction $1-\alpha/\pi$ of the defects once the defect rate $\pi$ exceeds $\alpha$, whatever the detector. We propose Compensated Tail Anchoring (CTA). CTA moves the threshold with a low quantile of the score stream and lowers that quantile's level by an estimate of the defect fraction, so that it keeps tracking the same quantile of the normal scores. It needs only scores and leaves the detector's ranking untouched. We froze CTA and tested hypotheses registered in advance. Under synthetic appearance shifts on three untouched datasets, \HypHeld\ of \HypTotal\ tests hold in the point estimate: CTA returns the false-positive rate to \ConfCtaFprBn\% (fixed threshold: \ConfFixedFprBn\%), its miss rate rises by \ConfCtaRise\ points at 60--80\% defects, where rolling quantiles miss \ConfQuantFnrCx\%, and its worst-case balanced error matches an oracle recalibrated with labelled normal images. Under real changes of illumination (M2AD: ten object categories, ten lighting configurations), all \RealHypTotal\ tests hold in the point estimate, \RealHypCiHeld\ with an interval that excludes the null: a fixed threshold flags \RealFixedFprB\% of the normal parts and CTA \RealCtaFprB\%, while the miss rate rises from \RealFixedFnrB\% to \RealCtaFnrB\% (labelled oracle: \RealOracleFnrB\%). CTA does not reach the nominal 5\%, because real lighting also widens or narrows the score distribution, and where the detector finds few defects, stream-tracking policies come closer to the oracle. We show that a threshold that is too high can be detected from scores and capped, whereas one that is too low cannot be told from a rise in the defect rate.
\end{abstract}

\section{Introduction}
Unsupervised anomaly detectors such as PatchCore~\citep{roth2022patchcore} are trained on normal images only and are compared on benchmarks such as MVTec AD~\citep{bergmann2019mvtec} and VisA~\citep{zou2022visa} with threshold-free metrics. An inspection line, however, acts on a threshold, usually the $(1-\alpha)$ quantile of the scores of held-out normal images. When lighting or exposure drifts, normal images score higher and false alarms multiply. Re-estimating the threshold online from the recent, unlabeled score stream is the obvious remedy, because it needs neither labels nor retraining.

This remedy confuses two different changes. Scores can drift upward because normal images look different, which calls for a higher threshold. They can also drift upward because defects have become more frequent, for example after an upstream fault, and then the threshold must not move. A policy that tracks an upper quantile of the scores cannot tell the two apart, so it lifts the threshold exactly when inspection matters most (\cref{prop:alarm}).

We instead \emph{anchor} the threshold to the lower tail of the score stream, which appearance moves and defects barely reach. A plain tail anchor still drifts with the defect rate, in a way we characterize exactly (\cref{prop:anchor}). \textbf{Compensated Tail Anchoring (CTA)} removes that drift by lowering the anchor's quantile level according to an estimate of the defect fraction (\cref{prop:cta}). Our contributions are:
\begin{itemize}
\item a detector-independent lower bound on the miss rate of quantile-tracking recalibration;
\item CTA, a label-free, score-only threshold policy, with a bound on the prevalence bias of anchors and a condition under which compensation removes it;
\item three frozen studies on seven datasets and three detectors. An earlier bulk-statistic anchor (BAT) was tested on VisA. CTA was developed on MVTec AD and VisA and then tested, with hypotheses registered in advance, on three untouched datasets under synthetic shifts, where its worst-case balanced error matches that of recalibration with labelled normal images, and on M2AD under real changes of illumination;
\item the limits that the real data expose. Lighting also widens or narrows the score distribution, and CTA corrects only its displacement. A threshold that is too high can be detected from scores and capped, but one that is too low cannot be told from a rise in the defect rate (\cref{prop:confound}), and on weakly separated data the invariance that CTA buys is worth little.
\end{itemize}

\paragraph{Related work.} Test-time adaptation updates models or normalization statistics under shift~\citep{wang2021tent}, including for industrial anomaly segmentation~\citep{costanzino2024ttt4as}, and active variants spend labels~\citep{gui2024atta}. Benchmarks with real variation of lighting, view or background~\citep{cao2025m2ad,zhang2023aebad} measure how much detectors lose under such shifts, and several methods make the detector's representation robust to them~\citep{cao2023adshift,chen2025fico}. Few-shot calibration spends a handful of verified normal images after a shift to correct the features~\citep{han2026sparc}. A concurrent data release provides detector scores on M2AD for an analysis of product-level false-alarm calibration under illumination shift~\citep{zhang2026productlevel}; no manuscript was available to us. We keep the detector frozen and adapt only the threshold, without labels. A change in class priors is label shift, whose classical corrections~\citep{saerens2002adjusting,lipton2018bbse,garg2020labelshift} need class-conditional information that unsupervised detectors lack. \citet{perini2023contamination} estimate the contamination of a training set to set a threshold, and \citet{bashari2025robust} show that contaminated reference data make conformal outlier detection~\citep{bates2023conformal} conservative. We address the online counterpart, in which appearance and contamination change together.

\section{Why score-stream recalibration fails}
A frozen detector assigns each image $x$ a score $s(x)$. Our detectors are PatchCore-style: $s(x)=\max_j d_j(x)$, where $d_1(x),\dots,d_P(x)$ are the distances of the image's patch features to a memory bank of normal patches. The source threshold $\tau_0$ is the $(1-\alpha)$ quantile of $s$ on normal calibration images. At deployment, items arrive from $(1-\pi_t)P_0^{g_t}+\pi_tP_1^{g_t}$, with appearance $g_t$ and defect prevalence $\pi_t$. A policy outputs $\tau_t$ from $x_1,\dots,x_{t-1}$ only (no labels, change times or prevalence) and classifies $x_t$ before adapting to it.

\begin{proposition}[Alarm-rate control absorbs prevalence]\label{prop:alarm}
Let $F_0,F_1$ be the score distributions of normal and defective items and $G=(1-\pi)F_0+\pi F_1$. Every $\tau$ with $G(\tau)=1-\alpha$, such as the limit of a rolling $(1-\alpha)$ quantile, has (i) false-negative rate $F_1(\tau)\ge 1-\alpha/\pi$ for $\pi>\alpha$, and (ii) false-positive rate $1-F_0(\tau)\le\alpha$ if defects raise an alarm at least as often as normal items, $F_1(\tau)\le F_0(\tau)$.
\end{proposition}
\begin{proof}
(i) $1-\alpha=(1-\pi)F_0(\tau)+\pi F_1(\tau)\le 1-\pi+\pi F_1(\tau)$, so $F_1(\tau)\ge(\pi-\alpha)/\pi$. (ii) $\alpha=(1-\pi)(1-F_0(\tau))+\pi(1-F_1(\tau))\ge 1-F_0(\tau)$.
\end{proof}
With $\alpha=5\%$ the bound (i) is $50\%$ at $\pi=10\%$ and $75\%$ at $\pi=20\%$, however good the detector's ranking. Slow or bounded updates approach the same target more slowly or stop at the bound. Median/MAD updates fail through the scale, which defects inflate. Part (ii) says that the rolling quantile errs in one direction only: it is never below the threshold that restores the false-positive rate, and can be far above it. We return to this in \cref{sec:real}.

\section{Anchored thresholding}
An anchored policy follows a quantile of the stream that defects cannot move far. With a pooling quantile $Q_r$ over the last $W$ scores,
\begin{equation}\label{eq:anchor}
\tau_t=\tau_0+Q_r\{s(x_{t-W}),\dots,s(x_{t-1})\}-Q_r\{s(x): x\in\text{calibration}\}.
\end{equation}
If an appearance change translates the normal scores, a low quantile of the stream moves with them, and \cref{eq:anchor} moves the threshold by the same amount, whatever the kind of change.

\begin{proposition}[Bounded prevalence bias]\label{prop:anchor}
Let $F_0,F_1$ be continuous score distributions of normal and defective items under the current appearance, and $\pi<1-r$. The $r$-quantile $m$ of $(1-\pi)F_0+\pi F_1$ satisfies $m\le F_0^{-1}\big(\tfrac{r}{1-\pi}\big)$ for every $F_1$. If defects do not score lower than normal items ($F_1\le F_0$), then also $m\ge F_0^{-1}(r)$.
\end{proposition}
\begin{proof}
$r=(1-\pi)F_0(m)+\pi F_1(m)\ge(1-\pi)F_0(m)$ gives the upper bound. If $F_1\le F_0$, then $r\le F_0(m)$.
\end{proof}
While $\pi<1-r$, defects therefore shift the anchor by at most a quantile range of the \emph{normal} scores, however anomalous they are, whereas the bias of a quantile tracker grows with the defect scores (\cref{prop:alarm}). The bound also shows what remains: the anchor sits at the $r/(1-\pi)$ quantile of the normal scores instead of the $r$ quantile, so it still climbs with $\pi$, and it fails once $\pi\ge1-r$.

\paragraph{Compensated tail anchor (CTA).} The remaining bias has a known form, so it can be removed by lowering the pooling level to $r(1-\hat\pi)$, where $\hat\pi$ estimates the defect fraction of the window from its alarm rate $a_t$:
\begin{align}\label{eq:cta}
\hat\pi_t&=\min\!\Big\{\pi_{\max},\,\max\!\Big\{0,\tfrac{a_t-\alpha}{1-\alpha}\Big\}\Big\},\\
\tau_t&=\tau_0+Q_{r(1-\hat\pi_t)}\{s(x_{t-W}),\dots,s(x_{t-1})\}-Q_r\{s(x): x\in\text{calibration}\}.\nonumber
\end{align}
Here $a_t$ is the fraction of the window above the threshold itself, so $\tau_t$ and $\hat\pi_t$ are solved together by three fixed-point iterations at each update. CTA needs only scores, a window of $W$ items and one quantile.

\begin{proposition}[Compensation]\label{prop:cta}
Let $\rho=r(1-\hat\pi)/(1-\pi)\le1$ and suppose no defect scores below $F_0^{-1}(\rho)$. Then the $r(1-\hat\pi)$ quantile of $(1-\pi)F_0+\pi F_1$ equals $F_0^{-1}(\rho)$. It equals $F_0^{-1}(r)$ when $\hat\pi=\pi$, and for $\hat\pi\le\pi$ its bias is nonnegative and no larger than that of the uncompensated anchor.
\end{proposition}
\begin{proof}
For $m\le F_0^{-1}(\rho)$ we have $F_1(m)=0$, so $(1-\pi)F_0(m)=r(1-\hat\pi)$ holds exactly at $F_0(m)=\rho$. If $\hat\pi\le\pi$, then $r\le\rho\le r/(1-\pi)$.
\end{proof}
At a threshold with false-positive rate $\alpha$ and detection rate $\beta$, the alarm rate is $(1-\pi)\alpha+\pi\beta$, which gives $\hat\pi=\pi(\beta-\alpha)/(1-\alpha)\le\pi$. The compensation is therefore exact when all defects are detected and conservative otherwise. This presumes that the threshold's false-positive rate is $\alpha$. While the threshold is too low, alarms on normal items count as defects, $\hat\pi$ overestimates $\pi$ and the level is lowered further; the fixed point bounds this loop and does not remove it (\cref{sec:real}).

\paragraph{Bulk anchor (BAT).} Our first design anchored on a different channel. For a PatchCore-style detector, let $b(x)=Q_p\{d_j(x)\}$ be a low or middle quantile of the image's patch distances. A global photometric change moves $b$, whereas a local defect raises the maximum and leaves $b$ nearly unchanged. BAT sets $\tau_t=\tau_0+\hat\beta\,(\operatorname{med}\{b(x_{t-W}),\dots,b(x_{t-1})\}-\operatorname{med}\{b(x):x\in\text{calibration}\})$, where $\hat\beta$ is the least-squares slope through the origin between the changes of $s$ and of $b$ under four photometric augmentations of the calibration images. Both anchors change only the threshold, so the detector's ranking and AUROC are untouched.

\paragraph{What scores cannot tell.} An anchor works because appearance and prevalence leave different traces in the lower tail of the stream. Patch distances have a lowest possible value, so a change that moves the normal scores upward empties the range just above it, whereas defects at prevalence $\pi$ leave at least a fraction $1-\pi$ of the density there. What a change does to the rest of the distribution can be confounded with prevalence.
\begin{proposition}[Confounding]\label{prop:confound}
Let $G_0$ and $H$ be two candidate distributions of the normal scores after a change, with densities $g_0$ and $h\ge(1-\pi)g_0$ for some $\pi\in(\alpha,1)$. A stream of independent normal items with scores from $H$, and a stream of independent items whose normal scores follow $G_0$ and of which a fraction $\pi$ are defects with scores from $F_1=(H-(1-\pi)G_0)/\pi$, have the same score distribution. Every threshold with false-positive rate at most $\alpha$ in the first stream has false-negative rate at least $1-\alpha/\pi$ in the second.
\end{proposition}
\begin{proof}
$F_1$ is a distribution function, because its density $(h-(1-\pi)g_0)/\pi$ is nonnegative and integrates to one, and $(1-\pi)G_0+\pi F_1=H$. If $H(\tau)\ge1-\alpha$, then $F_1(\tau)=(H(\tau)-(1-\pi)G_0(\tau))/\pi\ge(\pi-\alpha)/\pi$.
\end{proof}
A score-only policy returns the same threshold on both streams. This is the classical non-identifiability of a mixture proportion~\citep{blanchard2010novelty,scott2015rate}, and the premise of \cref{prop:cta} is an assumption of the kind that removes it. For recalibration, let $G_0$ be the normal scores displaced as far as the lower tail shows, which is what a tail anchor assumes. The two directions in which a change can reshape them further differ.
\begin{itemize}
\item \emph{Widening is confounded.} If gamma-distributed scores of shape $\kappa$ are stretched about their lowest value by a factor $b>1$, then $h\ge b^{-\kappa}g_0$, with equality only at the lowest scores. The stream cannot be told from the anchor's $G_0$ with a defect rate of $1-b^{-\kappa}$, whose defects score higher than normal items throughout.
\item \emph{Narrowing is not.} It removes high scores, which defects cannot do ($h/g_0\to0$ in the upper range). While defects are rare it shows: the anchored threshold lies above the rolling quantile, which by \cref{prop:alarm}(ii) is itself never too low.
\end{itemize}
A threshold that is too high can therefore be detected from scores while defects are rare, and one that is too low cannot be told from a rise in the defect rate. What a change does beyond the displacement of the lower tail has to be \emph{assumed}, and CTA assumes nothing more than a translation. \Cref{sec:real} meets both directions under real lighting.

\section{Studies 1--2: synthetic appearance shifts}
\paragraph{Protocol.} Details are in \cref{app:protocol}.
\begin{itemize}
\item \textbf{Detectors.} Three PatchCore-style detectors on frozen ImageNet backbones: RN18-lite and WRN50-lite ($256^2$ input, 1{,}024-patch coreset) and a standard PatchCore (Wide-ResNet-50, 224 crop, 10\% coreset). A PaDiM detector and two datasets were added afterwards (\cref{app:padim,app:restart}).
\item \textbf{Roles.} Each category's normal training images are split into a memory-bank fit set and a calibration set (40\%). Its test images are split into a stream pool and a disjoint audit set (half of each class).
\item \textbf{Streams.} A stream has 200 clean items at 5\% defects, then 400 post-change items, resampled from the pool for 5 seeds. All policies see the same streams and use $W{=}128$, an update every 16 items and $\alpha=5\%$.
\item \textbf{Conditions.} A: no change. B: darkening (brightness $\times0.8/\times0.6$, gamma $1.3/1.8$). C: defect rate $5\%\to20/40\%$. C$_{80}$: $5\%\to60/80\%$. B$_\mathrm{u}$: brightening, gamma $0.75$, a warm colour cast, a half-image shadow. B$_\mathrm{n}$: contrast reduction, a cool colour cast, vignetting, veiling glare. D, D$_{80}$, D$_\mathrm{u}$ and D$_\mathrm{n}$ combine an appearance shift with a higher defect rate.
\item \textbf{Metric.} The final threshold of each stream is scored on the audit images under the post-change appearance. The primary metric is the worst balanced error (WBE), $\max_c\frac12(\mathrm{FPR}_c+\mathrm{FNR}_c)$ over all conditions, with equal weight per category.
\end{itemize}

\paragraph{Two frozen studies.} By \emph{registered} we mean that a design document and the code were hashed locally before an evaluation, and that the runner refuses to run if either has changed; nothing was deposited with a third party. \emph{Study 1} tested our first design, BAT. It was specified on three MVTec AD categories and frozen with ten baselines and four hypotheses before VisA was evaluated (\cref{app:study1}). \emph{Study 2} tests CTA. Its development pool is all of MVTec AD and VisA (27 categories, three detectors), which Study 1 had already exposed. A rule fixed in advance chose one configuration for all detectors there ($r=.05$ with the self-consistent $\hat\pi$). We then froze the design, the code, the baselines and six hypotheses, and only afterwards processed three datasets that had played no part so far: AutoVI~\citep{carvalho2024autovi}, a genuine automotive production line (\CatsAutovi\ categories), BTAD~\citep{mishra2021btad} (\CatsBtad) and MVTec LOCO~\citep{bergmann2022loco}, with structural and logical anomalies (\CatsLoco). The four B$_\mathrm{n}$ shifts were computed for the first time in this evaluation, which was run once.

\begin{table}[t]
\caption{Confirmatory study: \ConfCategories\ untouched categories from AutoVI, BTAD and MVTec LOCO, pooled. Worst balanced error (WBE, \%) over ten conditions per detector, the rise in FNR from A to C$_{80}$ (points) and the FPR (\%) after appearance shifts, averaged over detectors. Bold: best label-free policy; underline: second. The oracle recalibrates with labelled normal images of the shifted condition.}
\label{tab:confirm}
\centering\scriptsize\setlength{\tabcolsep}{4.5pt}
% Generated by claude_ext/v2_report.py
\begin{tabular}{@{}l ccc c ccc@{}}
\toprule
 & \multicolumn{4}{c}{WBE over ten conditions} & FNR rise & \multicolumn{2}{c}{FPR under shift} \\
\cmidrule(lr){2-5}\cmidrule(lr){6-6}\cmidrule(l){7-8}
Policy & RN18-l & WRN50-l & PatchC. & Avg. & A$\to$C$_{80}$ & B$_\mathrm{u}$ & B$_\mathrm{n}$ \\
\midrule
Fixed source quantile & 30.4 & 32.4 & 30.4 & 31.0 & +0.0 & 22.2 & 21.7 \\
Augmentation-pooled & \textbf{29.9} & 32.2 & 29.4 & 30.5 & +0.0 & 8.1 & 6.6 \\
\midrule
Rolling quantile & 46.6 & 46.9 & 46.4 & 46.6 & +38.5 & 3.7 & 4.5 \\
Bounded (cap + EMA) & 33.1 & 34.0 & 29.5 & 32.2 & +9.2 & 7.5 & 7.7 \\
Median/MAD & 44.8 & 44.1 & 44.2 & 44.4 & +39.2 & 4.2 & 5.2 \\
Prior-corrected quantile & \underline{30.2} & 32.1 & 30.1 & 30.8 & +0.5 & 20.7 & 20.8 \\
\midrule
Per-image bulk correction & 31.7 & 31.1 & 28.7 & 30.5 & +0.0 & 10.1 & 7.3 \\
\midrule
Tail anchor, $r{=}.5$ & 39.3 & 38.8 & 38.6 & 38.9 & +29.6 & 4.4 & 3.2 \\
BAT: bulk anchor & 30.3 & \underline{29.7} & \underline{27.5} & \underline{29.2} & +2.5 & 8.9 & 6.1 \\
Tail anchor, $r{=}.05$ & 31.2 & 29.9 & 27.8 & 29.6 & +3.5 & 4.8 & 3.1 \\
\textbf{CTA (ours)} & 30.4 & \textbf{29.2} & \textbf{27.2} & \textbf{28.9} & +1.7 & 4.9 & 3.1 \\
\midrule
\textit{Labelled recalibration (oracle)} & 30.5 & 30.7 & 25.0 & 28.8 & +0.0 & 5.2 & 5.9 \\
\bottomrule
\end{tabular}

\end{table}

\begin{figure}[t]
\centering
\includegraphics[width=\textwidth]{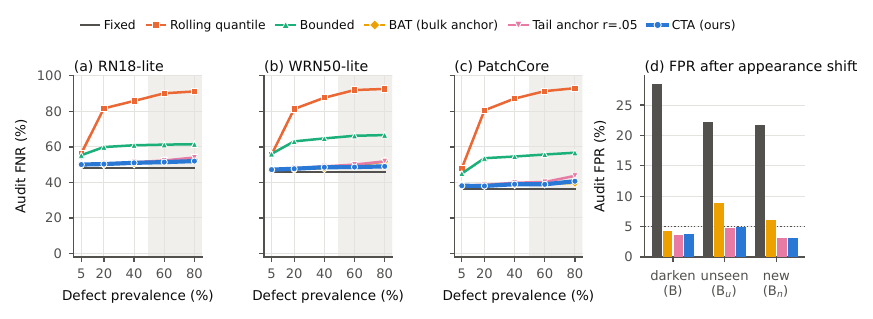}
\caption{Confirmatory study, \ConfCategories\ categories pooled. (a--c) Audit FNR as the defect rate grows with appearance unchanged (shaded: 60--80\%). (d) Audit FPR after an appearance shift, averaged over the three detectors; the dotted line marks the nominal 5\%.}
\label{fig:confirm}
\end{figure}

\paragraph{Confirmatory results.} Six hypotheses were tested for each detector. \HypHeld\ of these \HypTotal\ tests hold in the point estimate, \HypCiHeldVTwo\ of them with a paired category-bootstrap 95\% interval that excludes the null (\cref{app:study2}). CTA has the lowest average WBE of all label-free policies (\cref{tab:confirm}): \ConfCtaWbe\%, against \ConfBatWbe\% for BAT, \ConfTailWbe\% for the plain tail anchor, \ConfFixedWbe\% for the fixed threshold and \ConfBoundedWbe\% for bounded recalibration. It is clearly better than bounded recalibration for every detector (P3). Compared with the plain tail anchor at the same $r$, compensation halves the rise in FNR at 60--80\% defects (\ConfCtaRise\ vs.\ \ConfTailRise\ points, P5) without losing WBE (P6). The two hypotheses that fail concern RN18-lite, where CTA, BAT and the fixed threshold lie within 0.2 points of each other (P1, P2). The margins over BAT, per-image correction and the fixed threshold are small in general, and most of their intervals include zero.

\paragraph{Failure of quantile tracking.} The rolling quantile misses \ConfQuantFnrC\% of the defects at 20--40\% prevalence and \ConfQuantFnrCx\% at 60--80\%, against \ConfFixedFnrA\% for the fixed threshold (\cref{fig:confirm}a--c), as \cref{prop:alarm} predicts. CTA stays at \ConfCtaFnrCx\%.

\paragraph{CTA matches labelled recalibration.} After an appearance shift the fixed threshold raises false alarms on \ConfFixedFprBn--\ConfFixedFprB\% of the normal items. CTA returns the FPR to \ConfCtaFprB\% after darkening, \ConfCtaFprBu\% after the B$_\mathrm{u}$ shifts and \ConfCtaFprBn\% after the new B$_\mathrm{n}$ shifts (\cref{fig:confirm}d). BAT, whose slope was fitted on darkening, corrects those two families only partly (\ConfBatFprBu\% and \ConfBatFprBn\%). As a reference we computed an oracle that sets the threshold to the 95\% quantile of \emph{labelled} normal images of the shifted condition. This diagnostic was added after the confirmatory run. Averaged over detectors, CTA's WBE equals the oracle's within 0.2 points (\ConfCtaWbe\% vs.\ \ConfOracleWbe\%), and per detector within \ConfCtaOracleWbeMaxGap\ points. Under darkening the two have nearly the same operating point (FPR/FNR \ConfCtaFprB/\ConfCtaFnrB\% vs.\ \ConfOracleFprB/\ConfOracleFnrB\%). Under the new shifts CTA is more conservative than the oracle (\ConfCtaFprBn/\ConfCtaFnrBn\% vs.\ \ConfOracleFprBn/\ConfOracleFnrBn\%). The gap is largest for the two contrast-reducing shifts, where CTA's FPR falls to \ConfCtaFprContrastLo--\ConfCtaFprContrastHi\% against \ConfOracleFprContrastLo--\ConfOracleFprContrastHi\% for the oracle. This is consistent with CTA's assumption that a shift translates the scores, which such shifts violate.

\paragraph{Where recalibration stops helping.} Restoring the FPR is not free. Under darkening, FNR rises from \ConfFixedFnrB\% with the fixed threshold to \ConfCtaFnrB\% with CTA and \ConfOracleFnrB\% with the oracle, because the shift reduces the detector's separability (PatchCore's AUROC falls from \ConfAucPcstd\% to \ConfAucDarkPcstd\%). On BTAD and MVTec LOCO this trade lowers WBE (\ConfBtadFixedWbe$\to$\ConfBtadCtaWbe\% and \ConfLocoFixedWbe$\to$\ConfLocoCtaWbe\%, averaged over detectors). On AutoVI it raises WBE (\ConfAutoviFixedWbe$\to$\ConfAutoviCtaWbe\%), and the oracle is worse still (\ConfAutoviOracleWbe\%). In the \textit{pipe staple} category with PatchCore, darkening gives the fixed threshold an FPR of \ExFixedFpr\% and an FNR of \ExFixedFnr\%. The oracle brings the FPR to \ExOracleFpr\% and misses \ExOracleFnr\% of the defects, and CTA goes further (\ExCtaFpr/\ExCtaFnr\%). No threshold can be both quiet and safe once a shift has eroded the detector's separability. A fixed threshold then fails loudly, with a flood of alarms, and a recalibrated one fails silently.

\paragraph{Development pool and Study 1.} \Cref{tab:dev} gives the same comparison on MVTec AD and VisA, where the detectors are stronger (image AUROC up to \MvPcAucRawClean\% for PatchCore on MVTec AD). CTA averages \DevCtaWbe\% WBE there, against \DevBatWbe\% for BAT and \DevFixedWbe\% for the fixed threshold, and the rolling quantile misses \DevQuantFnrCx\% of the defects in C$_{80}$. These numbers are in-sample for CTA. In Study 1, BAT satisfied its four VisA hypotheses in the point estimate and had the lowest average WBE of the eleven policies frozen at that time (\cref{app:study1}). It corrected the B$_\mathrm{u}$ shifts only partly (FPR \DevBatFprBu\% vs.\ \DevCtaFprBu\% for CTA in \cref{tab:dev}'s pool), which is what led us to anchor on the score tail instead.

\section{Study 3: real illumination change}
\label{sec:real}
The shifts of Studies 1--2 are photometric transforms of test images. For Study 3 we froze CTA, all baselines and nine hypotheses once more and applied them, unchanged, to objects that were photographed under different lighting.

\paragraph{Data and protocol.} M2AD~\citep{cao2025m2ad} photographs every specimen of ten object categories from 12 views under ten illumination configurations. We call a category together with one illumination a \emph{unit}. Its memory bank and calibration set are training specimens under that illumination. Its stream starts with test specimens under the same illumination and then changes to one of the nine others, and the audit set holds different test specimens under the new illumination. This gives \RealUnits\ units and 90 ordered pairs of illuminations per category. The setting is harsher than the benchmark's own, whose training set covers all illuminations: we ask what happens when the lighting changes after commissioning. AeBAD-S~\citep{zhang2023aebad} has one category, aero-engine blades, with test images under the training conditions and under unseen illumination, background and view. It is reported descriptively. Detectors, policies, the stream protocol and $\alpha$ are those of Study 2 and were not adapted. The conditions are A (no change), B (change of illumination), C and C$_{80}$ (defect rate 20/40\% and 60/80\%), and D and D$_{80}$ (both).

Study 2 showed that balanced error can reward a threshold that merely drifts towards the balanced point of a weakened detector. We therefore also registered the \emph{oracle deviation} of a run, $\frac12(|\mathrm{FPR}-\mathrm{FPR}^\star|+|\mathrm{FNR}-\mathrm{FNR}^\star|)$, where $^\star$ marks the threshold at the 95\% quantile of the labelled normal images of the stream pool under the new illumination. OD is its largest condition mean. The design, the runner and policy code and all role assignments were frozen before any score of the two datasets was computed and before any of their test images was opened. After seeing AeBAD-S we split M2AD by category name into two batches of five and evaluated them in turn, so that the second would still be untouched if the first suggested changes. CTA was not changed. Three secondary policies, written after the first batch and described below, were fixed with predictions before the second was evaluated (\cref{app:study3}). \Cref{tab:real} reports the registered policies on all ten categories.

\begin{table}[t]
\caption{Study 3 on M2AD: \RealCategories\ categories with 90 ordered pairs of real illuminations each. WBE (\%) and OD (points) are the worst of six conditions. FPR and FNR (\%) without a change and after a change of illumination at 5\% defects, and the rise in FNR from A to C$_{80}$ (points), are averaged over the detectors. \Cref{tab:realall} lists all fifteen registered policies.}
\label{tab:real}
\centering\scriptsize\setlength{\tabcolsep}{3.6pt}
\resizebox{\textwidth}{!}{% Generated by claude_ext/v3_report.py
\begin{tabular}{@{}l cccc c cc cc c@{}}
\toprule
 & \multicolumn{4}{c}{WBE over six conditions} & OD & \multicolumn{2}{c}{No change (A)} & \multicolumn{2}{c}{Illumination change (B)} & FNR rise \\
\cmidrule(lr){2-5}\cmidrule(lr){6-6}\cmidrule(lr){7-8}\cmidrule(lr){9-10}\cmidrule(l){11-11}
Policy & RN18-l & WRN50-l & PatchC. & Avg. & Avg. & FPR & FNR & FPR & FNR & A$\to$C$_{80}$ \\
\midrule
Fixed source quantile & 47.4 & 48.2 & 48.3 & 48.0 & 81.0 & 8.7 & 64.4 & 86.6 & 9.3 & +0.0 \\
Rolling quantile & 48.4 & 48.3 & 48.1 & 48.3 & 11.4 & 4.8 & 75.9 & 5.4 & 89.2 & +16.3 \\
Median/MAD & 47.9 & 48.0 & 48.3 & 48.0 & 11.6 & 6.3 & 71.6 & 4.5 & 90.0 & +17.5 \\
Bounded (cap + EMA) & 46.8 & 47.4 & 47.3 & 47.2 & 61.6 & 5.2 & 73.4 & 66.2 & 27.9 & +7.9 \\
Per-image bulk correction & 47.2 & 48.1 & 48.9 & 48.1 & 66.6 & 7.2 & 72.1 & 72.0 & 24.2 & +0.0 \\
BAT: bulk anchor & 46.6 & 47.4 & 47.1 & 47.0 & 65.9 & 7.9 & 66.2 & 70.2 & 23.8 & +6.5 \\
Tail anchor, $r{=}.5$ & 46.8 & 47.1 & 47.4 & 47.1 & 10.2 & 8.1 & 66.0 & 9.8 & 83.4 & +12.5 \\
Tail anchor, $r{=}.05$ & 46.4 & 47.0 & 47.0 & 46.8 & 19.3 & 8.9 & 64.1 & 20.9 & 72.2 & +4.8 \\
\textbf{CTA (ours)} & 46.4 & 46.9 & 47.0 & 46.8 & 21.5 & 9.1 & 63.7 & 23.2 & 70.0 & +3.5 \\
\midrule
\textit{Labelled recalibration (oracle)} & 47.4 & 47.6 & 47.0 & 47.3 & 0.0 & 5.2 & 74.2 & 5.0 & 89.7 & +0.0 \\
\bottomrule
\end{tabular}
}
\end{table}

\begin{figure}[t]
\centering
\includegraphics[width=\textwidth]{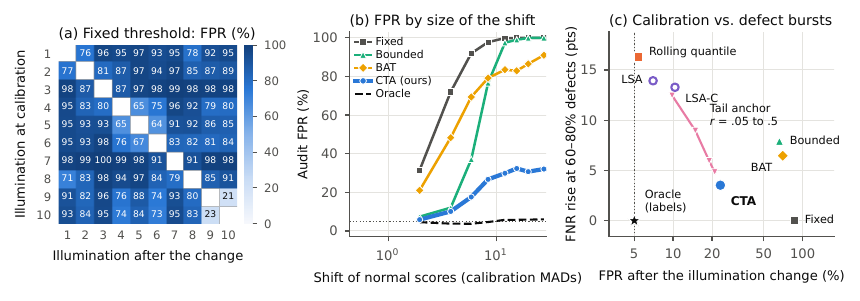}
\caption{M2AD. (a) FPR of the fixed threshold after a change of illumination for each ordered pair of the ten configurations (numbered as in the dataset), averaged over categories and detectors. (b) FPR against the displacement of the median normal score, with all pairs, categories and detectors in eight bins of equal count; dotted: nominal 5\%. (c) FPR after the change (log axis) against the rise in FNR at 60--80\% defects without a change, averaged over categories and detectors. The line joins tail anchors with $r=.05$, $.1$, $.25$ and $.5$. Open circles: scale anchors written after the first five categories, shown for all ten.}
\label{fig:real}
\end{figure}

\paragraph{Real lighting floods a fixed threshold, and CTA removes most of the flood.} Without a change the fixed threshold has an FPR of \RealFixedFprA\% on M2AD. After a change of illumination it raises an alarm on \RealFixedFprB\% of the normal items (\cref{fig:real}a), and on \RealFixedFprBLarge\% for the \RealShareLarge\% of pairs whose normal scores move by at least four calibration MADs. CTA lowers the FPR to \RealCtaFprB\% without labels. Recall pays for it: the fixed threshold flags almost everything and so misses only \RealFixedFnrB\% of the defects, CTA misses \RealCtaFnrB\% and the labelled oracle \RealOracleFnrB\%. Bounded recalibration stops at its cap (\RealBoundedFprB\%), and BAT, whose slope was fitted on synthetic darkening, does not transfer (\RealBatFprB\%; \cref{fig:real}b). Nine hypotheses were tested for each detector. All \RealHypTotal\ tests hold in the point estimate, \RealHypCiHeld\ of them with an interval that excludes the null (\cref{tab:hyp3}); per batch, \RealAHypHeld\ and \RealBHypHeld\ hold. In particular CTA is closer to the labelled oracle than the fixed threshold and bounded recalibration for every detector (OD \RealCtaOd\ vs.\ \RealFixedOd\ and \RealBoundedOd). On AeBAD-S the illumination change raises the fixed threshold's FPR from \AebadFixedFprA\% to \AebadFixedFprBIllumination\% (\cref{tab:aebad}).

\paragraph{Real lighting also reshapes the scores.} CTA does not restore the nominal rate. Its FPR after a change is \RealCtaFprB\% on M2AD, between \RealCtaFprBCatLo\% and \RealCtaFprBCatHi\% per category. On AeBAD-S it overshoots: under the illumination change it has \AebadCtaFprBIllumination\% FPR and \AebadCtaFnrBIllumination\% FNR, against \AebadOracleFprBIllumination\% and \AebadOracleFnrBIllumination\% for the oracle. A post hoc look at the labelled scores (\cref{app:study3}) points to two reasons.
\begin{itemize}
\item \emph{Calibration and test specimens differ.} Without any change the 5--95\% range of the normal test scores of M2AD is \RealBaseRatio\ times that of the calibration scores, and CTA's FPR is already \RealCtaFprA\%. The oracle is calibrated on test specimens and has \RealOracleFprA\%.
\item \emph{A change of illumination displaces the scores and changes their spread, in either direction.} Relative to the same specimens before the change, the 5\% quantile of the normal scores moves by \RealPoolShiftMin--\RealPoolShiftMax\ calibration MADs, depending on the detector. The 5--95\% range is multiplied by a factor between \RealPoolRatioLo\ and \RealPoolRatioHi\ (10\% and 90\% quantiles over pairs and detectors) and widens in \RealPoolWider\% of the pairs. Where it widens, the displacement of the lower tail is too small for the threshold. Where it narrows, as under the illumination and view changes of AeBAD-S (factors \AebadPoolRatioIllumination\ and \AebadPoolRatioView), the anchored threshold is too high.
\end{itemize}
The two errors do not cancel in the FPR: a threshold that is too low admits many false alarms, and one that is too high removes at most five points.

\paragraph{What scores can and cannot repair.} The two directions differ, as \cref{prop:alarm,prop:confound} predict. A threshold that is too high lies above the rolling quantile, which is never below the right threshold. \emph{Capped CTA} takes the lower of CTA's threshold and the rolling quantile and has no parameter of its own. In development replays it removes the overshoot on AeBAD-S (\CapCapAebadFprIllumination\% FPR and \CapCapAebadFnrIllumination\% FNR under the illumination change). At 60--80\% defects the cap is inactive, because the rolling quantile sits among the defects. On the five untouched M2AD categories, where lighting widens the distribution in \RealBPoolWider\% of the pairs, the cap was almost inactive: the OD went from \CapCtaOd\ to \CapCapOd, the miss rate at 60--80\% defects stayed at \CapCapFnrCx\%, and all \CapTotal\ predictions held. The evidence that it helps is therefore development data. Its price is a higher FPR where CTA was not too high, since it takes the lower of two noisy thresholds (synthetic shifts: \CapCapSynthFprShift\% against \CapCtaSynthFprShift\%; \cref{tab:cap,tab:caphyp}).

A threshold that is too low cannot be repaired in this way, because a widening cannot be told from more defects. To see the price of trying, we fixed two location--scale anchors (LSA, LSA-C), which also estimate a scale from the 5\% and 50\% quantiles of the stream. On the untouched categories LSA brought the FPR after a change to \TradeLsaFprB\% (CTA: \TradeCtaFprB\%) and the OD to \TradeLsaOd\ (CTA: \TradeCtaOd). Its FNR rose by \TradeLsaRiseC\ points at 20--40\% defects and by \TradeLsaRise\ at 60--80\% (CTA: \TradeCtaRiseC\ and \TradeCtaRise), and all \TradeTotal\ predictions held (\cref{tab:tradeoff,tab:tradeoffhyp}). Both anchors read the median of the stream, so the loss at 60--80\% was to be expected. On the synthetic shifts of Studies 1--2, which are development data here, LSA's FNR rises by \TradeLsaSynthRise\ points against \TradeCtaSynthRise\ for CTA. Policies that read more of the distribution are better calibrated after a lighting change and absorb more defects (\cref{fig:real}c).

\paragraph{What M2AD does not show.} The detectors separate M2AD poorly. Their audit AUROC is \RealAucIn\% under the calibration illumination and \RealAucCross\% under another one, and a probe with a higher input resolution on one category did not change this. Every policy in \cref{tab:real} has a WBE between \RealWbeLo\% and \RealWbeHi\%, the WBE comparisons P1--P4 rest on differences of at most \RealWbeGapMax\ points, and the oracle itself misses \RealOracleFnrB\% of the defects after a change. In the registered oracle deviation, \RealOdCloser\ of the \RealOdOthers\ other label-free policies are closer to the oracle than CTA. They are led by the tail anchor with $r=.5$ (\RealHalfOd), the rolling quantile (\RealQuantOd) and median/MAD (\RealRobustOd), and include the plain tail anchor (\RealTailOd): on M2AD compensation lowers the rise in FNR by \RealCompRiseGain\ points and costs \RealCompFprCost\ points of FPR after a change, because a threshold that is too low counts normal alarms as defects. Two properties of this benchmark favour policies that track the stream. The oracle is a quantile of the pool from which the streams are drawn, so a rolling quantile reproduces it when defects are rare, whereas a threshold tied to the calibration specimens deviates before any change (OD in A: \RealCtaOdA\ vs.\ \RealQuantOdA). And a detector that finds few defects has less to lose from a burst: at 60--80\% defects the rolling quantile's FNR rises by \RealQuantRise\ points on M2AD (CTA: \RealCtaRise), against \ConfQuantRise\ points in Study 2. Study 3 therefore supports less than Study 2. Under real lighting CTA removes most of an alarm flood without labels and without absorbing bursts of defects. It does not restore the nominal false-positive rate, and where the detector finds few defects its invariance buys less than the calibration it gives up.

\section{Limitations and conclusion}
\begin{itemize}
\item \textbf{Calibration under real lighting.} On M2AD CTA lowers the FPR after a change of illumination from \RealFixedFprB\% to \RealCtaFprB\%, not to 5\%, and on AeBAD-S its threshold ends too high. Real changes widen or narrow the score distribution. A cap by the rolling quantile removes the second error at the price of false alarms elsewhere (mostly development evidence). The first cannot be repaired from scores without absorbing defects. Re-estimating the scale only after a detected change (CTA-RS, \cref{app:restart}) confines that to bursts near the change; on RobustAD its worst-case cost was measurable, its calibration gain not. Closing the gap needs more than scores, such as a few labelled normal images.
\item \textbf{Weak detectors on the real data.} Our detectors reach an AUROC of only \RealAucIn\% on M2AD, and \RealAucCross\% after a change. Balanced errors there differ little between policies, a burst of defects costs a quantile tracker fewer points than on the synthetic data, and \RealOdCloser\ other label-free policies, including the plain tail anchor, are closer to the labelled oracle than CTA. PaDiM, added with predictions fixed in advance, shows the same invariance (\PadTestsHeld\ of \PadTestsTotal\ hold) and separates M2AD no better (\cref{app:padim}). On RobustAD, added later (AUROC \RstRobAucIn\% before a recorded change, \RstRobAucCross\% after), a burst raises the rolling quantile's FNR by \RstRobQuantRise\ points and CTA's by \RstRobCtaRise\ (\cref{app:restart}, descriptive).
\item \textbf{Delay.} A low quantile of a window is held by pre-change items, so the anchors respond about one window after a change that raises the scores (\WinSynCtaWOneTwoEightDelay\ items for $W{=}128$; post hoc, \cref{app:window}). Cutting the window when the low tail jumps (CTA-R, \cref{app:restart}) was tested on two further datasets with predictions fixed in advance. On RobustAD it lowered the false alarms over the 400 items after a change from \RstRobCtaRealFpr\% to \RstRobCtaRRealFpr\% with CTA's final threshold. The balanced error over those items did not fall: at 5\% defects it rose by \RstRobPostBeBAbs\ points, and on MPDD the prediction that it would fall failed.
\item \textbf{Modest margins.} On the synthetic confirmatory data CTA's advantage in worst-case balanced error over BAT, per-image correction and the fixed threshold is small, and two of 18 tests fail. On MPDD, added later, the fixed threshold is better (WBE \RstMpddFixedWbe\% against \RstMpddCtaWbe\%, \cref{app:restart}). All intervals are conditional on one split and on few categories.
\item \textbf{Recalibration is not always the right goal.} Restoring the false-positive rate costs recall when a shift has eroded separability, as on AutoVI and M2AD. A deployed system should monitor the anchor's displacement and escalate large shifts; we did not test such a guard.
\item \textbf{Scope of the tests.} Streams resample image pools and are not production sequences, and registration was local. CTA's results on MVTec AD and VisA are in-sample. M2AD was evaluated in two batches; the capped policy and the scale anchors were written after the first, and the diagnostics of Study 3 are post hoc.
\end{itemize}
Quantile-tracking recalibration controls the alarm rate, not the false-positive rate, so it absorbs bursts of defects, whatever the detector. Anchoring the threshold to the lower tail of the scores, at a level compensated for the estimated defect fraction, adapts to appearance without adapting to defects. Under synthetic shifts on three untouched datasets it matched the worst-case balanced error of recalibration with labelled normal images, using scores alone. Under real changes of illumination it removed most of the false alarms and kept this invariance, but it stayed above the nominal rate on one dataset and below it on another.

\subsubsection*{Ethics statement}
We use seven public datasets and no human subjects or personal data: MVTec AD, MVTec LOCO, BTAD and AutoVI (CC BY-NC-SA 4.0), VisA and AeBAD (CC BY 4.0) and M2AD (Apache-2.0). Our results concern the safety of inspection decisions. CTA lowers false alarms without absorbing bursts of defects in our controlled replays, but restoring the false-positive rate can raise the miss rate when a shift degrades the detector, and under real lighting changes CTA was miscalibrated in both directions. It should therefore complement, not replace, validation and monitoring on the target line.

\subsubsection*{Reproducibility statement}
\Cref{app:protocol} specifies the splits, detectors, streams, policies and conditions, and \cref{app:study1,app:study2,app:study3} give the selection rules, the frozen configurations, the registered hypotheses and the deviations of the three studies. The supplementary code contains the following:
\begin{itemize}
\item the feature-statistics extraction, the policy implementations with unit tests, and the selection and evaluation runners, which check the hashes of the frozen design documents and code;
\item the design documents of the three studies with the amendment, the decision and the addendum of Study 3, the manifests with image hashes and role assignments, and the outputs of all settings;
\item the scripts that regenerate every number, table and figure of this paper.
\end{itemize}

\bibliography{main}
\bibliographystyle{iclr2027_conference}

\appendix
\section{Protocol details}
\label{app:protocol}
\paragraph{Splits and streams.} For every category, the normal training images are shuffled with a fixed seed and split into a calibration set (40\%, at least 20 images) and a fit set for the memory bank. Normal and defective test images are shuffled separately and split in half into a stream pool and an audit set, so no image appears in two roles. Exact duplicate images are kept once. A stream has 200 clean items at 5\% prevalence followed by 400 post-change items, drawn with replacement with exact class counts, for five seeds. Condition values average the scenarios and seeds within a category and then weight categories equally.

\paragraph{Conditions.} All transforms act on RGB values in $[0,1]$ before resizing and apply to every post-change image, normal or defective.
\begin{itemize}
\item A: no change. C and C$_{80}$: defect rate 20/40\% and 60/80\%.
\item B: brightness $\times0.8$, $\times0.6$; gamma $1.3$, $1.8$.
\item B$_\mathrm{u}$: brightness $\times1.25$; gamma $0.75$; colour gains $(1.2,1,0.8)$; a smooth shadow over half of the image.
\item B$_\mathrm{n}$: contrast $0.5+0.7(x-0.5)$; colour gains $(0.85,1,1.15)$; vignetting with gain $1-0.5\rho^2$, where $\rho$ is the normalized distance from the centre; veiling glare $0.85x+0.15$.
\item D, D$_{80}$, D$_\mathrm{u}$, D$_\mathrm{n}$: the appearance shifts above with defect rate 20/40\% (60/80\% for D$_{80}$).
\end{itemize}
This gives 37 scenarios per category in Study 1 and 49 in Study 2.

\paragraph{Detectors.} The light detectors (RN18-lite, WRN50-lite) resize images to $256{\times}256$. They use layer-2/3 features with $3{\times}3$ averaging and a 1{,}024-patch greedy coreset drawn from at most 20k random fit patches. The standard PatchCore resizes to 256 and center-crops 224. It uses Wide-ResNet-50 layer-2/3 features with $3{\times}3$ averaging and a greedy k-center coreset of 10\% of all fit patches, selected in a 128-d random projection. All three score an image by its maximum patch nearest-neighbour distance without reweighting. Clean image AUROC on the audit sets is \MvRnAucRawClean/\MvWrnAucRawClean/\MvPcAucRawClean\% on MVTec AD, \ViRnAucRawClean/\ViWrnAucRawClean/\ViPcAucRawClean\% on VisA and \ConfAucRnOneEight/\ConfAucWrnFiveZero/\ConfAucPcstd\% on the confirmatory categories (RN18-lite/WRN50-lite/PatchCore).

\paragraph{Policies.} Every adaptive policy classifies the current item before observing it, uses a window of 128 items, starts after 64 and updates every 16. The ten baselines are the following:
\begin{itemize}
\item fixed source quantile;
\item augmentation-pooled quantile (calibration scores pooled over the four darkening augmentations);
\item rolling 95\% quantile;
\item slow quantile (EMA);
\item bounded recalibration, the quantile target clipped to $\tau_0\pm c$ calibration MADs and then EMA, and the same without EMA;
\item median/MAD;
\item prior-corrected quantile: estimate $\pi$ from exceedances of $\tau_0$ and track the $(1-\hat\pi)(1-\alpha)$ quantile~\citep{saerens2002adjusting};
\item plain tail anchor (\cref{eq:anchor}) with $r=.5$, the value selected in Study 1;
\item per-image bulk correction, $s-\hat\beta(b-m_0)$ with a static threshold, where $m_0$ is the calibration median of $b$.
\end{itemize}
CTA uses $\pi_{\max}=0.9$. Policies never receive labels; the implementation raises an error if an item carries one.

\section{Study 1: BAT}
\label{app:study1}
\paragraph{Design and freeze.} The design document was written before any selection. It fixes BAT, its candidate grid (bulk quantile $p\in\{.1,.25,.5\}$, pooling quantile $r\in\{.25,.5\}$, slope $\hat\beta$ or 1), the selection rule (lowest WBE over A--D on the MVTec AD categories bottle, carpet and screw), the conditions and four VisA hypotheses. Its SHA-256 (prefix \texttt{3ff87b1d8815}) is stored in each freeze record, and the evaluation code refuses to run if the document or the policy code changed afterwards.
\begin{itemize}
\item \textbf{Light detectors.} Both selected $p{=}.5$, $r{=}.5$ and the fitted slope for BAT, and $r{=}.5$ for the plain tail anchor. VisA finished downloading after both freezes and was evaluated once.
\item \textbf{Standard PatchCore.} It was added after the VisA results of the light detectors had been seen, with the same rule ($p{=}.1$, $r{=}.5$, fitted slope). Its numbers are a replication under a frozen method, not a registered test.
\end{itemize}

\begin{table}[H]
\caption{Study 1, VisA hypotheses (registered for the two light detectors; $^\ddagger$PatchCore shown for completeness). H1--H2b: WBE over A--D, BAT minus the reference; H3: FNR in C, BAT minus Fixed. Points with paired category-bootstrap 95\% intervals. \checkmark: supported by the point estimate, as registered.}
\label{tab:hyp}
\centering\scriptsize\setlength{\tabcolsep}{3pt}
\resizebox{\textwidth}{!}{% Generated by claude_ext/iclr_report.py
\begin{tabular}{@{}l ccc@{}}
\toprule
VisA comparison & RN18-lite & WRN50-lite & PatchCore$^{\ddagger}$ \\
\midrule
H1: WBE$_{\mathrm{A\text{--}D}}$ vs Fixed & $-1.3$ [$-4.4$, $+0.6$] \checkmark & $-6.4$ [$-10.8$, $-2.1$] \checkmark & $-11.7$ [$-16.4$, $-7.0$] \checkmark \\
H2a: WBE$_{\mathrm{A\text{--}D}}$ vs Bounded & $-5.0$ [$-6.4$, $-3.2$] \checkmark & $-4.6$ [$-7.4$, $-3.5$] \checkmark & $-4.6$ [$-7.3$, $-2.3$] \checkmark \\
H2b: WBE$_{\mathrm{A\text{--}D}}$ vs Tail anchor $r{=}.5$ & $-1.8$ [$-2.6$, $-0.7$] \checkmark & $-1.8$ [$-3.7$, $+0.7$] \checkmark & $-1.9$ [$-3.5$, $-0.4$] \checkmark \\
H3: FNR in C vs Fixed ($\le +2$) & $+1.1$ [$+0.3$, $+1.9$] \checkmark & $+1.4$ [$+0.6$, $+2.3$] \checkmark & $+2.8$ [$+1.2$, $+5.0$] $\times$ \\
\bottomrule
\end{tabular}
}
\end{table}

\begin{table}[H]
\caption{Study 1: WBE (\%) over eight conditions on the 12 held-out MVTec AD categories and on VisA, and its average over all conditions and over A--D. Bold: best; underline: second. $^\dagger$This quantile was singled out after the results were seen (the development rule chose $r{=}.5$); it motivated Study 2.}
\label{tab:study1}
\centering\scriptsize\setlength{\tabcolsep}{3.6pt}
\resizebox{\textwidth}{!}{% Generated by claude_ext/iclr_report.py
\begin{tabular}{@{}l ccc ccc cc@{}}
\toprule
 & \multicolumn{3}{c}{MVTec AD} & \multicolumn{3}{c}{VisA} & \multicolumn{2}{c}{Average} \\
\cmidrule(lr){2-4}\cmidrule(lr){5-7}\cmidrule(l){8-9}
Policy & RN18-l & WRN50-l & PatchC. & RN18-l & WRN50-l & PatchC. & all & A--D \\
\midrule
Fixed source quantile & 14.1 & 21.0 & 20.7 & 23.5 & 30.0 & 31.3 & 23.4 & 23.1 \\
Augmentation-pooled & 13.0 & 18.4 & 15.7 & 24.0 & 29.3 & 26.6 & 21.2 & 19.4 \\
\midrule
Rolling quantile & 47.6 & 46.1 & 46.0 & 45.9 & 47.0 & 46.6 & 46.5 & 41.3 \\
Bounded (cap + EMA) & 15.2 & 17.8 & 13.2 & 26.0 & 28.5 & 25.9 & 21.1 & 19.9 \\
Median/MAD & 47.7 & 48.7 & 48.8 & 42.4 & 44.1 & 44.9 & 46.1 & 24.8 \\
Prior-corrected quantile & 14.5 & 20.2 & 18.3 & \underline{22.9} & 29.6 & 30.2 & 22.6 & 22.4 \\
\midrule
Per-image bulk correction & \underline{12.2} & 14.2 & \underline{11.9} & 25.0 & 28.8 & 26.6 & 19.8 & 16.8 \\
\midrule
Tail anchor, $r{=}.5$ (dev.-selected) & 29.5 & 28.0 & 29.5 & 28.8 & 32.4 & 30.3 & 29.8 & 17.1 \\
BAT: bulk anchor (ours) & \textbf{12.0} & \underline{13.3} & 12.2 & 22.9 & \underline{26.3} & \underline{24.5} & \underline{18.5} & \textbf{16.0} \\
Tail anchor, $r{=}.1^{\dagger}$ (post hoc) & 12.4 & \textbf{11.6} & \textbf{9.9} & \textbf{22.4} & \textbf{25.6} & \textbf{21.8} & \textbf{17.3} & \underline{16.4} \\
\bottomrule
\end{tabular}
}
\end{table}

\begin{figure}[H]
\centering
\includegraphics[width=.92\textwidth]{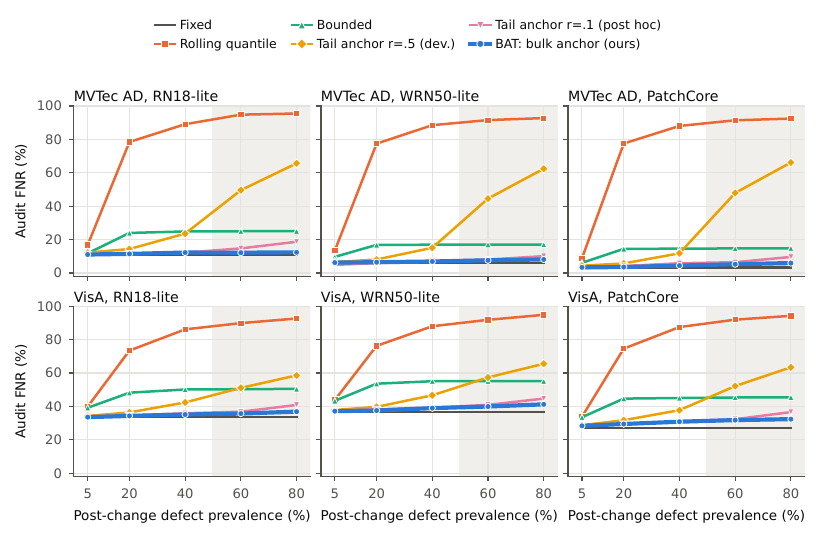}
\caption{Study 1: audit FNR as the post-change defect rate grows with appearance unchanged, on the 12 held-out MVTec AD categories and on VisA (shaded: 60--80\%, not used for selection).}
\label{fig:study1}
\end{figure}

\paragraph{Outcome.} All \HypRegisteredTotal\ registered hypotheses hold in the point estimate, \HypCiHeld\ of the \HypCiTotal\ WBE comparisons with an interval that excludes zero (\cref{tab:hyp}). BAT has the lowest average WBE of the eleven frozen policies (\BatAvgWbeAll\% vs.\ \BestBaselineAvgWbeAll\%, \cref{tab:study1}). A plain tail anchor at $r{=}.1$, singled out with hindsight, did better on average (\LtaTenAvgWbeAll\%) because it corrected the B$_\mathrm{u}$ shifts more fully (FPR \LtaTenAvgFprBu\% vs.\ \BatAvgFprBu\%), while its FNR rose more with prevalence.

\section{Study 2: CTA}
\label{app:study2}
\paragraph{Selection and freeze.} The design document of Study 2 (SHA-256 prefix \texttt{4977d3f4b806}) was written after Study 1 and after a three-category prototype of the candidates, and before the candidates were run on the development pool. It fixes the six CTA candidates ($\hat\pi$ from CTA's own alarms or from BAT's alarms; $r\in\{.05,.1,.25\}$), the selection rule, the confirmatory datasets and splits, the four new shifts and the hypotheses P1--P6. The rule takes, among the candidates whose mean WBE over the six development settings is within 0.25 points of the best, the one with the smallest mean rise in FNR from A to C$_{80}$. All six candidates had a mean WBE of 17.5--17.8\%, and the rule selected the self-consistent estimator with $r=.05$. The freeze records the document hash, the code hashes and the development results. Statistics for the confirmatory datasets were extracted and evaluated only after the freeze, and the evaluation was run once.

\begin{table}[H]
\caption{Study 2, registered hypotheses on the \ConfCategories\ pooled confirmatory categories. Differences in points with paired category-bootstrap 95\% intervals (2{,}000 resamples). WBE is over ten conditions; ``tail'' is the plain tail anchor with CTA's $r$. \checkmark: supported by the point estimate, as registered.}
\label{tab:hyp2}
\centering\scriptsize\setlength{\tabcolsep}{3pt}
\resizebox{\textwidth}{!}{% Generated by claude_ext/v2_report.py
\begin{tabular}{@{}l ccc@{}}
\toprule
Hypothesis (points) & RN18-lite & WRN50-lite & PatchCore \\
\midrule
P1. WBE: CTA $-$ BAT $<0$ & $+0.1$ [$-1.2$, $+1.1$] $\times$ & $-0.6$ [$-2.1$, $+0.4$] \checkmark & $-0.3$ [$-3.1$, $+2.3$] \checkmark \\
P2. WBE: CTA $-$ Fixed $<0$ & $+0.1$ [$-2.8$, $+2.2$] $\times$ & $-3.2$ [$-7.3$, $-0.0$] \checkmark & $-3.2$ [$-9.5$, $+2.8$] \checkmark \\
P3. WBE: CTA $-$ Bounded $<0$ & $-2.7$ [$-5.7$, $-0.8$] \checkmark & $-4.9$ [$-9.4$, $-2.2$] \checkmark & $-2.3$ [$-4.3$, $-0.3$] \checkmark \\
P4. WBE: CTA $-$ Per-image $<0$ & $-1.3$ [$-4.1$, $+1.1$] \checkmark & $-2.0$ [$-5.2$, $+0.0$] \checkmark & $-1.5$ [$-5.9$, $+2.0$] \checkmark \\
P5. FNR rise A$\to$C$_{80}$: CTA $-$ tail $<0$ & $-1.5$ [$-2.5$, $-0.6$] \checkmark & $-2.1$ [$-5.0$, $-0.5$] \checkmark & $-2.0$ [$-4.3$, $-0.5$] \checkmark \\
P6. WBE: CTA $-$ tail $\le +1.0$ & $-0.8$ [$-1.4$, $-0.0$] \checkmark & $-0.7$ [$-1.6$, $+0.1$] \checkmark & $-0.6$ [$-1.0$, $-0.3$] \checkmark \\
\bottomrule
\end{tabular}
}
\end{table}

\begin{table}[H]
\caption{Study 2: WBE (\%) over ten conditions per confirmatory dataset. Bold: best label-free policy among those shown; underline: second.}
\label{tab:datasets}
\centering\scriptsize\setlength{\tabcolsep}{3pt}
\resizebox{\textwidth}{!}{% Generated by claude_ext/v2_report.py
\begin{tabular}{@{}l ccc ccc ccc@{}}
\toprule
 & \multicolumn{3}{c}{AutoVI} & \multicolumn{3}{c}{BTAD} & \multicolumn{3}{c}{MVTec LOCO} \\
\cmidrule(lr){2-4}\cmidrule(lr){5-7}\cmidrule(l){8-10}
Policy & RN18-l & WRN50-l & PatchC. & RN18-l & WRN50-l & PatchC. & RN18-l & WRN50-l & PatchC. \\
\midrule
Fixed & \textbf{34.1} & \textbf{33.6} & \textbf{28.0} & 21.5 & 26.3 & 28.2 & 32.8 & 35.4 & 34.6 \\
Rolling quantile & 48.3 & 48.8 & 46.7 & 47.1 & 46.5 & 46.9 & 44.3 & 45.3 & 46.0 \\
Bounded & 41.9 & 40.8 & 32.2 & 18.0 & 21.8 & 18.6 & 34.1 & 34.7 & 33.1 \\
Per-image & \underline{35.0} & 34.5 & 30.3 & 21.6 & 25.4 & 22.5 & 35.4 & 31.7 & 30.5 \\
BAT & 35.4 & \underline{34.1} & \underline{30.1} & 16.9 & 19.5 & 19.0 & 33.8 & 31.3 & 29.4 \\
Tail anchor $r{=}.05$ & 37.7 & 35.2 & 33.6 & \underline{16.3} & \underline{17.5} & \underline{13.6} & \underline{32.7} & \underline{30.9} & \underline{29.3} \\
CTA & 36.7 & 34.4 & 33.1 & \textbf{15.6} & \textbf{16.8} & \textbf{12.4} & \textbf{32.6} & \textbf{30.8} & \textbf{28.9} \\
\midrule
\textit{Oracle (labels)} & 40.0 & 39.8 & 30.8 & 13.5 & 15.5 & 13.1 & 31.5 & 29.0 & 26.1 \\
\bottomrule
\end{tabular}
}
\end{table}

\begin{table}[H]
\caption{Study 2: audit FPR and FNR (\%) per condition on the pooled confirmatory categories, averaged over the three detectors.}
\label{tab:profile2}
\centering\scriptsize\setlength{\tabcolsep}{4pt}
% Generated by claude_ext/v2_report.py
\begin{tabular}{@{}l cc cc c c cc cc@{}}
\toprule
 & \multicolumn{2}{c}{A} & \multicolumn{2}{c}{B} & C & C$_{80}$ & \multicolumn{2}{c}{B$_\mathrm{u}$} & \multicolumn{2}{c}{B$_\mathrm{n}$} \\
\cmidrule(lr){2-3}\cmidrule(lr){4-5}\cmidrule(lr){6-6}\cmidrule(lr){7-7}\cmidrule(lr){8-9}\cmidrule(l){10-11}
Policy & FPR & FNR & FPR & FNR & FNR & FNR & FPR & FNR & FPR & FNR \\
\midrule
Fixed & 6.2 & 43.3 & 28.4 & 33.7 & 43.3 & 43.3 & 22.2 & 35.6 & 21.7 & 35.4 \\
Rolling quantile & 3.6 & 53.3 & 4.0 & 55.8 & 84.1 & 91.8 & 3.7 & 54.9 & 4.5 & 52.5 \\
Bounded & 3.2 & 52.1 & 7.7 & 51.1 & 59.5 & 61.4 & 7.5 & 50.1 & 7.7 & 48.8 \\
Per-image & 6.0 & 46.2 & 5.6 & 51.9 & 46.2 & 46.2 & 10.1 & 49.5 & 7.3 & 53.7 \\
BAT & 5.4 & 45.0 & 4.3 & 50.1 & 45.6 & 47.5 & 8.9 & 47.3 & 6.1 & 51.6 \\
Tail anchor & 5.4 & 45.2 & 3.7 & 52.8 & 46.2 & 48.7 & 4.8 & 49.9 & 3.1 & 52.8 \\
\textbf{CTA} & 5.4 & 45.1 & 3.7 & 52.7 & 45.8 & 46.8 & 4.9 & 49.8 & 3.1 & 52.7 \\
\midrule
\textit{Oracle (labels)} & 5.3 & 47.8 & 5.2 & 52.3 & 47.8 & 47.8 & 5.2 & 49.7 & 5.9 & 47.5 \\
\bottomrule
\end{tabular}

\end{table}

\begin{table}[H]
\caption{Study 2: all tail-anchor and CTA variants on the pooled confirmatory categories. The variants were part of the frozen evaluation; only the first CTA row is the registered method.}
\label{tab:ablation2}
\centering\scriptsize\setlength{\tabcolsep}{4pt}
% Generated by claude_ext/v2_report.py
\begin{tabular}{@{}l ccc c c c@{}}
\toprule
 & \multicolumn{4}{c}{WBE over ten conditions} & FNR rise & FPR \\
\cmidrule(lr){2-5}
Variant & RN18-l & WRN50-l & PatchC. & Avg. & A$\to$C$_{80}$ & B$_\mathrm{n}$ \\
\midrule
Tail anchor, $r{=}.05$ & 31.2 & 29.9 & 27.8 & 29.6 & +3.5 & 3.1 \\
Tail anchor, $r{=}.1$ & 32.1 & 31.0 & 28.7 & 30.6 & +5.7 & 3.0 \\
Tail anchor, $r{=}.25$ & 35.5 & 35.0 & 33.3 & 34.6 & +17.7 & 2.8 \\
\midrule
CTA self, $r{=}.05$ (frozen choice) & 30.4 & 29.2 & 27.2 & 28.9 & +1.7 & 3.1 \\
CTA self, $r{=}.1$ & 30.7 & 29.6 & 27.6 & 29.3 & +2.0 & 3.1 \\
CTA self, $r{=}.25$ & 31.9 & 30.3 & 28.2 & 30.2 & +4.6 & 2.8 \\
CTA bat, $r{=}.05$ & 30.3 & 29.0 & 26.9 & 28.7 & +1.7 & 3.2 \\
CTA bat, $r{=}.1$ & 30.4 & 29.2 & 27.2 & 28.9 & +2.0 & 3.2 \\
CTA bat, $r{=}.25$ & 30.6 & 29.7 & 27.3 & 29.2 & +2.7 & 3.3 \\
\bottomrule
\end{tabular}

\end{table}

\begin{table}[H]
\caption{Development pool of Study 2: WBE (\%) over eight conditions (without B$_\mathrm{n}$, D$_\mathrm{n}$) and the rise in FNR from A to C$_{80}$ (points, averaged over the six settings). All of these images had been used in Study 1, and CTA's configuration was selected on them.}
\label{tab:dev}
\centering\scriptsize\setlength{\tabcolsep}{4pt}
% Generated by claude_ext/v2_report.py
\begin{tabular}{@{}l ccc ccc cc@{}}
\toprule
 & \multicolumn{3}{c}{MVTec AD (15 cat.)} & \multicolumn{3}{c}{VisA (12 cat.)} & & FNR rise \\
\cmidrule(lr){2-4}\cmidrule(lr){5-7}
Policy & RN18-l & WRN50-l & PatchC. & RN18-l & WRN50-l & PatchC. & Avg. & A$\to$C$_{80}$ \\
\midrule
Fixed & 15.7 & 22.7 & 22.1 & 23.5 & 30.0 & 31.3 & 24.2 & +0.0 \\
Rolling quantile & 46.9 & 45.8 & 45.9 & 45.9 & 47.0 & 46.6 & 46.4 & +65.4 \\
Bounded & 16.1 & 17.9 & 14.5 & 26.0 & 28.5 & 25.9 & 21.5 & +10.4 \\
Per-image & 13.3 & 15.4 & 13.3 & 25.0 & 28.8 & 26.6 & 20.4 & +0.0 \\
BAT & 13.2 & 14.4 & 13.4 & 22.9 & 26.3 & 24.5 & 19.1 & +2.3 \\
Tail anchor $r{=}.05$ & \textbf{13.0} & \textbf{13.2} & \textbf{10.8} & \underline{22.1} & \underline{25.2} & \underline{21.6} & 17.6 & +3.6 \\
Tail anchor $r{=}.1$ & 13.0 & \underline{13.2} & \underline{10.9} & 22.4 & 25.6 & 21.8 & 17.8 & +5.0 \\
CTA & \underline{13.0} & 13.4 & 11.0 & \textbf{21.8} & \textbf{24.8} & \textbf{21.4} & 17.5 & +1.8 \\
\bottomrule
\end{tabular}

\end{table}

\paragraph{Deviations.} The oracle that recalibrates with labelled normal images was not part of the registered analysis; we added it after the confirmatory run to interpret the results. Nothing else was changed after the freeze.

\section{Mechanism example}
\label{app:mechanism}
\begin{figure}[H]
\centering
\includegraphics[width=\textwidth]{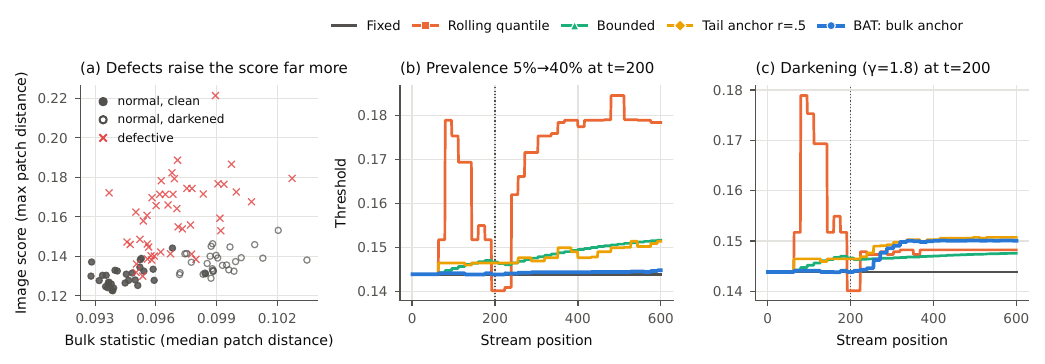}
\caption{One illustrative stream of Study 1 (MVTec AD \textit{cable}, RN18-lite, seed 0). (a) Defects raise the image score far more than the bulk statistic, while darkening (open circles) shifts the bulk of normal images. (b) When only the defect rate rises at $t{=}200$, the rolling quantile, bounded recalibration and the tail anchor with $r{=}.5$ lift the threshold; BAT stays at the source threshold. (c) When only the appearance changes, the anchors follow it.}
\label{fig:mechanism}
\end{figure}

\section{Full per-condition results of Study 2}
\label{app:full}
% Generated by claude_ext/v2_report.py
\begin{table}[H]
\centering
\caption{Confirmatory datasets pooled (14 categories), RN18-lite: audit FPR/FNR (\%) per condition and worst balanced error.}
\resizebox{\textwidth}{!}{%
\begin{tabular}{@{}l cccccccccc c@{}}
\toprule
Policy & A & B & C & D & C$_{80}$ & D$_{80}$ & B$_{\mathrm{u}}$ & D$_{\mathrm{u}}$ & B$_{\mathrm{n}}$ & D$_{\mathrm{n}}$ & WBE \\
\midrule
Fixed source quantile & 8.0/48.0 & 15.8/44.9 & 8.0/48.0 & 15.8/44.9 & 8.0/48.0 & 15.8/44.9 & 14.6/45.2 & 14.6/45.2 & 12.1/46.8 & 12.1/46.8 & 30.4 \\
Augmentation-pooled & 5.1/54.2 & 7.1/51.6 & 5.1/54.2 & 7.1/51.6 & 5.1/54.2 & 7.1/51.6 & 7.1/51.5 & 7.1/51.5 & 6.1/53.6 & 6.1/53.6 & 29.9 \\
Rolling quantile & 5.0/56.4 & 5.2/58.3 & 2.4/83.8 & 2.5/84.7 & 1.9/90.7 & 2.1/91.0 & 4.2/57.9 & 2.2/84.8 & 5.0/56.7 & 2.0/84.5 & 46.6 \\
Slow quantile (EMA) & 4.1/57.3 & 4.6/58.7 & 2.5/73.5 & 2.8/74.1 & 1.9/79.2 & 2.3/79.0 & 4.1/57.6 & 2.5/73.2 & 4.9/57.7 & 2.3/74.0 & 40.7 \\
Bounded (cap + EMA) & 4.4/55.3 & 6.4/55.9 & 2.7/60.4 & 4.5/60.9 & 2.2/61.4 & 4.0/62.2 & 5.2/55.2 & 4.0/59.6 & 7.3/54.9 & 5.9/60.4 & 33.1 \\
Bounded, no EMA & 5.0/56.1 & 6.1/57.0 & 2.5/66.1 & 3.7/65.4 & 2.1/67.6 & 3.4/66.7 & 4.6/56.7 & 3.1/64.2 & 7.0/55.0 & 4.7/65.9 & 35.3 \\
Median/MAD & 6.5/50.9 & 6.2/54.3 & 2.2/68.8 & 2.6/69.0 & 1.4/88.1 & 1.8/87.9 & 5.0/54.3 & 2.2/71.0 & 5.7/52.5 & 2.3/69.4 & 44.8 \\
Prior-corrected quantile & 7.4/49.1 & 14.8/44.9 & 7.5/50.0 & 14.5/45.8 & 8.1/49.0 & 14.4/46.0 & 13.7/45.6 & 13.8/46.1 & 11.9/45.6 & 11.0/47.4 & 30.2 \\
Per-image bulk correction & 7.4/53.1 & 6.3/55.7 & 7.4/53.1 & 6.3/55.7 & 7.4/53.1 & 6.3/55.7 & 8.1/54.9 & 8.1/54.9 & 6.0/57.3 & 6.0/57.3 & 31.7 \\
Tail anchor, $r{=}.5$ & 6.5/50.4 & 5.3/54.2 & 4.3/57.1 & 3.4/61.3 & 1.9/75.5 & 1.7/76.9 & 5.2/53.8 & 3.2/60.6 & 4.4/54.1 & 2.8/61.3 & 39.3 \\
BAT: bulk anchor & 7.2/49.9 & 5.6/53.0 & 6.9/50.4 & 5.5/53.7 & 5.9/52.5 & 5.0/55.6 & 6.8/51.8 & 6.3/52.6 & 5.6/54.6 & 5.4/55.1 & 30.3 \\
Tail anchor, $r{=}.05$ & 7.3/50.1 & 4.9/54.7 & 6.8/50.9 & 4.7/55.3 & 5.6/53.2 & 4.1/58.2 & 5.3/53.0 & 4.9/53.9 & 4.2/55.1 & 3.8/55.8 & 31.2 \\
Tail anchor, $r{=}.1$ & 7.1/50.1 & 5.0/54.5 & 6.6/51.3 & 4.8/55.6 & 4.8/55.3 & 3.9/60.2 & 5.4/52.9 & 4.9/54.2 & 4.1/54.8 & 3.6/55.9 & 32.1 \\
Tail anchor, $r{=}.25$ & 6.9/50.4 & 5.0/54.8 & 5.8/52.2 & 4.5/56.7 & 3.4/65.1 & 3.1/68.0 & 5.3/53.6 & 4.4/55.7 & 3.8/54.9 & 3.5/56.6 & 35.5 \\
{CTA (ours)} & 7.4/50.1 & 4.9/54.6 & 6.9/50.7 & 4.8/55.0 & 6.2/51.7 & 4.4/56.5 & 5.4/52.9 & 5.1/53.5 & 4.2/55.1 & 4.0/55.5 & 30.4 \\
\textit{Oracle (labels)} & 5.7/53.5 & 6.2/54.9 & 5.7/53.5 & 6.2/54.9 & 5.7/53.5 & 6.2/54.9 & 5.2/54.0 & 5.2/54.0 & 5.9/52.9 & 5.9/52.9 & 30.5 \\
\bottomrule
\end{tabular}}
\end{table}

\begin{table}[H]
\centering
\caption{Confirmatory datasets pooled (14 categories), WRN50-lite: audit FPR/FNR (\%) per condition and worst balanced error.}
\resizebox{\textwidth}{!}{%
\begin{tabular}{@{}l cccccccccc c@{}}
\toprule
Policy & A & B & C & D & C$_{80}$ & D$_{80}$ & B$_{\mathrm{u}}$ & D$_{\mathrm{u}}$ & B$_{\mathrm{n}}$ & D$_{\mathrm{n}}$ & WBE \\
\midrule
Fixed source quantile & 5.6/45.9 & 31.1/33.6 & 5.6/45.9 & 31.1/33.6 & 5.6/45.9 & 31.1/33.6 & 26.1/35.6 & 26.1/35.6 & 25.0/35.5 & 25.0/35.5 & 32.4 \\
Augmentation-pooled & 2.0/62.5 & 6.8/52.6 & 2.0/62.5 & 6.8/52.6 & 2.0/62.5 & 6.8/52.6 & 9.3/53.1 & 9.3/53.1 & 7.4/54.3 & 7.4/54.3 & 32.2 \\
Rolling quantile & 3.8/55.6 & 4.2/57.7 & 1.8/84.5 & 1.8/85.1 & 1.6/92.3 & 1.7/92.0 & 4.1/57.6 & 1.7/85.0 & 4.7/55.5 & 1.6/85.2 & 46.9 \\
Slow quantile (EMA) & 3.0/57.7 & 3.5/58.6 & 1.7/81.5 & 1.9/80.8 & 1.4/89.1 & 1.7/87.7 & 3.6/58.3 & 1.7/81.3 & 3.6/56.7 & 1.7/81.5 & 45.2 \\
Bounded (cap + EMA) & 3.3/56.1 & 7.4/53.4 & 1.9/63.9 & 6.1/59.2 & 1.6/66.5 & 6.0/60.6 & 8.1/53.5 & 6.9/58.9 & 8.4/52.0 & 6.6/59.1 & 34.0 \\
Bounded, no EMA & 3.9/54.3 & 7.3/53.7 & 1.9/64.1 & 5.6/60.3 & 1.8/66.6 & 5.4/61.9 & 8.4/53.0 & 6.7/59.8 & 9.0/51.4 & 6.4/59.8 & 34.2 \\
Median/MAD & 5.1/48.8 & 5.0/54.4 & 1.9/66.8 & 2.4/68.8 & 1.0/87.1 & 1.5/86.4 & 4.3/54.8 & 1.8/70.3 & 6.2/49.1 & 2.5/66.3 & 44.1 \\
Prior-corrected quantile & 5.9/45.5 & 29.5/34.6 & 5.1/46.5 & 28.9/35.0 & 5.1/46.6 & 27.3/34.9 & 24.7/36.5 & 24.1/37.0 & 24.4/35.8 & 23.6/36.7 & 32.1 \\
Per-image bulk correction & 6.1/46.9 & 5.2/53.5 & 6.1/46.9 & 5.2/53.5 & 6.1/46.9 & 5.2/53.5 & 11.0/50.6 & 11.0/50.6 & 8.9/53.3 & 8.9/53.3 & 31.1 \\
Tail anchor, $r{=}.5$ & 4.7/47.7 & 3.1/53.4 & 3.0/55.7 & 2.1/60.9 & 1.2/75.9 & 1.0/76.7 & 4.1/52.6 & 2.5/60.5 & 3.4/51.4 & 1.9/59.8 & 38.8 \\
BAT: bulk anchor & 4.7/47.0 & 3.9/51.0 & 4.5/47.8 & 3.6/52.1 & 4.0/50.6 & 3.2/55.1 & 9.8/48.4 & 9.3/49.4 & 6.7/52.1 & 6.5/53.0 & 29.7 \\
Tail anchor, $r{=}.05$ & 4.9/47.2 & 3.6/53.2 & 4.4/48.5 & 3.2/54.2 & 3.6/50.9 & 2.5/57.3 & 4.7/51.8 & 4.3/52.7 & 3.5/53.5 & 3.0/54.3 & 29.9 \\
Tail anchor, $r{=}.1$ & 4.8/47.4 & 3.5/53.4 & 4.3/48.5 & 2.9/54.6 & 3.3/52.8 & 2.2/59.9 & 4.5/52.0 & 4.0/53.1 & 3.2/53.3 & 2.7/54.3 & 31.0 \\
Tail anchor, $r{=}.25$ & 4.8/47.3 & 3.1/53.5 & 3.8/49.3 & 2.5/56.1 & 1.9/63.2 & 1.3/68.7 & 4.4/52.3 & 3.6/54.8 & 2.8/52.9 & 2.3/54.9 & 35.0 \\
{CTA (ours)} & 4.9/47.2 & 3.7/53.1 & 4.6/48.1 & 3.5/53.8 & 4.3/48.8 & 3.1/55.2 & 4.7/51.7 & 4.5/52.2 & 3.5/53.4 & 3.3/54.1 & 29.2 \\
\textit{Oracle (labels)} & 5.1/52.8 & 5.4/56.1 & 5.1/52.8 & 5.4/56.1 & 5.1/52.8 & 5.4/56.1 & 5.3/54.7 & 5.3/54.7 & 5.6/52.7 & 5.6/52.7 & 30.7 \\
\bottomrule
\end{tabular}}
\end{table}

\begin{table}[H]
\centering
\caption{Confirmatory datasets pooled (14 categories), PatchCore: audit FPR/FNR (\%) per condition and worst balanced error.}
\resizebox{\textwidth}{!}{%
\begin{tabular}{@{}l cccccccccc c@{}}
\toprule
Policy & A & B & C & D & C$_{80}$ & D$_{80}$ & B$_{\mathrm{u}}$ & D$_{\mathrm{u}}$ & B$_{\mathrm{n}}$ & D$_{\mathrm{n}}$ & WBE \\
\midrule
Fixed source quantile & 5.1/36.1 & 38.2/22.5 & 5.1/36.1 & 38.2/22.5 & 5.1/36.1 & 38.2/22.5 & 25.8/26.0 & 25.8/26.0 & 27.9/24.0 & 27.9/24.0 & 30.4 \\
Augmentation-pooled & 1.2/57.5 & 6.4/49.0 & 1.2/57.5 & 6.4/49.0 & 1.2/57.5 & 6.4/49.0 & 7.8/49.0 & 7.8/49.0 & 6.2/49.3 & 6.2/49.3 & 29.4 \\
Rolling quantile & 2.1/47.9 & 2.5/51.5 & 0.7/83.9 & 1.0/84.4 & 0.6/92.2 & 0.9/91.5 & 2.9/49.1 & 1.0/83.8 & 3.7/45.2 & 1.0/83.6 & 46.4 \\
Slow quantile (EMA) & 1.7/49.6 & 2.5/51.9 & 0.6/79.8 & 1.2/79.6 & 0.5/88.1 & 1.1/87.2 & 3.0/49.9 & 1.2/79.6 & 3.2/46.4 & 1.2/78.8 & 44.3 \\
Bounded (cap + EMA) & 2.0/45.0 & 9.4/44.1 & 1.0/54.1 & 8.3/49.5 & 0.8/56.2 & 8.1/50.8 & 9.2/41.5 & 8.0/48.4 & 7.3/39.5 & 5.2/48.1 & 29.5 \\
Bounded, no EMA & 2.3/44.4 & 8.7/44.8 & 1.0/54.7 & 7.5/50.6 & 0.9/57.1 & 7.4/52.2 & 9.1/41.3 & 7.7/49.3 & 7.3/39.4 & 5.1/49.3 & 29.8 \\
Median/MAD & 3.3/45.7 & 3.2/51.0 & 1.0/66.4 & 1.1/67.9 & 0.3/88.0 & 0.4/88.0 & 3.3/49.5 & 0.9/69.5 & 3.7/44.2 & 1.2/65.0 & 44.2 \\
Prior-corrected quantile & 4.1/38.1 & 36.7/23.6 & 4.3/38.6 & 36.2/23.8 & 4.2/38.5 & 34.1/23.9 & 23.8/26.9 & 23.5/27.2 & 26.0/24.6 & 25.8/25.1 & 30.1 \\
Per-image bulk correction & 4.6/38.7 & 5.3/46.6 & 4.6/38.7 & 5.3/46.6 & 4.6/38.7 & 5.3/46.6 & 11.1/43.1 & 11.1/43.1 & 6.9/50.4 & 6.9/50.4 & 28.7 \\
Tail anchor, $r{=}.5$ & 3.3/40.1 & 1.8/50.9 & 1.7/51.2 & 1.0/58.2 & 0.3/75.5 & 0.3/76.9 & 3.8/46.4 & 2.0/55.6 & 1.9/48.1 & 1.0/55.9 & 38.6 \\
BAT: bulk anchor & 4.3/38.2 & 3.6/46.2 & 4.0/38.7 & 3.4/46.8 & 3.8/39.5 & 3.2/47.9 & 10.2/41.8 & 9.8/42.3 & 5.8/48.3 & 5.6/49.3 & 27.5 \\
Tail anchor, $r{=}.05$ & 3.8/38.2 & 2.5/50.4 & 3.6/39.2 & 2.1/51.3 & 2.4/41.9 & 1.4/54.2 & 4.6/44.9 & 3.9/46.4 & 1.6/49.7 & 1.4/50.4 & 27.8 \\
Tail anchor, $r{=}.1$ & 4.2/38.5 & 2.3/50.5 & 3.5/39.7 & 2.0/51.8 & 1.9/45.0 & 1.1/56.2 & 4.4/44.9 & 3.8/46.9 & 1.7/49.0 & 1.4/50.2 & 28.7 \\
Tail anchor, $r{=}.25$ & 3.8/38.1 & 2.0/50.7 & 2.6/41.5 & 1.6/52.6 & 0.7/60.5 & 0.6/65.9 & 4.2/45.2 & 3.1/48.3 & 1.8/48.4 & 1.2/50.5 & 33.3 \\
{CTA (ours)} & 3.8/38.1 & 2.6/50.3 & 3.8/38.5 & 2.4/50.8 & 3.3/39.8 & 1.9/52.4 & 4.7/44.8 & 4.3/45.7 & 1.7/49.6 & 1.6/50.0 & 27.2 \\
\textit{Oracle (labels)} & 5.1/37.1 & 4.0/46.1 & 5.1/37.1 & 4.0/46.1 & 5.1/37.1 & 4.0/46.1 & 5.3/40.2 & 5.3/40.2 & 6.3/36.9 & 6.3/36.9 & 25.0 \\
\bottomrule
\end{tabular}}
\end{table}

\section{Study 3: real illumination change}
\label{app:study3}
\paragraph{Data.} M2AD~\citep{cao2025m2ad} photographs every specimen from 12 turntable views under 10 illumination configurations (four bar lights and a ring light, alone or combined), distributed at $1024{\times}1024$ pixels. A category has 30 normal training specimens (29 for one category) and 70 test specimens, 50 of them defective (49 for one category). We follow the official M2AD-Invariant protocol for image labels. An image is defective if a defect is annotated in its view, and images flagged as not detectable are excluded (\RealExcludedImages\ of the \RealTestImages\ test images). Defect-free views of defective specimens count as normal (\RealNormalViewShare\% of the normal test images). Roles are assigned per specimen, so that all 120 images of an object share a role: 40\% of the training specimens calibrate, the rest fill the memory bank, and the normal and the defective test specimens are each split in half into a stream pool and an audit set. The memory bank and the calibration set of a unit are the training specimens under its illumination (216 and 144 images; 204 fit images for the category with 29 training specimens). AeBAD-S~\citep{zhang2023aebad} has 521 normal training images and test images in four domains: \emph{same} (the training conditions) and \emph{illumination}, \emph{background} and \emph{view}. Its stream starts in \emph{same} and changes to one of the other three. With a single category there is no category bootstrap, so AeBAD-S is reported descriptively, without hypotheses. The audit set of its illumination domain has only \AebadAuditNormalsIllumination\ normal images.

\paragraph{Conditions and analysis.} With the nine targets of a unit and the defect rates of Study 2, a unit of M2AD has 50 scenarios (AeBAD-S: 20), each with five seeds. Within a category all sources, targets, rates and seeds of a condition are averaged, and categories have equal weight. The oracle deviation of a condition is the mean of the per-run deviations. WBE and OD are the largest category-macro balanced error and oracle deviation over the six conditions. The nine hypotheses are P1--P6 of Study 2 with these conditions and three new ones: CTA brings the FPR after an illumination change closer to 5\% than the fixed threshold (P7), and its OD is lower than that of the fixed threshold (P8) and of bounded recalibration (P9). A hypothesis counts as supported if the point estimate satisfies the inequality. Reporting the OD of every policy was specified as a descriptive analysis. Two label rules were registered as sensitivity analyses: no detectability filter (S1), and normal images only from defect-free specimens (S2). No unit or target had to be excluded.

\paragraph{Freeze, batches, decision and addendum.} By registration we mean that documents and code were hashed locally before an evaluation. Nothing was deposited with a third party. Four documents fix Study 3. The runner checks the hash of the design, the runners of the secondary policies check those of the decision and the addendum, and the hash of the amendment is recorded.
\begin{itemize}
\item The design (SHA-256 prefix \texttt{c9eababc0e6a}) was written after the two datasets had been chosen from their documentation, metadata and file lists. Twelve training images of one M2AD specimen had been viewed. No score, feature or statistic of either dataset had been computed, and no test image had been opened. It fixes the label rules, the role assignment, the conditions, the metrics, the oracle and the hypotheses.
\item An amendment (prefix \texttt{79fc65fb3424}) was written after the AeBAD-S results and before any M2AD result. It splits M2AD by category name into batch~1 (Bird, Car, Cube, Dice, Doll) and batch~2 (Holder, Motor, Ring, Teapot, Tube), to be evaluated in turn with the registered analysis. At the same time we fixed a candidate revision that anchors in squared scores, motivated by the narrowing seen on AeBAD-S.
\item A decision (prefix \texttt{58cd5b9aded5}) was written after batch~1 and before any evaluation of batch~2. Batch~1 contradicted the candidate: its FPR after a change was 24--25\% per detector, against 11--18\% for CTA. Scale-aware anchors were written at that point. Nine variants were replayed on batch~1 and five of them on every dataset seen so far. They improved the calibration after a change on batch~1 and lost invariance to the defect rate on every dataset, and none dominated CTA. We therefore left CTA unchanged and fixed two of these anchors and four predictions for batch~2.
\item An addendum (prefix \texttt{cf0b19bc3950}) was written after the decision and still before any evaluation of batch~2. An independent review of the draft had pointed out that our first diagnostic compared the test scores after a change with the calibration scores, which differ without any change, and that a narrowing, unlike a widening, can be told from defects. The addendum corrects the reference of the diagnostic and fixes the capped policy and three predictions for batch~2.
\end{itemize}

\begin{table}[H]
\caption{Study 3, registered hypotheses on M2AD (all \RealCategories\ categories). Differences in points with paired category-bootstrap 95\% intervals (2{,}000 resamples). WBE and OD are over six conditions; ``tail'' is the plain tail anchor with CTA's $r$. \checkmark: supported by the point estimate, as registered.}
\label{tab:hyp3}
\centering\scriptsize\setlength{\tabcolsep}{3pt}
\resizebox{\textwidth}{!}{% Generated by claude_ext/v3_report.py
\begin{tabular}{@{}l ccc@{}}
\toprule
Hypothesis (points) & RN18-lite & WRN50-lite & PatchCore \\
\midrule
P1. WBE: CTA $-$ BAT $<0$ & $-0.2$ [$-1.5$, $+0.8$] \checkmark & $-0.5$ [$-2.2$, $+1.0$] \checkmark & $-0.1$ [$-1.1$, $+1.0$] \checkmark \\
P2. WBE: CTA $-$ Fixed $<0$ & $-1.0$ [$-3.1$, $+0.6$] \checkmark & $-1.3$ [$-3.4$, $+0.4$] \checkmark & $-1.4$ [$-2.7$, $+0.0$] \checkmark \\
P3. WBE: CTA $-$ Bounded $<0$ & $-0.4$ [$-1.9$, $+0.5$] \checkmark & $-0.4$ [$-2.1$, $+0.7$] \checkmark & $-0.4$ [$-1.6$, $+0.9$] \checkmark \\
P4. WBE: CTA $-$ Per-image $<0$ & $-0.8$ [$-2.0$, $+0.2$] \checkmark & $-1.2$ [$-2.8$, $+0.1$] \checkmark & $-1.9$ [$-3.1$, $-0.6$] \checkmark \\
P5. FNR rise A$\to$C$_{80}$: CTA $-$ tail $<0$ & $-0.6$ [$-1.0$, $-0.2$] \checkmark & $-0.7$ [$-1.2$, $-0.3$] \checkmark & $-2.6$ [$-4.0$, $-1.4$] \checkmark \\
P6. WBE: CTA $-$ tail $\le +1.0$ & $-0.1$ [$-0.2$, $+0.0$] \checkmark & $-0.1$ [$-0.2$, $+0.0$] \checkmark & $-0.1$ [$-0.1$, $+0.0$] \checkmark \\
P7. $|$FPR$_\mathrm{B}-5|$: CTA $-$ Fixed $<0$ & $-57.0$ [$-67.6$, $-47.1$] \checkmark & $-64.3$ [$-71.8$, $-56.4$] \checkmark & $-69.2$ [$-77.9$, $-60.2$] \checkmark \\
P8. OD: CTA $-$ Fixed $<0$ & $-54.3$ [$-64.9$, $-44.3$] \checkmark & $-61.0$ [$-68.3$, $-53.5$] \checkmark & $-63.3$ [$-70.8$, $-55.0$] \checkmark \\
P9. OD: CTA $-$ Bounded $<0$ & $-35.6$ [$-52.3$, $-19.8$] \checkmark & $-38.1$ [$-53.4$, $-23.9$] \checkmark & $-46.7$ [$-63.6$, $-29.1$] \checkmark \\
\bottomrule
\end{tabular}
}
\end{table}

\begin{table}[H]
\caption{The same hypotheses per batch, as the amendment requires: batch 1 (top, \RealAHypHeld\ of \RealAHypTotal\ supported) and batch 2 (bottom, \RealBHypHeld\ of \RealBHypTotal). Intervals resample the five categories of a batch.}
\label{tab:hyp3batch}
\centering\scriptsize\setlength{\tabcolsep}{3pt}
\resizebox{\textwidth}{!}{% Generated by claude_ext/v3_report.py
\begin{tabular}{@{}l ccc@{}}
\toprule
Hypothesis (points) & RN18-lite & WRN50-lite & PatchCore \\
\midrule
P1. WBE: CTA $-$ BAT $<0$ & $-0.5$ [$-2.8$, $+1.4$] \checkmark & $-1.3$ [$-4.1$, $+1.3$] \checkmark & $+0.3$ [$-1.6$, $+2.3$] $\times$ \\
P2. WBE: CTA $-$ Fixed $<0$ & $-1.7$ [$-5.5$, $+1.3$] \checkmark & $-2.3$ [$-5.7$, $+1.1$] \checkmark & $-1.2$ [$-3.7$, $+1.3$] \checkmark \\
P3. WBE: CTA $-$ Bounded $<0$ & $-0.9$ [$-3.7$, $+0.9$] \checkmark & $-1.0$ [$-3.9$, $+1.2$] \checkmark & $+0.4$ [$-1.7$, $+2.5$] $\times$ \\
P4. WBE: CTA $-$ Per-image $<0$ & $-0.9$ [$-3.2$, $+1.0$] \checkmark & $-1.6$ [$-4.3$, $+1.1$] \checkmark & $-0.5$ [$-2.3$, $+1.2$] \checkmark \\
P5. FNR rise A$\to$C$_{80}$: CTA $-$ tail $<0$ & $-0.3$ [$-0.8$, $+0.0$] \checkmark & $-0.4$ [$-0.9$, $+0.0$] \checkmark & $-0.7$ [$-1.5$, $-0.1$] \checkmark \\
P6. WBE: CTA $-$ tail $\le +1.0$ & $-0.1$ [$-0.2$, $-0.0$] \checkmark & $-0.1$ [$-0.3$, $+0.0$] \checkmark & $-0.1$ [$-0.2$, $-0.0$] \checkmark \\
P7. $|$FPR$_\mathrm{B}-5|$: CTA $-$ Fixed $<0$ & $-49.0$ [$-62.5$, $-37.7$] \checkmark & $-65.4$ [$-69.2$, $-61.5$] \checkmark & $-72.5$ [$-82.0$, $-62.9$] \checkmark \\
P8. OD: CTA $-$ Fixed $<0$ & $-45.2$ [$-56.0$, $-34.5$] \checkmark & $-60.0$ [$-64.9$, $-54.4$] \checkmark & $-64.0$ [$-70.4$, $-56.9$] \checkmark \\
P9. OD: CTA $-$ Bounded $<0$ & $-19.4$ [$-39.5$, $-2.0$] \checkmark & $-26.3$ [$-47.6$, $-6.6$] \checkmark & $-32.9$ [$-58.6$, $-5.6$] \checkmark \\
\bottomrule
\end{tabular}
}\\[4pt]
\resizebox{\textwidth}{!}{% Generated by claude_ext/v3_report.py
\begin{tabular}{@{}l ccc@{}}
\toprule
Hypothesis (points) & RN18-lite & WRN50-lite & PatchCore \\
\midrule
P1. WBE: CTA $-$ BAT $<0$ & $+0.0$ [$-0.3$, $+0.3$] $\times$ & $+0.4$ [$-0.2$, $+0.9$] $\times$ & $-0.6$ [$-1.1$, $-0.1$] \checkmark \\
P2. WBE: CTA $-$ Fixed $<0$ & $-0.4$ [$-0.6$, $-0.1$] \checkmark & $-0.2$ [$-0.7$, $+0.5$] \checkmark & $-1.5$ [$-2.9$, $-0.5$] \checkmark \\
P3. WBE: CTA $-$ Bounded $<0$ & $-0.0$ [$-0.2$, $+0.3$] \checkmark & $+0.1$ [$-0.5$, $+0.8$] $\times$ & $-1.2$ [$-2.1$, $-0.4$] \checkmark \\
P4. WBE: CTA $-$ Per-image $<0$ & $-0.8$ [$-1.0$, $-0.6$] \checkmark & $-0.8$ [$-1.2$, $-0.5$] \checkmark & $-3.3$ [$-4.0$, $-2.4$] \checkmark \\
P5. FNR rise A$\to$C$_{80}$: CTA $-$ tail $<0$ & $-0.8$ [$-1.4$, $-0.3$] \checkmark & $-1.1$ [$-1.7$, $-0.4$] \checkmark & $-4.5$ [$-5.4$, $-3.8$] \checkmark \\
P6. WBE: CTA $-$ tail $\le +1.0$ & $-0.0$ [$-0.3$, $+0.1$] \checkmark & $-0.0$ [$-0.2$, $+0.1$] \checkmark & $-0.0$ [$-0.2$, $+0.1$] \checkmark \\
P7. $|$FPR$_\mathrm{B}-5|$: CTA $-$ Fixed $<0$ & $-64.9$ [$-78.5$, $-51.7$] \checkmark & $-63.2$ [$-76.5$, $-50.0$] \checkmark & $-65.8$ [$-79.7$, $-51.5$] \checkmark \\
P8. OD: CTA $-$ Fixed $<0$ & $-63.3$ [$-76.3$, $-50.8$] \checkmark & $-62.0$ [$-74.2$, $-49.1$] \checkmark & $-62.7$ [$-75.9$, $-48.0$] \checkmark \\
P9. OD: CTA $-$ Bounded $<0$ & $-51.7$ [$-68.1$, $-35.3$] \checkmark & $-49.8$ [$-66.3$, $-33.0$] \checkmark & $-60.6$ [$-74.8$, $-44.9$] \checkmark \\
\bottomrule
\end{tabular}
}
\end{table}

\begin{table}[H]
\caption{M2AD, all fifteen registered policies in the order of their oracle deviation, averaged over detectors. WBE (\%) and OD (points) over six conditions, OD without a change and after a change of illumination, FPR and FNR (\%) in both, and the rise in FNR from A to C$_{80}$ (points).}
\label{tab:realall}
\centering\scriptsize\setlength{\tabcolsep}{4pt}
% Generated by claude_ext/v3_report.py
\begin{tabular}{@{}l cc cc cc cc c@{}}
\toprule
 & & & \multicolumn{2}{c}{OD in} & \multicolumn{2}{c}{No change (A)} & \multicolumn{2}{c}{Illumination change (B)} & FNR rise \\
\cmidrule(lr){4-5}\cmidrule(lr){6-7}\cmidrule(lr){8-9}\cmidrule(l){10-10}
Policy & WBE & OD & A & B & FPR & FNR & FPR & FNR & A$\to$C$_{80}$ \\
\midrule
Tail anchor, $r{=}.5$ & 47.1 & 10.2 & 7.4 & 8.8 & 8.1 & 66.0 & 9.8 & 83.4 & +12.5 \\
Rolling quantile & 48.3 & 11.4 & 3.0 & 2.0 & 4.8 & 75.9 & 5.4 & 89.2 & +16.3 \\
Median/MAD & 48.0 & 11.6 & 7.2 & 5.9 & 6.3 & 71.6 & 4.5 & 90.0 & +17.5 \\
Tail anchor, $r{=}.25$ & 47.0 & 13.4 & 8.3 & 13.4 & 8.7 & 64.7 & 14.8 & 78.4 & +9.0 \\
Tail anchor, $r{=}.1$ & 46.8 & 17.4 & 8.8 & 17.4 & 8.8 & 64.2 & 19.0 & 74.2 & +5.9 \\
Slow quantile (EMA) & 47.3 & 17.5 & 2.5 & 15.4 & 4.5 & 76.1 & 19.9 & 74.1 & +14.3 \\
Tail anchor, $r{=}.05$ & 46.8 & 19.3 & 8.9 & 19.3 & 8.9 & 64.1 & 20.9 & 72.2 & +4.8 \\
\textbf{CTA (ours)} & 46.8 & 21.5 & 9.2 & 21.5 & 9.1 & 63.7 & 23.2 & 70.0 & +3.5 \\
Bounded, no EMA & 47.3 & 59.1 & 3.7 & 58.7 & 5.4 & 73.1 & 63.3 & 31.0 & +9.5 \\
Augmentation-pooled & 47.5 & 59.9 & 14.0 & 59.9 & 2.4 & 88.0 & 62.8 & 32.2 & +0.0 \\
Bounded (cap + EMA) & 47.2 & 61.6 & 3.4 & 61.5 & 5.2 & 73.4 & 66.2 & 27.9 & +7.9 \\
BAT: bulk anchor & 47.0 & 65.9 & 7.9 & 65.9 & 7.9 & 66.2 & 70.2 & 23.8 & +6.5 \\
Per-image bulk correction & 48.1 & 66.6 & 7.3 & 66.6 & 7.2 & 72.1 & 72.0 & 24.2 & +0.0 \\
Prior-corrected quantile & 47.3 & 77.3 & 7.8 & 77.3 & 8.9 & 64.0 & 82.3 & 12.4 & +1.1 \\
Fixed source quantile & 48.0 & 81.0 & 9.0 & 81.0 & 8.7 & 64.4 & 86.6 & 9.3 & +0.0 \\
\midrule
\textit{Oracle (labels)} & 47.3 & 0.0 & 0.0 & 0.0 & 5.2 & 74.2 & 5.0 & 89.7 & +0.0 \\
\bottomrule
\end{tabular}

\end{table}

\begin{figure}[H]
\centering
\includegraphics[width=\textwidth]{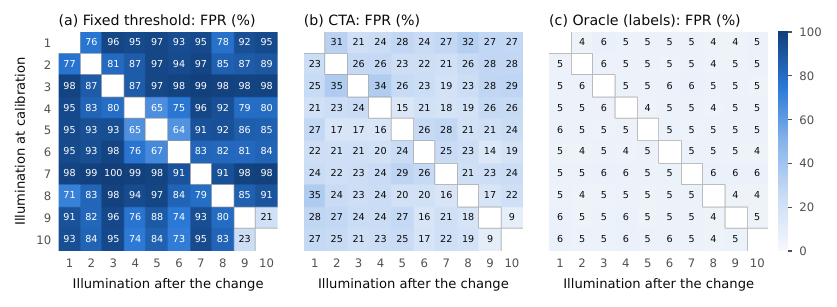}
\caption{M2AD: FPR (\%) after a change of illumination for every ordered pair of configurations, averaged over categories and detectors, for the fixed threshold, CTA and the oracle.}
\label{fig:pairs}
\end{figure}

\paragraph{Outcome of the registered analysis.} All \RealHypTotal\ tests hold in the point estimate on the ten categories (\cref{tab:hyp3}). Per batch, \RealAHypHeld\ and \RealBHypHeld\ of 27 hold (\cref{tab:hyp3batch}); the five tests that fail there are comparisons of WBE with BAT and with bounded recalibration, by less than half a point. The intervals come from ten categories and one split of the specimens and are coarse. The descriptive expectations were as follows. The fixed threshold's FPR after a change exceeds 5\% (\RealFixedFprB\%). The rolling quantile's audit FNR in C$_{80}$ is \RealQuantFnrCx\%, at the lower end of the 92--94\% that \cref{prop:alarm} gives for the stream itself (batch~1 alone: \RealAQuantFnrCx\%). The oracle's WBE is \RealOracleWbe\%, against \RealCtaWbe\% for CTA: the oracle holds the FPR at 5\%, where these detectors find few defects, and a threshold that corrects less sits closer to the balanced point. \Cref{tab:realall} gives the oracle deviation of every policy, and the main text discusses the \RealOdCloser\ policies that are closer to the oracle than CTA. \Cref{tab:sens} reports the two alternative label rules and \cref{tab:realcta} the other CTA configurations of Study 2. \Cref{tab:strata,tab:realcat} and \cref{fig:pairs} break the results down by size of the shift, by category and by pair of illuminations, and \cref{app:full3} lists every condition. Within a category the oracle's audit FPR can be far from 5\% (\cref{tab:realcat}), because its threshold comes from the stream pool and the audit set holds other specimens, ten normal ones each.

\begin{table}[H]
\caption{AeBAD-S (one category, three real domain changes), averaged over the three detectors: audit FPR and FNR (\%) without a change and after each change at 5\% defects, the oracle deviation in that condition (points), and the rise in FNR from A to C$_{80}$ without a change (points). Descriptive; no hypotheses were registered for this dataset. \Cref{app:full3} lists the other conditions.}
\label{tab:aebad}
\centering\scriptsize\setlength{\tabcolsep}{3.2pt}
\resizebox{\textwidth}{!}{% Generated by claude_ext/v3_report.py
\begin{tabular}{@{}l cc ccccccccc c@{}}
\toprule
 & \multicolumn{2}{c}{No change (A)} & \multicolumn{3}{c}{Illumination change (B)} & \multicolumn{3}{c}{Background change (B)} & \multicolumn{3}{c}{View change (B)} & FNR rise \\
\cmidrule(lr){2-3}\cmidrule(lr){4-6}\cmidrule(lr){7-9}\cmidrule(lr){10-12}
Policy & FPR & FNR & FPR & FNR & OD & FPR & FNR & OD & FPR & FNR & OD & A$\to$C$_{80}$ \\
\midrule
Fixed source quantile & 13.3 & 67.1 & 28.1 & 61.3 & 24.7 & 25.4 & 37.7 & 35.8 & 46.4 & 44.5 & 31.8 & +0.0 \\
Rolling quantile & 5.7 & 77.1 & 6.3 & 87.4 & 0.8 & 2.3 & 90.3 & 2.1 & 10.0 & 81.3 & 4.8 & +16.3 \\
Median/MAD & 3.8 & 80.5 & 4.9 & 88.5 & 4.0 & 2.6 & 89.7 & 2.7 & 13.2 & 77.0 & 3.0 & +9.4 \\
Bounded (cap + EMA) & 5.3 & 77.7 & 6.1 & 87.9 & 2.4 & 3.5 & 87.2 & 2.6 & 13.0 & 76.2 & 4.1 & +12.7 \\
Per-image bulk correction & 8.4 & 73.2 & 6.1 & 88.6 & 3.3 & 9.4 & 61.3 & 16.0 & 20.3 & 66.0 & 9.5 & +0.0 \\
BAT: bulk anchor & 10.4 & 70.9 & 7.7 & 87.3 & 2.3 & 10.4 & 64.9 & 14.7 & 20.0 & 68.5 & 9.5 & +0.2 \\
Tail anchor, $r{=}.5$ & 4.8 & 77.4 & 1.6 & 93.6 & 4.7 & 3.8 & 84.2 & 3.0 & 3.9 & 89.8 & 14.1 & +6.2 \\
Tail anchor, $r{=}.05$ & 5.4 & 77.2 & 0.5 & 95.6 & 6.2 & 5.7 & 77.0 & 8.5 & 7.7 & 87.0 & 13.2 & +3.9 \\
\textbf{CTA (ours)} & 5.4 & 76.9 & 0.5 & 95.6 & 6.2 & 5.9 & 76.5 & 8.9 & 11.6 & 83.3 & 13.8 & +3.7 \\
\midrule
\textit{Labelled recalibration (oracle)} & 6.4 & 76.8 & 5.3 & 87.9 & 0.0 & 2.9 & 86.8 & 0.0 & 14.5 & 76.2 & 0.0 & +0.0 \\
\bottomrule
\end{tabular}
}
\end{table}

\paragraph{AeBAD-S.} CTA's threshold is too high after the illumination and the view change (\cref{tab:aebad}). Under the illumination change its oracle deviation is \AebadCtaOdBIllumination, against \AebadOtherOdLoIllumination--\AebadOtherOdHiIllumination\ for the six other adaptive policies of \cref{tab:real}. Under the view change it is \AebadCtaOdBView\ against \AebadOtherOdLoView--\AebadOtherOdHiView, and under the background change \AebadCtaOdBBackground\ against \AebadOtherOdLoBackground--\AebadOtherOdHiBackground.

\begin{table}[H]
\caption{M2AD by size of the shift. Pairs are binned by the displacement $\Delta$ of the median normal score in calibration MADs (computed with labels). FPR (\%) after the change, and balanced error (\%) and oracle deviation (points) after the change at 5\% defects (B) and with 20--40\% defects (D), averaged over detectors.}
\label{tab:strata}
\centering\scriptsize\setlength{\tabcolsep}{3pt}
\resizebox{\textwidth}{!}{% Generated by claude_ext/v3_report.py
\begin{tabular}{@{}l ccccccccccccccc@{}}
\toprule
 & \multicolumn{5}{c}{$|\Delta|<1$ (3\% of pairs)} & \multicolumn{5}{c}{$1\le|\Delta|<4$ (18\% of pairs)} & \multicolumn{5}{c}{$|\Delta|\ge 4$ (80\% of pairs)} \\
\cmidrule(lr){2-6}\cmidrule(lr){7-11}\cmidrule(lr){12-16}
Policy & FPR$_\mathrm{B}$ & BE$_\mathrm{B}$ & OD$_\mathrm{B}$ & BE$_\mathrm{D}$ & OD$_\mathrm{D}$ & FPR$_\mathrm{B}$ & BE$_\mathrm{B}$ & OD$_\mathrm{B}$ & BE$_\mathrm{D}$ & OD$_\mathrm{D}$ & FPR$_\mathrm{B}$ & BE$_\mathrm{B}$ & OD$_\mathrm{B}$ & BE$_\mathrm{D}$ & OD$_\mathrm{D}$ \\
\midrule
Fixed & 9.3 & 40.5 & 10.5 & 40.5 & 10.5 & 50.8 & 43.0 & 49.6 & 43.0 & 49.6 & 97.2 & 49.3 & 90.5 & 49.3 & 90.5 \\
Bounded & 5.1 & 41.8 & 3.4 & 43.5 & 5.7 & 8.7 & 43.6 & 6.8 & 43.9 & 6.4 & 80.9 & 47.9 & 75.5 & 47.9 & 75.5 \\
BAT & 6.9 & 41.7 & 9.1 & 41.9 & 9.1 & 32.9 & 42.6 & 32.3 & 42.7 & 31.6 & 80.6 & 48.1 & 75.3 & 48.1 & 74.5 \\
Tail anchor & 5.0 & 41.9 & 7.7 & 42.2 & 7.9 & 6.2 & 44.8 & 9.0 & 45.0 & 8.4 & 24.7 & 47.1 & 21.9 & 47.2 & 20.7 \\
\textbf{CTA} & 5.1 & 41.9 & 7.9 & 42.1 & 8.0 & 6.7 & 44.8 & 9.6 & 45.0 & 8.9 & 27.4 & 47.1 & 24.6 & 47.2 & 23.6 \\
\midrule
\textit{Oracle (labels)} & 4.2 & 42.7 & 0.0 & 42.7 & 0.0 & 4.3 & 46.0 & 0.0 & 46.0 & 0.0 & 5.2 & 47.8 & 0.0 & 47.8 & 0.0 \\
\bottomrule
\end{tabular}
}
\end{table}

\begin{table}[H]
\caption{M2AD per category, averaged over detectors: audit AUROC (\%) under the calibration illumination and under another one, FPR (\%) without a change and after a change of illumination, and balanced error (\%) after a change. $^\dagger$Post hoc: factor by which a change multiplies the 5--95\% range of the normal test scores, relative to the same specimens before the change (mean over pairs and detectors).}
\label{tab:realcat}
\centering\scriptsize\setlength{\tabcolsep}{4pt}
% Generated by claude_ext/v3_report.py
\begin{tabular}{@{}l cc cc ccc ccc c@{}}
\toprule
 & \multicolumn{2}{c}{AUROC} & \multicolumn{2}{c}{FPR in A} & \multicolumn{3}{c}{FPR in B} & \multicolumn{3}{c}{Balanced error in B} & Range \\
\cmidrule(lr){2-3}\cmidrule(lr){4-5}\cmidrule(lr){6-8}\cmidrule(lr){9-11}
Category & same & changed & CTA & Oracle & Fixed & CTA & Oracle & Fixed & CTA & Oracle & ratio$^\dagger$ \\
\midrule
Bird & 73.0 & 71.1 & 13.7 & 0.9 & 77.1 & 16.8 & 1.1 & 42.9 & 36.7 & 45.6 & 0.77 \\
Car & 62.5 & 53.0 & 6.9 & 5.4 & 93.6 & 32.3 & 5.8 & 49.6 & 48.9 & 49.8 & 1.49 \\
Cube & 58.5 & 56.3 & 9.2 & 5.2 & 63.6 & 5.0 & 6.0 & 47.1 & 49.2 & 49.0 & 0.77 \\
Dice & 80.2 & 62.5 & 8.9 & 6.2 & 96.8 & 18.6 & 5.6 & 49.2 & 42.7 & 44.0 & 1.26 \\
Doll & 65.6 & 61.0 & 1.4 & 4.2 & 54.5 & 1.3 & 3.4 & 44.7 & 46.0 & 43.9 & 0.94 \\
Holder & 80.0 & 55.9 & 17.0 & 8.6 & 93.1 & 53.5 & 6.0 & 48.1 & 46.0 & 48.2 & 1.68 \\
Motor & 75.5 & 54.6 & 5.5 & 3.9 & 91.9 & 31.5 & 4.0 & 48.9 & 47.8 & 48.7 & 1.80 \\
Ring & 79.5 & 51.3 & 11.4 & 6.5 & 99.5 & 37.9 & 8.6 & 49.9 & 50.1 & 46.0 & 1.27 \\
Teapot & 73.5 & 52.0 & 6.7 & 6.0 & 98.1 & 14.2 & 4.9 & 49.7 & 49.2 & 48.9 & 1.07 \\
Tube & 69.8 & 52.2 & 10.3 & 4.9 & 98.2 & 20.5 & 4.6 & 49.7 & 49.3 & 49.3 & 1.14 \\
\bottomrule
\end{tabular}

\end{table}

\begin{table}[H]
\caption{M2AD under the two registered alternative label rules. WBE (\%), OD (points) and FPR after a change of illumination (\%), averaged over detectors.}
\label{tab:sens}
\centering\scriptsize\setlength{\tabcolsep}{4pt}
% Generated by claude_ext/v3_report.py
\begin{tabular}{@{}l ccccccccc@{}}
\toprule
 & \multicolumn{3}{c}{Official protocol} & \multicolumn{3}{c}{S1: no detectability filter} & \multicolumn{3}{c}{S2: normals from defect-free specimens} \\
\cmidrule(lr){2-4}\cmidrule(lr){5-7}\cmidrule(lr){8-10}
Policy & WBE & OD & FPR$_\mathrm{B}$ & WBE & OD & FPR$_\mathrm{B}$ & WBE & OD & FPR$_\mathrm{B}$ \\
\midrule
Fixed & 48.0 & 81.0 & 86.6 & 48.0 & 81.1 & 86.6 & 47.6 & 79.2 & 85.8 \\
Bounded & 47.2 & 61.6 & 66.2 & 47.2 & 61.6 & 66.2 & 46.6 & 60.4 & 65.4 \\
BAT & 47.0 & 65.9 & 70.2 & 47.1 & 65.9 & 70.2 & 46.4 & 64.4 & 69.4 \\
Tail anchor & 46.8 & 19.3 & 20.9 & 46.9 & 19.2 & 20.9 & 46.1 & 18.2 & 20.4 \\
\textbf{CTA} & 46.8 & 21.5 & 23.2 & 46.9 & 21.5 & 23.2 & 46.1 & 20.4 & 22.5 \\
\midrule
\textit{Oracle (labels)} & 47.3 & 0.0 & 5.0 & 47.4 & 0.0 & 5.0 & 45.9 & 0.0 & 5.0 \\
\bottomrule
\end{tabular}

\end{table}

\begin{table}[H]
\caption{M2AD: the tail anchors with $r\le.25$ and the CTA variants of the frozen evaluation. Only the first CTA row is the registered method.}
\label{tab:realcta}
\centering\scriptsize\setlength{\tabcolsep}{4pt}
% Generated by claude_ext/v3_report.py
\begin{tabular}{@{}l cccc c c c@{}}
\toprule
 & \multicolumn{4}{c}{WBE over six conditions} & OD & FPR & FNR rise \\
\cmidrule(lr){2-5}
Variant & RN18-l & WRN50-l & PatchC. & Avg. & Avg. & B & A$\to$C$_{80}$ \\
\midrule
Tail anchor, $r{=}.05$ & 46.4 & 47.0 & 47.0 & 46.8 & 19.3 & 20.9 & +4.8 \\
Tail anchor, $r{=}.1$ & 46.5 & 47.0 & 47.0 & 46.8 & 17.4 & 19.0 & +5.9 \\
Tail anchor, $r{=}.25$ & 46.6 & 47.1 & 47.2 & 47.0 & 13.4 & 14.8 & +9.0 \\
\midrule
CTA self, $r{=}.05$ (frozen) & 46.4 & 46.9 & 47.0 & 46.8 & 21.5 & 23.2 & +3.5 \\
CTA self, $r{=}.1$ & 46.4 & 46.9 & 46.9 & 46.7 & 20.1 & 21.6 & +4.2 \\
CTA self, $r{=}.25$ & 46.5 & 47.0 & 47.0 & 46.8 & 16.6 & 17.9 & +6.3 \\
CTA bat, $r{=}.05$ & 46.3 & 46.7 & 46.6 & 46.5 & 25.7 & 27.8 & +4.0 \\
CTA bat, $r{=}.1$ & 46.2 & 46.7 & 46.4 & 46.5 & 26.0 & 28.2 & +4.8 \\
CTA bat, $r{=}.25$ & 46.2 & 46.5 & 46.2 & 46.3 & 27.2 & 29.7 & +6.8 \\
\bottomrule
\end{tabular}

\end{table}

\paragraph{Capped CTA (pre-specified secondary analysis on batch 2).} By \cref{prop:alarm}(ii) the rolling $(1-\alpha)$ quantile of the stream is never below the threshold that restores the FPR. The capped policy is
\[
\tau_t=\min\big\{\tau_t^{\mathrm{CTA}},\ Q_{1-\alpha}\{s(x_{t-W}),\dots,s(x_{t-1})\}\big\},
\]
with CTA's own state untouched. Its threshold is never above CTA's, so in every run its FNR is at most CTA's and its FPR at least CTA's. The addendum fixed three predictions for batch~2: the cap lowers the OD (U1), it raises the FPR at 60--80\% defects by at most one point, because it is inactive there (U2), and it raises the FPR without a change by at most two points (U3). All \CapTotal\ tests hold in the point estimate, \CapCiHeld\ with an interval that excludes the null (\cref{tab:caphyp}), but the cap was almost inactive on batch~2 (OD \CapCtaOd\ and \CapCapOd), where lighting mostly widens the distribution. \Cref{tab:cap} adds the development results on AeBAD-S and on the five datasets of Studies 1--2, which had all been seen when the policy was written. On M2AD batch~1, also development data, the cap changed the OD from \CapCtaDevOd\ to \CapCapDevOd\ and the mean FPR after a change from \CapCtaDevFprB\% to \CapCapDevFprB\%. The mean FPR rises because the cap corrects the pairs in which CTA's threshold was too high, which had offset the pairs in which it was too low.

\begin{table}[H]
\caption{Capped CTA. Left: M2AD batch 2, evaluated once after the policy and its predictions were fixed (FPR and FNR, \%; OD over six conditions, points). Middle: AeBAD-S after the illumination and the view change (development; OD of that condition). Right: the five synthetic-shift datasets (development; ``shift'' averages the appearance-shift conditions). Averages over detectors.}
\label{tab:cap}
\centering\scriptsize\setlength{\tabcolsep}{3pt}
\resizebox{\textwidth}{!}{% Generated by claude_ext/v5_report.py
\begin{tabular}{@{}l ccccc ccc ccc cccc@{}}
\toprule
 & \multicolumn{5}{c}{M2AD batch 2 (untouched)} & \multicolumn{3}{c}{AeBAD-S, illumination (dev.)} & \multicolumn{3}{c}{AeBAD-S, view (dev.)} & \multicolumn{4}{c}{Synthetic shifts (dev.)} \\
\cmidrule(lr){2-6}\cmidrule(lr){7-9}\cmidrule(lr){10-12}\cmidrule(l){13-16}
Policy & FPR$_\mathrm{A}$ & FPR$_\mathrm{B}$ & FNR$_\mathrm{B}$ & FNR$_{\mathrm{C}80}$ & OD & FPR & FNR & OD & FPR & FNR & OD & FPR$_\mathrm{A}$ & FPR$_\mathrm{shift}$ & FNR$_\mathrm{shift}$ & FNR$_{\mathrm{C}80}$ \\
\midrule
Rolling quantile & 5.3 & 6.0 & 90.5 & 93.2 & 14.5 & 6.3 & 87.4 & 0.8 & 10.0 & 81.3 & 4.8 & 4.2 & 4.4 & 41.5 & 92.1 \\
\textbf{CTA (ours)} & 10.2 & 31.5 & 65.4 & 63.6 & 26.8 & 0.5 & 95.6 & 6.2 & 11.6 & 83.3 & 13.8 & 6.1 & 5.2 & 39.2 & 34.8 \\
CTA capped by the rolling quantile & 10.7 & 32.1 & 64.7 & 63.6 & 26.5 & 6.3 & 87.4 & 0.8 & 17.1 & 74.3 & 6.6 & 7.4 & 7.2 & 34.6 & 34.5 \\
\midrule
\textit{Oracle (labels)} & 6.0 & 5.6 & 90.8 & 69.4 & 0.0 & 5.3 & 87.9 & 0.0 & 14.5 & 76.2 & 0.0 & -- & -- & -- & -- \\
\bottomrule
\end{tabular}
}
\end{table}

\begin{table}[H]
\caption{Predictions U1--U3 on M2AD batch 2. Differences in points with paired category-bootstrap 95\% intervals over its five categories. \checkmark: supported by the point estimate.}
\label{tab:caphyp}
\centering\scriptsize\setlength{\tabcolsep}{3pt}
\resizebox{\textwidth}{!}{% Generated by claude_ext/v5_report.py
\begin{tabular}{@{}l ccc@{}}
\toprule
Prediction (points) & RN18-lite & WRN50-lite & PatchCore \\
\midrule
U1. OD: capped $-$ CTA $<0$ & $-0.3$ [$-0.5$, $-0.0$] \checkmark & $-0.2$ [$-0.7$, $-0.0$] \checkmark & $-0.4$ [$-0.7$, $+0.0$] \checkmark \\
U2. FPR in C$_{80}$: capped $-$ CTA $\le +1.0$ & $+0.0$ [$+0.0$, $+0.1$] \checkmark & $+0.1$ [$+0.0$, $+0.2$] \checkmark & $+0.0$ [$+0.0$, $+0.0$] \checkmark \\
U3. FPR in A: capped $-$ CTA $\le +2.0$ & $+0.4$ [$+0.1$, $+0.7$] \checkmark & $+0.9$ [$+0.2$, $+1.5$] \checkmark & $+0.2$ [$+0.0$, $+0.5$] \checkmark \\
\bottomrule
\end{tabular}
}
\end{table}

\paragraph{Scale-aware anchors (pre-specified secondary analysis on batch 2).} If an appearance change maps the normal scores affinely, $s\mapsto a+bs$, two quantiles identify both numbers. The location--scale anchor (LSA) uses
\[
\hat b=\frac{Q_{.5}(S)-Q_{.05}(S)}{Q_{.5}(C)-Q_{.05}(C)}\ \text{clipped to }[\tfrac12,2],\qquad \tau=Q_{.05}(S)+\hat b\,\big(\tau_0-Q_{.05}(C)\big),
\]
with $S$ the window of stream scores and $C$ the calibration scores; $\hat b=1$ gives the plain tail anchor. LSA-C lowers both levels by CTA's factor $1-\hat\pi$. The decision document fixed both policies and four predictions for batch~2: each is better calibrated after an illumination change than CTA (T1, T3), and each loses more FNR than CTA when the defect rate rises to 60--80\% (T2, T4). All \TradeTotal\ tests hold, each with an interval that excludes zero (\cref{tab:tradeoffhyp}). Both anchors read the median of the stream, which lies among the defects at 60--80\%, so T2 and T4 are weak tests. \Cref{tab:tradeoff} therefore also gives the rise at 20--40\% defects, and the development results on batch~1 and on the five datasets of Studies 1--2. The plain tail anchor with $r=.5$ lies on the same frontier without estimating a scale (\cref{fig:real}c). LSA-C raises more alarms than LSA with and without a change (FPR in A \TradeLsaCFprA\% against \TradeLsaFprA\%, in B \TradeLsaCFprB\% against \TradeLsaFprB\%). A likely reason is the loop gain that compensation adds: a lower threshold raises the alarm rate, which lowers both levels and the threshold again. Without a change both stay below CTA's \TradeCtaFprA\%.

\begin{table}[H]
\caption{Scale-aware anchors. Left: M2AD batch 2, evaluated once after the policies and predictions were fixed (FPR without a change and after a change of illumination, \%; rise in FNR from A to C and from A to C$_{80}$, and OD, points). Middle and right: development results on batch 1 and on the five synthetic-shift datasets (FPR averaged over the appearance-shift conditions, \%; WBE over all conditions, \%). Averages over detectors.}
\label{tab:tradeoff}
\centering\scriptsize\setlength{\tabcolsep}{3.5pt}
\resizebox{\textwidth}{!}{% Generated by claude_ext/v4_report.py
\begin{tabular}{@{}l ccccc cc ccc@{}}
\toprule
 & \multicolumn{5}{c}{M2AD batch 2 (untouched)} & \multicolumn{2}{c}{M2AD batch 1 (dev.)} & \multicolumn{3}{c}{Synthetic shifts (dev.)} \\
\cmidrule(lr){2-6}\cmidrule(lr){7-8}\cmidrule(l){9-11}
Policy & FPR$_\mathrm{A}$ & FPR$_\mathrm{B}$ & rise$_\mathrm{C}$ & rise$_{\mathrm{C}80}$ & OD & FPR$_\mathrm{B}$ & rise$_{\mathrm{C}80}$ & FPR$_\mathrm{shift}$ & rise$_{\mathrm{C}80}$ & WBE \\
\midrule
Fixed source quantile & 10.0 & 96.1 & +0.0 & +0.0 & 89.5 & 77.1 & +0.0 & 29.4 & +0.0 & 28.0 \\
Rolling quantile & 5.3 & 6.0 & +15.5 & +21.0 & 14.5 & 4.8 & +11.5 & 4.4 & +52.3 & 46.5 \\
\textbf{CTA (ours)} & 10.2 & 31.5 & +1.2 & +4.5 & 26.8 & 14.8 & +2.6 & 5.2 & +1.6 & 23.1 \\
LSA-C: scale anchor, compensated & 7.7 & 11.7 & +8.5 & +17.5 & 13.0 & 9.0 & +9.1 & 7.1 & +13.3 & 28.7 \\
LSA: scale anchor & 6.1 & 7.6 & +9.4 & +17.0 & 11.2 & 6.4 & +10.8 & 5.3 & +25.0 & 32.4 \\
\bottomrule
\end{tabular}
}
\end{table}

\begin{table}[H]
\caption{Predictions T1--T4 on M2AD batch 2. Differences in points with paired category-bootstrap 95\% intervals over its five categories. \checkmark: supported by the point estimate.}
\label{tab:tradeoffhyp}
\centering\scriptsize\setlength{\tabcolsep}{3pt}
\resizebox{\textwidth}{!}{% Generated by claude_ext/v4_report.py
\begin{tabular}{@{}l ccc@{}}
\toprule
Prediction (points) & RN18-lite & WRN50-lite & PatchCore \\
\midrule
T1. $|$FPR$_\mathrm{B}-5|$: LSA $-$ CTA $<0$ & $-22.7$ [$-30.8$, $-11.9$] \checkmark & $-23.5$ [$-33.2$, $-13.7$] \checkmark & $-25.7$ [$-33.6$, $-10.9$] \checkmark \\
T2. FNR rise A$\to$C$_{80}$: LSA $-$ CTA $>0$ & $+9.3$ [$+4.4$, $+15.7$] \checkmark & $+10.8$ [$+5.4$, $+18.2$] \checkmark & $+17.6$ [$+5.7$, $+28.3$] \checkmark \\
T3. $|$FPR$_\mathrm{B}-5|$: LSA-C $-$ CTA $<0$ & $-20.4$ [$-27.3$, $-12.9$] \checkmark & $-18.3$ [$-25.4$, $-11.6$] \checkmark & $-20.7$ [$-29.5$, $-11.4$] \checkmark \\
T4. FNR rise A$\to$C$_{80}$: LSA-C $-$ CTA $>0$ & $+9.4$ [$+4.2$, $+17.1$] \checkmark & $+10.3$ [$+5.4$, $+16.8$] \checkmark & $+19.3$ [$+7.4$, $+30.4$] \checkmark \\
\bottomrule
\end{tabular}
}
\end{table}

\paragraph{Post hoc diagnostics.} The following analyses use labels and were not registered.
\begin{itemize}
\item \emph{Calibration against test specimens, without a change.} On M2AD the 5--95\% range of the normal test scores is \RealBaseRatioRnOneEight/\RealBaseRatioWrnFiveZero/\RealBaseRatioPcstd\ times that of the calibration scores (RN18-lite/WRN50-lite/PatchCore), and a threshold moved by the exact shift of the 5\% quantile has an FPR of \RealBaseTranslateFpr\% before any change. The oracle is calibrated on test specimens and does not carry this offset.
\item \emph{What a change of illumination does.} We compared the normal test scores after a change with those of the same specimens before it. The 5\% and 95\% quantiles move by \RealPoolShiftLowRnOneEight\ and \RealPoolShiftHighRnOneEight\ calibration MADs for RN18-lite, \RealPoolShiftLowWrnFiveZero\ and \RealPoolShiftHighWrnFiveZero\ for WRN50-lite and \RealPoolShiftLowPcstd\ and \RealPoolShiftHighPcstd\ for PatchCore. The 5--95\% range is multiplied by \RealPoolRatioRnOneEight/\RealPoolRatioWrnFiveZero/\RealPoolRatioPcstd\ on average (medians \RealPoolRatioMedianRnOneEight/\RealPoolRatioMedianWrnFiveZero/\RealPoolRatioMedianPcstd) and widens in \RealPoolWiderRnOneEight/\RealPoolWiderWrnFiveZero/\RealPoolWiderPcstd\% of the pairs; \cref{tab:realcat} gives the factor per category. The oracle threshold of the calibration illumination, moved by the exact shift of the 5\% quantile, has an FPR of \RealPoolTranslateFpr\% after the change. On AeBAD-S the range is multiplied by \AebadPoolRatioIllumination, \AebadPoolRatioView\ and \AebadPoolRatioBackground\ under the illumination, view and background change.
\item \emph{Paired images.} M2AD shows the same specimen and view under every illumination. Regressing the increase of a normal image's score on its score before the change gives an average slope of \RealPairSlope\ (\RealPairSlopeSq\ for squared scores), so an image's score after the change is only loosely tied to its score before it. The change acts as an image-specific perturbation and not as a common displacement of the scores or of their squares, which was the premise of the squared-score candidate.
\item \emph{Input resolution.} On one batch-1 category (Bird, PatchCore, one source illumination) we raised the input from the registered 224 pixels to 512 and 1{,}024. The AUROC under the calibration illumination rose from 73.7\% to 76.9\% and 78.6\%, and under another illumination it was 65.2\%, 68.6\% and 64.1\%.
\end{itemize}

\paragraph{Deviations.} (i) M2AD was evaluated in two batches instead of once, as the amendment specifies. (ii) The reporting scripts, which are not frozen, were extended to pool batches; no analysis rule was changed. (iii) The secondary policies (scale-aware anchors, capped CTA) were written after batch~1. Only their batch-2 results are held out; their results on batch~1, AeBAD-S and the synthetic datasets are development results. (iv) The diagnostics above are post hoc, and their reference was corrected after a review of the draft.

\section{Full per-condition results of Study 3}
\label{app:full3}
% Generated by claude_ext/v3_report.py
\begin{table}[H]
\centering
\caption{M2AD (10 categories, 90 ordered illumination pairs each), RN18-lite: audit FPR/FNR (\%) per condition, worst balanced error (WBE) and worst oracle deviation (OD).}
\scriptsize\setlength{\tabcolsep}{4pt}
\begin{tabular}{@{}l cccccc cc@{}}
\toprule
Policy & A & B & C & D & C$_{80}$ & D$_{80}$ & WBE & OD \\
\midrule
Fixed source quantile & 7.4/72.8 & 80.7/14.1 & 7.4/72.8 & 80.7/14.1 & 7.4/72.8 & 80.7/14.1 & 47.4 & 75.8 \\
Augmentation-pooled & 3.7/83.2 & 72.8/21.2 & 3.7/83.2 & 72.8/21.2 & 3.7/83.2 & 72.8/21.2 & 47.0 & 68.5 \\
Rolling quantile & 4.6/80.7 & 5.4/89.3 & 2.4/88.4 & 4.3/91.5 & 1.9/92.2 & 3.6/93.2 & 48.4 & 8.2 \\
Slow quantile (EMA) & 4.3/80.3 & 32.0/61.8 & 2.8/85.3 & 29.7/64.2 & 2.1/88.8 & 27.2/67.0 & 47.1 & 27.6 \\
Bounded (cap + EMA) & 4.7/78.9 & 61.3/32.1 & 3.4/82.4 & 61.0/32.5 & 2.8/84.1 & 60.8/32.8 & 46.8 & 57.1 \\
Bounded, no EMA & 4.9/78.9 & 55.1/38.6 & 2.9/84.5 & 54.9/39.1 & 2.4/86.4 & 54.8/39.4 & 47.1 & 51.3 \\
Median/MAD & 6.7/74.9 & 5.0/89.1 & 4.1/81.2 & 4.2/90.6 & 2.6/87.5 & 3.6/92.1 & 47.9 & 7.6 \\
Prior-corrected quantile & 7.6/72.4 & 76.9/17.1 & 7.0/73.4 & 76.4/17.4 & 7.0/73.6 & 75.6/18.1 & 47.0 & 72.3 \\
Per-image bulk correction & 6.7/75.8 & 65.7/28.7 & 6.7/75.8 & 65.7/28.7 & 6.7/75.8 & 65.7/28.7 & 47.2 & 61.1 \\
Tail anchor, $r{=}.5$ & 7.0/73.5 & 10.5/82.1 & 5.6/76.3 & 9.4/83.6 & 4.1/80.2 & 8.3/85.2 & 46.8 & 8.8 \\
BAT: bulk anchor & 7.1/73.2 & 64.9/28.3 & 6.7/74.1 & 64.4/28.8 & 6.1/75.4 & 63.7/29.5 & 46.6 & 61.0 \\
Tail anchor, $r{=}.05$ & 7.5/72.6 & 21.4/71.1 & 6.7/73.9 & 20.0/72.7 & 5.9/75.8 & 18.4/74.5 & 46.4 & 19.2 \\
Tail anchor, $r{=}.1$ & 7.3/72.6 & 19.3/73.2 & 6.6/74.1 & 17.9/74.8 & 5.7/76.2 & 16.4/76.6 & 46.5 & 17.1 \\
Tail anchor, $r{=}.25$ & 7.2/73.0 & 15.3/77.4 & 6.4/74.8 & 14.0/78.9 & 5.0/77.6 & 12.6/80.7 & 46.6 & 13.3 \\
CTA (ours) & 7.7/72.3 & 23.7/68.7 & 7.1/73.3 & 22.4/70.1 & 6.3/74.9 & 20.8/72.0 & 46.4 & 21.5 \\
\midrule
\textit{Oracle (labels)} & 4.6/80.2 & 4.9/89.9 & 4.6/80.2 & 4.9/89.9 & 4.6/80.2 & 4.9/89.9 & 47.4 & 0.0 \\
\bottomrule
\end{tabular}
\end{table}

\begin{table}[H]
\centering
\caption{M2AD (10 categories, 90 ordered illumination pairs each), WRN50-lite: audit FPR/FNR (\%) per condition, worst balanced error (WBE) and worst oracle deviation (OD).}
\scriptsize\setlength{\tabcolsep}{4pt}
\begin{tabular}{@{}l cccccc cc@{}}
\toprule
Policy & A & B & C & D & C$_{80}$ & D$_{80}$ & WBE & OD \\
\midrule
Fixed source quantile & 8.0/72.3 & 88.1/8.3 & 8.0/72.3 & 88.1/8.3 & 8.0/72.3 & 88.1/8.3 & 48.2 & 82.5 \\
Augmentation-pooled & 2.0/91.0 & 56.8/39.1 & 2.0/91.0 & 56.8/39.1 & 2.0/91.0 & 56.8/39.1 & 47.9 & 54.6 \\
Rolling quantile & 5.1/80.3 & 5.5/89.8 & 2.9/87.9 & 4.5/91.3 & 2.1/92.0 & 3.7/92.9 & 48.3 & 8.9 \\
Slow quantile (EMA) & 4.9/80.4 & 12.2/82.5 & 2.9/87.0 & 10.4/84.5 & 2.0/91.4 & 8.5/86.9 & 47.7 & 8.3 \\
Bounded (cap + EMA) & 5.4/78.3 & 64.2/30.3 & 3.6/83.4 & 64.1/30.5 & 2.8/85.8 & 64.0/30.8 & 47.4 & 59.6 \\
Bounded, no EMA & 5.5/78.2 & 62.6/32.1 & 3.5/84.0 & 62.5/32.3 & 2.9/86.3 & 62.5/32.5 & 47.5 & 58.3 \\
Median/MAD & 7.1/74.6 & 5.3/89.2 & 4.8/80.5 & 4.7/90.4 & 3.0/87.6 & 4.1/91.9 & 48.0 & 8.4 \\
Prior-corrected quantile & 8.2/71.8 & 83.8/11.4 & 7.8/72.6 & 83.3/11.7 & 7.8/72.8 & 82.3/12.4 & 47.6 & 78.7 \\
Per-image bulk correction & 7.0/76.6 & 72.6/23.7 & 7.0/76.6 & 72.6/23.7 & 7.0/76.6 & 72.6/23.7 & 48.1 & 67.4 \\
Tail anchor, $r{=}.5$ & 8.0/72.4 & 11.5/82.1 & 6.5/75.5 & 10.5/83.3 & 4.6/80.0 & 9.2/85.0 & 47.1 & 9.3 \\
BAT: bulk anchor & 7.8/72.8 & 71.6/23.2 & 7.1/74.1 & 70.9/23.8 & 6.2/76.0 & 70.2/24.5 & 47.4 & 67.0 \\
Tail anchor, $r{=}.05$ & 8.3/72.0 & 21.7/71.9 & 7.6/73.3 & 20.7/73.1 & 6.4/75.5 & 19.3/74.7 & 47.0 & 19.4 \\
Tail anchor, $r{=}.1$ & 8.4/71.8 & 20.3/73.3 & 7.6/73.2 & 19.2/74.7 & 6.3/75.7 & 17.7/76.4 & 47.0 & 18.0 \\
Tail anchor, $r{=}.25$ & 8.3/71.8 & 16.4/77.3 & 7.2/73.9 & 15.4/78.5 & 5.6/77.1 & 14.0/80.2 & 47.1 & 14.1 \\
CTA (ours) & 8.5/71.7 & 23.8/69.8 & 7.9/72.7 & 22.8/70.9 & 6.9/74.5 & 21.7/72.2 & 46.9 & 21.5 \\
\midrule
\textit{Oracle (labels)} & 5.5/79.3 & 5.1/90.1 & 5.5/79.3 & 5.1/90.1 & 5.5/79.3 & 5.1/90.1 & 47.6 & 0.0 \\
\bottomrule
\end{tabular}
\end{table}

\begin{table}[H]
\centering
\caption{M2AD (10 categories, 90 ordered illumination pairs each), PatchCore: audit FPR/FNR (\%) per condition, worst balanced error (WBE) and worst oracle deviation (OD).}
\scriptsize\setlength{\tabcolsep}{4pt}
\begin{tabular}{@{}l cccccc cc@{}}
\toprule
Policy & A & B & C & D & C$_{80}$ & D$_{80}$ & WBE & OD \\
\midrule
Fixed source quantile & 10.8/48.1 & 91.1/5.6 & 10.8/48.1 & 91.1/5.6 & 10.8/48.1 & 91.1/5.6 & 48.3 & 84.8 \\
Augmentation-pooled & 1.6/89.9 & 58.8/36.3 & 1.6/89.9 & 58.8/36.3 & 1.6/89.9 & 58.8/36.3 & 47.6 & 56.7 \\
Rolling quantile & 4.7/66.7 & 5.3/88.7 & 1.7/86.2 & 4.2/90.8 & 1.1/92.3 & 3.4/92.8 & 48.1 & 17.3 \\
Slow quantile (EMA) & 4.4/67.7 & 15.6/78.0 & 1.8/84.3 & 13.2/80.7 & 1.1/91.1 & 10.7/83.8 & 47.3 & 16.6 \\
Bounded (cap + EMA) & 5.5/63.1 & 73.1/21.2 & 4.0/72.5 & 73.0/21.5 & 3.8/74.2 & 72.8/21.8 & 47.3 & 68.2 \\
Bounded, no EMA & 5.7/62.1 & 72.2/22.2 & 3.9/73.7 & 72.1/22.5 & 3.7/75.2 & 72.0/22.8 & 47.4 & 67.6 \\
Median/MAD & 5.2/65.4 & 3.1/91.6 & 2.4/81.5 & 2.6/92.9 & 1.3/92.2 & 2.2/94.4 & 48.3 & 18.9 \\
Prior-corrected quantile & 10.7/47.9 & 86.2/8.7 & 10.6/49.0 & 85.5/9.1 & 10.6/49.0 & 84.0/10.0 & 47.5 & 80.8 \\
Per-image bulk correction & 7.8/63.9 & 77.6/20.1 & 7.8/63.9 & 77.6/20.1 & 7.8/63.9 & 77.6/20.1 & 48.9 & 71.4 \\
Tail anchor, $r{=}.5$ & 9.4/52.2 & 7.5/86.1 & 6.3/61.7 & 6.7/87.4 & 3.5/75.2 & 5.7/89.0 & 47.4 & 12.5 \\
BAT: bulk anchor & 8.9/52.5 & 74.2/19.9 & 6.7/58.8 & 72.9/21.2 & 4.8/66.6 & 71.1/23.0 & 47.1 & 69.8 \\
Tail anchor, $r{=}.05$ & 10.9/47.7 & 19.7/73.7 & 10.2/49.8 & 18.8/74.8 & 8.3/55.6 & 17.4/76.6 & 47.0 & 19.2 \\
Tail anchor, $r{=}.1$ & 10.8/48.0 & 17.4/75.9 & 9.9/50.6 & 16.4/77.2 & 7.3/58.4 & 15.0/79.0 & 47.0 & 17.1 \\
Tail anchor, $r{=}.25$ & 10.6/49.2 & 12.8/80.6 & 8.9/53.8 & 11.8/82.0 & 5.1/66.1 & 10.5/83.8 & 47.2 & 12.8 \\
CTA (ours) & 11.2/47.2 & 21.9/71.5 & 10.7/48.6 & 21.2/72.4 & 9.5/52.4 & 19.9/74.0 & 47.0 & 21.5 \\
\midrule
\textit{Oracle (labels)} & 5.4/63.0 & 5.0/89.0 & 5.4/63.0 & 5.0/89.0 & 5.4/63.0 & 5.0/89.0 & 47.0 & 0.0 \\
\bottomrule
\end{tabular}
\end{table}

% Generated by claude_ext/v3_report.py
\begin{table}[H]
\centering
\caption{AeBAD-S, illumination change: audit FPR/FNR (\%), balanced error (BE, \%) and oracle deviation (OD, points) per condition, averaged over the three detectors.}
\scriptsize\setlength{\tabcolsep}{4pt}
\begin{tabular}{@{}l ccccccccc@{}}
\toprule
 & \multicolumn{3}{c}{B} & \multicolumn{3}{c}{D} & \multicolumn{3}{c}{D$_{80}$} \\
\cmidrule(lr){2-4}\cmidrule(lr){5-7}\cmidrule(lr){8-10}
Policy & FPR/FNR & BE & OD & FPR/FNR & BE & OD & FPR/FNR & BE & OD \\
\midrule
Fixed source quantile & 28.1/61.3 & 44.7 & 24.7 & 28.1/61.3 & 44.7 & 24.7 & 28.1/61.3 & 44.7 & 24.7 \\
Rolling quantile & 6.3/87.4 & 46.9 & 0.8 & 1.1/94.5 & 47.8 & 5.4 & 0.0/97.1 & 48.6 & 7.3 \\
Median/MAD & 4.9/88.5 & 46.7 & 4.0 & 1.6/93.3 & 47.4 & 4.9 & 0.6/95.5 & 48.1 & 6.1 \\
Bounded (cap + EMA) & 6.1/87.9 & 47.0 & 2.4 & 0.9/94.2 & 47.6 & 5.4 & 0.1/96.3 & 48.2 & 6.8 \\
Per-image bulk correction & 6.1/88.6 & 47.3 & 3.3 & 6.1/88.6 & 47.3 & 3.3 & 6.1/88.6 & 47.3 & 3.3 \\
BAT: bulk anchor & 7.7/87.3 & 47.5 & 2.3 & 7.5/86.9 & 47.2 & 2.6 & 8.9/85.9 & 47.4 & 3.4 \\
Tail anchor, $r{=}.5$ & 1.6/93.6 & 47.6 & 4.7 & 0.5/95.5 & 48.0 & 6.2 & 0.0/96.8 & 48.4 & 7.1 \\
Tail anchor, $r{=}.05$ & 0.5/95.6 & 48.1 & 6.2 & 0.0/96.8 & 48.4 & 7.1 & 0.0/97.6 & 48.8 & 7.5 \\
\textbf{CTA (ours)} & 0.5/95.6 & 48.1 & 6.2 & 0.0/96.8 & 48.4 & 7.1 & 0.0/97.5 & 48.8 & 7.5 \\
\midrule
\textit{Oracle (labels)} & 5.3/87.9 & 46.6 & 0.0 & 5.3/87.9 & 46.6 & 0.0 & 5.3/87.9 & 46.6 & 0.0 \\
\bottomrule
\end{tabular}
\end{table}

\begin{table}[H]
\centering
\caption{AeBAD-S, background change: audit FPR/FNR (\%), balanced error (BE, \%) and oracle deviation (OD, points) per condition, averaged over the three detectors.}
\scriptsize\setlength{\tabcolsep}{4pt}
\begin{tabular}{@{}l ccccccccc@{}}
\toprule
 & \multicolumn{3}{c}{B} & \multicolumn{3}{c}{D} & \multicolumn{3}{c}{D$_{80}$} \\
\cmidrule(lr){2-4}\cmidrule(lr){5-7}\cmidrule(lr){8-10}
Policy & FPR/FNR & BE & OD & FPR/FNR & BE & OD & FPR/FNR & BE & OD \\
\midrule
Fixed source quantile & 25.4/37.7 & 31.5 & 35.8 & 25.4/37.7 & 31.5 & 35.8 & 25.4/37.7 & 31.5 & 35.8 \\
Rolling quantile & 2.3/90.3 & 46.3 & 2.1 & 2.1/95.3 & 48.7 & 4.7 & 2.2/95.3 & 48.7 & 4.6 \\
Median/MAD & 2.6/89.7 & 46.2 & 2.7 & 2.0/95.5 & 48.8 & 4.8 & 2.0/94.9 & 48.5 & 4.5 \\
Bounded (cap + EMA) & 3.5/87.2 & 45.3 & 2.6 & 2.5/92.2 & 47.4 & 3.2 & 2.2/93.1 & 47.6 & 3.5 \\
Per-image bulk correction & 9.4/61.3 & 35.4 & 16.0 & 9.4/61.3 & 35.4 & 16.0 & 9.4/61.3 & 35.4 & 16.0 \\
BAT: bulk anchor & 10.4/64.9 & 37.7 & 14.7 & 10.6/64.8 & 37.7 & 14.8 & 11.1/64.6 & 37.8 & 15.2 \\
Tail anchor, $r{=}.5$ & 3.8/84.2 & 44.0 & 3.0 & 3.4/88.8 & 46.1 & 3.5 & 2.7/93.1 & 47.9 & 3.4 \\
Tail anchor, $r{=}.05$ & 5.7/77.0 & 41.3 & 8.5 & 6.1/76.2 & 41.2 & 8.6 & 3.3/88.0 & 45.6 & 3.7 \\
\textbf{CTA (ours)} & 5.9/76.5 & 41.2 & 8.9 & 7.3/74.3 & 40.8 & 9.9 & 3.5/87.5 & 45.5 & 4.0 \\
\midrule
\textit{Oracle (labels)} & 2.9/86.8 & 44.8 & 0.0 & 2.9/86.8 & 44.8 & 0.0 & 2.9/86.8 & 44.8 & 0.0 \\
\bottomrule
\end{tabular}
\end{table}

\begin{table}[H]
\centering
\caption{AeBAD-S, view change: audit FPR/FNR (\%), balanced error (BE, \%) and oracle deviation (OD, points) per condition, averaged over the three detectors.}
\scriptsize\setlength{\tabcolsep}{4pt}
\begin{tabular}{@{}l ccccccccc@{}}
\toprule
 & \multicolumn{3}{c}{B} & \multicolumn{3}{c}{D} & \multicolumn{3}{c}{D$_{80}$} \\
\cmidrule(lr){2-4}\cmidrule(lr){5-7}\cmidrule(lr){8-10}
Policy & FPR/FNR & BE & OD & FPR/FNR & BE & OD & FPR/FNR & BE & OD \\
\midrule
Fixed source quantile & 46.4/44.5 & 45.5 & 31.8 & 46.4/44.5 & 45.5 & 31.8 & 46.4/44.5 & 45.5 & 31.8 \\
Rolling quantile & 10.0/81.3 & 45.7 & 4.8 & 3.6/86.6 & 45.1 & 10.7 & 1.1/91.2 & 46.1 & 14.2 \\
Median/MAD & 13.2/77.0 & 45.1 & 3.0 & 5.8/85.4 & 45.6 & 9.0 & 1.0/92.5 & 46.8 & 14.9 \\
Bounded (cap + EMA) & 13.0/76.2 & 44.6 & 4.1 & 7.0/81.8 & 44.4 & 7.4 & 4.1/87.4 & 45.7 & 10.8 \\
Per-image bulk correction & 20.3/66.0 & 43.1 & 9.5 & 20.3/66.0 & 43.1 & 9.5 & 20.3/66.0 & 43.1 & 9.5 \\
BAT: bulk anchor & 20.0/68.5 & 44.2 & 9.5 & 24.3/66.8 & 45.6 & 11.2 & 26.1/66.5 & 46.3 & 12.0 \\
Tail anchor, $r{=}.5$ & 3.9/89.8 & 46.8 & 14.1 & 2.4/92.8 & 47.6 & 14.5 & 0.9/95.0 & 47.9 & 16.2 \\
Tail anchor, $r{=}.05$ & 7.7/87.0 & 47.4 & 13.2 & 2.5/93.3 & 47.9 & 14.6 & 1.4/94.4 & 47.9 & 15.6 \\
\textbf{CTA (ours)} & 11.6/83.3 & 47.5 & 13.8 & 2.9/92.5 & 47.7 & 15.0 & 1.6/94.4 & 48.0 & 15.5 \\
\midrule
\textit{Oracle (labels)} & 14.5/76.2 & 45.3 & 0.0 & 14.5/76.2 & 45.3 & 0.0 & 14.5/76.2 & 45.3 & 0.0 \\
\bottomrule
\end{tabular}
\end{table}

\begin{table}[H]
\centering
\caption{AeBAD-S, no change of domain: audit FPR/FNR (\%), balanced error (BE, \%) and oracle deviation (OD, points) per condition, averaged over the three detectors.}
\scriptsize\setlength{\tabcolsep}{4pt}
\begin{tabular}{@{}l ccccccccc@{}}
\toprule
 & \multicolumn{3}{c}{A} & \multicolumn{3}{c}{C} & \multicolumn{3}{c}{C$_{80}$} \\
\cmidrule(lr){2-4}\cmidrule(lr){5-7}\cmidrule(lr){8-10}
Policy & FPR/FNR & BE & OD & FPR/FNR & BE & OD & FPR/FNR & BE & OD \\
\midrule
Fixed source quantile & 13.3/67.1 & 40.2 & 8.3 & 13.3/67.1 & 40.2 & 8.3 & 13.3/67.1 & 40.2 & 8.3 \\
Rolling quantile & 5.7/77.1 & 41.4 & 0.9 & 2.0/85.3 & 43.7 & 6.4 & 0.1/93.4 & 46.8 & 11.4 \\
Median/MAD & 3.8/80.5 & 42.1 & 5.9 & 2.1/84.2 & 43.2 & 6.2 & 0.5/90.0 & 45.2 & 9.5 \\
Bounded (cap + EMA) & 5.3/77.7 & 41.5 & 1.3 & 2.1/83.0 & 42.6 & 5.2 & 0.5/90.4 & 45.5 & 9.7 \\
Per-image bulk correction & 8.4/73.2 & 40.8 & 2.8 & 8.4/73.2 & 40.8 & 2.8 & 8.4/73.2 & 40.8 & 2.8 \\
BAT: bulk anchor & 10.4/70.9 & 40.7 & 5.0 & 10.2/70.6 & 40.4 & 5.0 & 9.8/71.1 & 40.4 & 4.6 \\
Tail anchor, $r{=}.5$ & 4.8/77.4 & 41.1 & 3.4 & 3.0/80.1 & 41.6 & 3.8 & 2.0/83.6 & 42.8 & 5.6 \\
Tail anchor, $r{=}.05$ & 5.4/77.2 & 41.3 & 3.0 & 4.8/78.7 & 41.7 & 2.7 & 3.3/81.1 & 42.2 & 3.7 \\
\textbf{CTA (ours)} & 5.4/76.9 & 41.1 & 3.1 & 5.0/78.3 & 41.7 & 2.9 & 3.9/80.6 & 42.2 & 3.3 \\
\midrule
\textit{Oracle (labels)} & 6.4/76.8 & 41.6 & 0.0 & 6.4/76.8 & 41.6 & 0.0 & 6.4/76.8 & 41.6 & 0.0 \\
\bottomrule
\end{tabular}
\end{table}

\section{Post hoc: window length and adaptation delay}
\label{app:window}
This appendix is not a registered analysis. It was added after all studies, on data that had been evaluated, to answer two questions that the registered reports leave open: how the frozen window of $W{=}128$ items affects the anchors, and how a threshold behaves in the items that follow a change, which the audit of the final threshold does not show. The frozen policy and runner code is imported unchanged, and the streams are those of Studies 2 and 3. With $W{=}128$ the replay reproduces the final thresholds of all \WinRunsSyn\ registered runs of Study 2 and all \WinRunsReal\ of Study 3 exactly.

\begin{figure}[t]
\centering
\includegraphics[width=\textwidth]{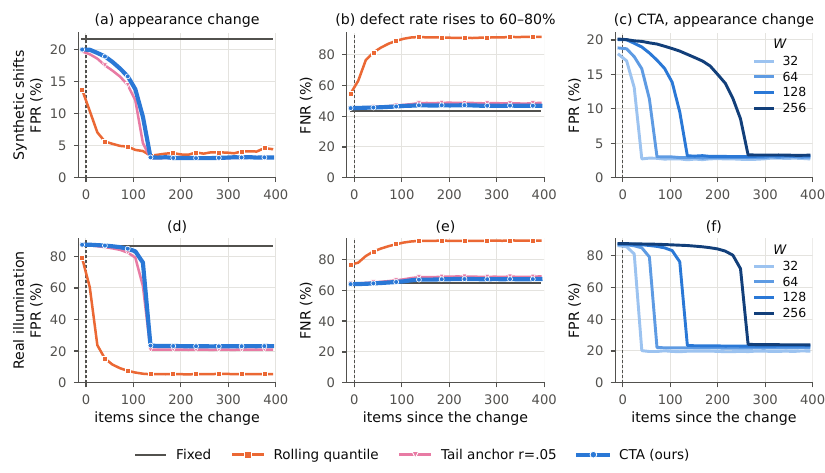}
\caption{Post hoc time course of the audit error of the current threshold, averaged over categories, seeds and detectors. Top: confirmatory categories of Study 2 under the new synthetic shifts. Bottom: M2AD under a change of illumination. (a, d) FPR after an appearance change and (b, e) FNR after the defect rate rises to 60--80\% without an appearance change, $W{=}128$. (c, f) CTA after an appearance change for four window lengths.}
\label{fig:timecourse}
\end{figure}

\paragraph{Setup.} The fixed threshold, the rolling quantile, the plain tail anchor and CTA are replayed with $W\in\{32,64,128,256\}$. The warm-up is $\min(64,W)$ items and thresholds are still updated every 16 items. After every update the current threshold is scored on the audit set, which gives FPR and FNR as functions of the number of items since the change (\cref{fig:timecourse}). \emph{Delay} is the first update at which the mean FPR after an appearance change is within two points of its value at the end of the stream. SD$_\tau$ is the standard deviation of the final threshold over the five stream seeds, in calibration MADs, without a change. Aggregation is that of the registered reports.

\begin{table}[t]
\caption{Post hoc sensitivity to the window length $W$ ($^\star$: frozen value). WBE, OD, FPR after an appearance change and the rise in FNR from A to C$_{80}$ as in \cref{tab:confirm,tab:real}; SD$_\tau$ in calibration MADs; delay in items. Averaged over the three detectors.}
\label{tab:window}
\centering\scriptsize\setlength{\tabcolsep}{4pt}
% Generated by claude_ext/v6_report.py
\begin{tabular}{@{}rl ccccc ccccc@{}}
\toprule
 & & \multicolumn{5}{c}{Synthetic shifts (Study 2, confirmatory)} & \multicolumn{5}{c}{Real illumination (M2AD)} \\
\cmidrule(lr){3-7}\cmidrule(l){8-12}
$W$ & Policy & WBE & FPR$_\mathrm{Bn}$ & rise$_{\mathrm{C}80}$ & SD$_\tau$ & delay & OD & FPR$_\mathrm{B}$ & rise$_{\mathrm{C}80}$ & SD$_\tau$ & delay \\
\midrule
32 & Rolling quantile & 46.0 & 6.2 & +38.9 & 1.92 & 8 & 11.6 & 6.6 & +17.1 & 1.10 & 24 \\
 & Tail anchor $r{=}.05$ & 30.5 & 2.7 & +4.7 & 0.26 & 40 & 17.5 & 18.9 & +5.1 & 0.33 & 40 \\
 & \textbf{CTA} & 29.9 & 2.7 & +3.5 & 0.26 & 40 & 18.5 & 19.9 & +4.3 & 0.33 & 40 \\
\addlinespace[2pt]
64 & Rolling quantile & 46.0 & 5.3 & +38.6 & 1.75 & 24 & 11.2 & 6.2 & +17.2 & 0.78 & 56 \\
 & Tail anchor $r{=}.05$ & 30.1 & 2.9 & +4.0 & 0.24 & 72 & 18.0 & 19.6 & +4.9 & 0.23 & 72 \\
 & \textbf{CTA} & 29.3 & 3.0 & +2.1 & 0.24 & 72 & 20.4 & 21.9 & +3.7 & 0.24 & 72 \\
\addlinespace[2pt]
128$^\star$ & Rolling quantile & 46.6 & 4.5 & +38.5 & 1.04 & 40 & 11.4 & 5.4 & +16.3 & 0.61 & 104 \\
 & Tail anchor $r{=}.05$ & 29.6 & 3.1 & +3.5 & 0.16 & 136 & 19.3 & 20.9 & +4.8 & 0.17 & 136 \\
 & \textbf{CTA} & 28.9 & 3.1 & +1.7 & 0.15 & 136 & 21.5 & 23.2 & +3.5 & 0.18 & 136 \\
\addlinespace[2pt]
256 & Rolling quantile & 46.7 & 3.9 & +36.0 & 0.82 & 40 & 11.5 & 5.1 & +15.8 & 0.45 & 184 \\
 & Tail anchor $r{=}.05$ & 29.3 & 3.2 & +3.0 & 0.12 & 248 & 19.9 & 21.6 & +4.4 & 0.12 & 264 \\
 & \textbf{CTA} & 28.7 & 3.3 & +1.7 & 0.11 & 264 & 22.1 & 23.8 & +3.1 & 0.12 & 264 \\
\bottomrule
\end{tabular}

\end{table}

\paragraph{The anchors respond one window late.} After a change that raises the scores, the lowest scores of the window are the pre-change items, so a low quantile of the window stays where it was until almost all of them have left. CTA's delay is $W+8$ items in both studies (\cref{tab:window}): \WinSynCtaWThreeTwoDelay, \WinSynCtaWSixFourDelay, \WinSynCtaWOneTwoEightDelay\ and \WinSynCtaWTwoFiveSixDelay\ items, the first update after the window holds post-change items only. The plain tail anchor has the same delays, except \WinSynTailWTwoFiveSixDelay\ items at $W{=}256$ on the synthetic shifts. With $W{=}128$ CTA's FPR on the synthetic shifts is \WinSynCtaFprBefore\% at the change, still \WinSynCtaFprAtHalf\% after 56 items and \WinSynCtaFprAtLate\% after 120, and \WinSynCtaWOneTwoEightFprShift\% from 136 on. On M2AD the same four values are \WinRealCtaFprBefore\%, \WinRealCtaFprAtHalf\%, \WinRealCtaFprAtLate\% and \WinRealCtaWOneTwoEightFprShift\%. The audit of the final threshold therefore understates the false alarms of a deployment. Over the 400 items after a change the realised FPR of CTA is \WinSynCtaOnlineFprFourZeroZero\% on the synthetic shifts and \WinRealCtaOnlineFprFourZeroZero\% on M2AD, against \WinSynQuantOnlineFprFourZeroZero\% and \WinRealQuantOnlineFprFourZeroZero\% for the rolling quantile and \WinSynFixedOnlineFprFourZeroZero\% and \WinRealFixedOnlineFprFourZeroZero\% for the fixed threshold. The rolling quantile reads the upper tail, which the change fills at once, and is within two points after \WinSynQuantWOneTwoEightDelay\ items on the synthetic shifts.

\paragraph{The same slowness protects against bursts.} When the defect rate rises to 60--80\% without an appearance change, the rolling quantile's FNR goes from \WinSynQuantFnrBurstStart\% to \WinSynQuantFnrBurstEarly\% within 56 items and ends at \WinSynQuantFnrBurstEnd\% (\cref{fig:timecourse}b). CTA moves from \WinSynCtaFnrBurstStart\% to \WinSynCtaFnrBurstEarly\% and \WinSynCtaFnrBurstEnd\%. On M2AD the rolling quantile goes from \WinRealQuantFnrBurstStart\% to \WinRealQuantFnrBurstEnd\% and CTA from \WinRealCtaFnrBurstStart\% to \WinRealCtaFnrBurstEnd\%.

\paragraph{Window length.} The frozen window is not a special value. Over the four lengths CTA's WBE on the synthetic shifts is \WinSynCtaWbeMin--\WinSynCtaWbeMax\%, its FPR after a new shift \WinSynCtaFprShiftMin--\WinSynCtaFprShiftMax\% and its rise in FNR \WinSynCtaRiseMin--\WinSynCtaRiseMax\ points, the largest at $W{=}32$; at every length the rise is smaller than that of the plain tail anchor. A window of 32 items cuts the delay to \WinSynCtaWThreeTwoDelay\ items and the realised FPR over 400 items to \WinSynCtaWThreeTwoOnline\% (M2AD: \WinRealCtaWThreeTwoOnline\%). It doubles the rise in FNR (\WinSynCtaWThreeTwoRise\ against \WinSynCtaWOneTwoEightRise\ points). On M2AD no length restores the nominal rate: the FPR after a change is \WinRealCtaFprShiftMin--\WinRealCtaFprShiftMax\%, lowest for the shortest window, and the oracle deviation \WinRealCtaWThreeTwoOd--\WinRealCtaWTwoFiveSixOd.

\paragraph{Finite windows.} With $W{=}128$ and $\hat\pi=0.8$ the compensated level $r(1-\hat\pi)=0.01$ selects the third-smallest score of the window. The threshold is nevertheless stable across stream seeds: SD$_\tau$ of CTA is \WinSynCtaWOneTwoEightSd\ MADs without a change and \WinSynCtaWOneTwoEightSdCx\ at 60--80\% defects on the synthetic data (M2AD: \WinRealCtaWOneTwoEightSd\ and \WinRealCtaWOneTwoEightSdCx), against \WinSynQuantWOneTwoEightSd\ for the rolling quantile. At $W{=}32$ it is \WinSynCtaWThreeTwoSd\ and \WinSynCtaWThreeTwoSdCx.

\paragraph{Not examined.} All changes here are abrupt and raise the scores. For a change that lowers them the mechanism predicts a fast response, since a low quantile follows as soon as a fraction $r$ of the window is new, but we did not test it. Gradual drifts, bursts shorter than the window and an update interval other than 16 items were not examined either.

\section{Secondary analysis: a detector of another family, and separability}
\label{app:padim}
The three detectors of Studies 1--3 are memory-bank detectors. After the studies we added PaDiM~\citep{defard2021padim}, which models every patch position with one Gaussian. A design document fixed the detector, the policies and eleven predictions before any PaDiM score of the five datasets existed, and the runner refuses to run if the document or the code has changed. The datasets had been evaluated with the other detectors, so this is a pre-specified secondary analysis and not a registered study. The stratification at the end of this appendix is post hoc for the registered detectors.

\paragraph{Detector and policies.} PaDiM uses a ResNet-18 with the preprocessing of the standard PatchCore (resize to 256, centre crop of 224). The features of the first three stages are brought to a $56{\times}56$ grid and concatenated, and 100 of the 448 channels are drawn once. Every position has the mean and the covariance (plus $0.01\,I$) of the fit images. The anomaly map is the Mahalanobis distance, upsampled to $224{\times}224$ and smoothed with a Gaussian of $\sigma=4$, and the image score is its maximum. Nothing was tuned. The policies are those that need only image scores and no setting chosen per detector: the fixed threshold, the rolling quantile, median/MAD, the two plain tail anchors and CTA as frozen. BAT and the per-image correction need a patch-distance channel and a slope fitted per detector, and the cap and the EMA rate of bounded recalibration were selected per detector in Study 1. Data, roles, streams and conditions are those of Studies 2 and 3, replayed by the same functions.

\begin{table}[t]
\caption{PaDiM under the frozen score-only policies. Left: the \PadSynCategories\ confirmatory categories of Study 2 (WBE over ten conditions). Right: M2AD (WBE and OD over six conditions). FPR and FNR in \%, rise in FNR from A to C$_{80}$ in points.}
\label{tab:padim}
\centering\scriptsize\setlength{\tabcolsep}{3pt}
\resizebox{\textwidth}{!}{% Generated by claude_ext/v7_report.py
\begin{tabular}{@{}l cccccc ccccccc@{}}
\toprule
 & \multicolumn{6}{c}{Synthetic shifts (14 categories)} & \multicolumn{7}{c}{Real illumination (M2AD)} \\
\cmidrule(lr){2-7}\cmidrule(l){8-14}
Policy & WBE & FPR$_\mathrm{A}$ & FNR$_\mathrm{A}$ & FPR$_\mathrm{Bn}$ & FNR$_\mathrm{Bn}$ & rise$_{\mathrm{C}80}$ & WBE & OD & FPR$_\mathrm{A}$ & FNR$_\mathrm{A}$ & FPR$_\mathrm{B}$ & FNR$_\mathrm{B}$ & rise$_{\mathrm{C}80}$ \\
\midrule
Fixed source quantile & 37.7 & 5.1 & 62.3 & 13.0 & 62.3 & +0.0 & 46.1 & 50.4 & 9.5 & 72.7 & 54.9 & 37.4 & +0.0 \\
Rolling quantile & 47.7 & 5.1 & 68.6 & 4.8 & 68.9 & +24.3 & 49.4 & 9.7 & 7.0 & 80.8 & 7.5 & 87.5 & +12.8 \\
Median/MAD & 47.9 & 5.1 & 66.5 & 5.7 & 64.6 & +27.3 & 49.4 & 10.8 & 5.4 & 85.7 & 5.4 & 90.8 & +9.6 \\
Tail anchor, $r{=}.5$ & 42.4 & 4.7 & 63.8 & 3.6 & 69.4 & +17.7 & 48.9 & 7.4 & 7.5 & 77.8 & 6.4 & 90.0 & +10.9 \\
Tail anchor, $r{=}.05$ & 37.3 & 4.3 & 63.5 & 3.1 & 71.1 & +2.6 & 48.2 & 9.1 & 9.8 & 72.1 & 9.8 & 85.8 & +6.0 \\
\textbf{CTA} & 37.2 & 4.3 & 63.3 & 3.1 & 71.1 & +1.8 & 48.1 & 9.5 & 9.9 & 71.8 & 10.3 & 85.1 & +4.8 \\
\midrule
\textit{Oracle (labels)} & 35.9 & 5.5 & 65.6 & 5.4 & 66.3 & +0.0 & 47.3 & 0.0 & 7.4 & 78.2 & 7.5 & 87.1 & +0.0 \\
\bottomrule
\end{tabular}
}
\end{table}

\begin{table}[t]
\caption{The eleven predictions fixed before any PaDiM score existed. Differences in points with paired category-bootstrap 95\% intervals (2{,}000 resamples). \checkmark: supported by the point estimate.}
\label{tab:padimhyp}
\centering\scriptsize\setlength{\tabcolsep}{4pt}
% Generated by claude_ext/v7_report.py
\begin{tabular}{@{}l cc@{}}
\toprule
Prediction (points) & Synthetic shifts (A) & M2AD (B) \\
\midrule
1. WBE: CTA $-$ Fixed $<0$ & $-0.5$ [$-4.1$, $+2.3$] \checkmark & $+2.0$ [$+0.0$, $+3.8$] $\times$ \\
2. FNR rise A$\to$C$_{80}$: CTA $-$ tail $<0$ & $-0.8$ [$-1.5$, $-0.1$] \checkmark & $-1.3$ [$-2.2$, $-0.5$] \checkmark \\
3. WBE: CTA $-$ tail $\le +1.0$ & $-0.1$ [$-0.6$, $+0.0$] \checkmark & $-0.1$ [$-0.1$, $-0.0$] \checkmark \\
4. FNR rise A$\to$C$_{80}$: CTA $-$ rolling quantile $<0$ & $-22.5$ [$-38.8$, $-7.9$] \checkmark & $-8.1$ [$-13.0$, $-3.7$] \checkmark \\
5. $|$FPR after a change $-5|$: CTA $-$ Fixed $<0$ & $-6.1$ [$-15.8$, $+1.2$] \checkmark & $-44.5$ [$-60.6$, $-27.8$] \checkmark \\
6. OD: CTA $-$ Fixed $<0$ & -- & $-40.9$ [$-53.9$, $-24.6$] \checkmark \\
\bottomrule
\end{tabular}

\end{table}

\paragraph{Results.} PaDiM separates worse than the memory-bank detectors on the synthetic data (audit AUROC \PadSynAucClean\% without a shift) and about as well on M2AD (\PadRealAucIn\% under the calibration illumination, \PadRealAucCross\% after a change). \PadTestsHeld\ of the \PadTestsTotal\ predictions hold in the point estimate, \PadTestsCiHeld\ of them with an interval that excludes the null (\cref{tab:padimhyp}).
\begin{itemize}
\item \emph{Invariance to the defect rate.} At 60--80\% defects the rolling quantile's FNR rises by \PadSynQuantRise\ points on the synthetic data and by \PadRealQuantRise\ on M2AD, and CTA's by \PadSynCtaRise\ and \PadRealCtaRise. Compensation again lowers the rise of the plain tail anchor (\PadSynTailRise\ and \PadRealTailRise).
\item \emph{Calibration after a change.} After a new synthetic shift CTA returns the FPR from \PadSynFixedFprBn\% to \PadSynCtaFprBn\% (oracle: \PadSynOracleFprBn\%). On M2AD it lowers the FPR after a change of illumination from \PadRealFixedFprB\% to \PadRealCtaFprB\%, which is closer to the nominal rate than with the memory-bank detectors (\RealCtaFprB\%). Its oracle deviation (\PadRealCtaOd) is close to the rolling quantile's (\PadRealQuantOd), and \PadRealOdCloser\ of the \PadRealOdOthers\ other label-free policies, the two plain tail anchors, are closer to the oracle.
\item \emph{The prediction that fails.} On M2AD CTA's WBE is \PadRealCtaWbe\%, above the fixed threshold's \PadRealFixedWbe\% (B1: \PadTestBOne\ points, and the interval excludes zero). After a change the fixed threshold flags \PadRealFixedFprB\% of the normal items and misses \PadRealFixedFnrB\% of the defects. With an AUROC of \PadRealAucCross\% no threshold near the nominal rate has a lower balanced error than that: the labelled oracle's WBE is \PadRealOracleWbe\%. On the synthetic data the margins over the fixed threshold are small too (A1 and A5 hold without an interval).
\item \emph{AeBAD-S.} PaDiM does not separate this dataset (audit AUROC \PadAebadAucSame\% without a change and \PadAebadAucIllumination\% under the illumination change), so it says little. The illumination change lowers the scores, and the fixed threshold and CTA then raise no alarm (FPR \PadAebadCtaFprIllumination\%, FNR \PadAebadCtaFnrIllumination\%), where the oracle has \PadAebadOracleFprIllumination\% and \PadAebadOracleFnrIllumination\%. This is the too-high error of \cref{sec:real} again.
\end{itemize}

\begin{table}[t]
\caption{M2AD by separability. Ordered pairs of illuminations are binned by the detector's audit AUROC under the new illumination (computed with labels). FPR, FNR and oracle deviation after the change at 5\% defects (B), and the rise in FNR when the defect rate under the new illumination is 60--80\% instead (D$_{80}$). Pairs have equal weight within a detector; the first block averages the three registered detectors.}
\label{tab:separability}
\centering\scriptsize\setlength{\tabcolsep}{3pt}
\resizebox{\textwidth}{!}{% Generated by claude_ext/v7_report.py
\begin{tabular}{@{}ll cccccccccccc@{}}
\toprule
 &  & \multicolumn{4}{c}{AUROC $<.60$} & \multicolumn{4}{c}{$.60\le$ AUROC $<.70$} & \multicolumn{4}{c}{AUROC $\ge.70$} \\
\cmidrule(lr){3-6}\cmidrule(lr){7-10}\cmidrule(lr){11-14}
Detectors & Policy & FPR$_\mathrm{B}$ & FNR$_\mathrm{B}$ & OD$_\mathrm{B}$ & rise$_{\mathrm{B}\to\mathrm{D}80}$ & FPR$_\mathrm{B}$ & FNR$_\mathrm{B}$ & OD$_\mathrm{B}$ & rise$_{\mathrm{B}\to\mathrm{D}80}$ & FPR$_\mathrm{B}$ & FNR$_\mathrm{B}$ & OD$_\mathrm{B}$ & rise$_{\mathrm{B}\to\mathrm{D}80}$ \\
\midrule
Registered (3) & Fixed & 92.2 & 6.4 & 85.9 & +0.0 & 75.2 & 17.6 & 69.1 & +0.0 & 65.6 & 14.8 & 67.7 & +0.0 \\
share of pairs: 73 / 19 / 8\% & Rolling quantile & 6.1 & 90.9 & 1.9 & +2.5 & 4.2 & 84.3 & 2.1 & +6.9 & 1.9 & 86.4 & 3.0 & +6.5 \\
 & Tail anchor, $r{=}.05$ & 24.1 & 73.5 & 20.4 & +2.4 & 12.2 & 73.8 & 14.7 & +3.6 & 13.5 & 56.8 & 21.1 & +7.1 \\
 & \textbf{CTA} & 26.6 & 71.0 & 22.9 & +2.2 & 13.7 & 72.4 & 16.2 & +3.2 & 15.2 & 54.9 & 22.8 & +6.7 \\
 & \textit{Oracle (labels)} & 5.6 & 91.5 & 0.0 & +0.0 & 4.1 & 84.3 & 0.0 & +0.0 & 1.8 & 86.2 & 0.0 & +0.0 \\
\midrule
PaDiM & Fixed & 58.7 & 38.9 & 54.0 & +0.0 & 56.7 & 32.1 & 50.5 & +0.0 & 32.9 & 40.1 & 33.2 & +0.0 \\
share of pairs: 62 / 25 / 13\% & Rolling quantile & 8.0 & 90.7 & 2.3 & +3.2 & 7.5 & 84.4 & 2.6 & +10.0 & 5.2 & 78.5 & 3.4 & +14.8 \\
 & Tail anchor, $r{=}.05$ & 11.2 & 87.7 & 9.5 & +1.7 & 8.4 & 84.2 & 7.3 & +3.0 & 5.5 & 79.4 & 9.6 & +4.7 \\
 & \textbf{CTA} & 12.0 & 86.9 & 10.3 & +1.9 & 8.7 & 84.0 & 7.5 & +2.8 & 5.6 & 79.2 & 9.8 & +4.2 \\
 & \textit{Oracle (labels)} & 7.7 & 91.0 & 0.0 & +0.0 & 7.9 & 83.2 & 0.0 & +0.0 & 5.7 & 76.3 & 0.0 & +0.0 \\
\bottomrule
\end{tabular}
}
\end{table}

\paragraph{Where the detector still separates.} The registered detectors reach a post-change AUROC of at least $.70$ in \SepRegShareHigh\% of the M2AD pairs and PaDiM in \SepPadShareHigh\% (\cref{tab:separability}). Before computing the strata we had stated one expectation: the rolling quantile's rise in FNR from B to D$_{80}$ exceeds CTA's by more in the high stratum than in the low one. It holds for PaDiM, where the gap is $\SepPadGapLow$, $\SepPadGapMid$ and $\SepPadGapHigh$ points from the low to the high stratum. It does not hold for the registered detectors ($\SepRegGapLow$, $\SepRegGapMid$ and $\SepRegGapHigh$). CTA's oracle deviation shows no trend over the strata (\SepRegCtaOdLow, \SepRegCtaOdMid\ and \SepRegCtaOdHigh\ for the registered detectors). Even in the high stratum the labelled oracle misses \SepRegOracleFnrHigh\% of the defects with the registered detectors and \SepPadOracleFnrHigh\% with PaDiM. M2AD with a single calibration illumination therefore has no regime in which a detector separates well at the nominal rate, and whether CTA's invariance is worth more with a detector that keeps its separability under a real change of illumination remains open.

\section{A change-triggered restart: CTA-R and CTA-RS}
\label{app:restart}
\Cref{app:window} found that the anchors respond one window after a change that raises the scores, and \cref{sec:real} that real illumination also changes the scale of the scores. After the studies we explored remedies on the data of Studies 2 and 3, fixed two of them and one descriptive variant in a design document, and tested them on two datasets that this project had not touched. CTA as frozen stays the method of Studies 1--3, and nothing here changes a registered result. Registration was local, as for the studies: the document, the policies, the runner and the analysis are hashed in a freeze record written before any score of the two datasets existed.

\paragraph{The signal.} A burst of defects and an appearance change both raise many scores, and they differ in the low tail. Under a burst the normal items stay where they were. Under a change of the whole appearance none of them does. If defects score above the normal median, $m$ consecutive items at defect fraction $\pi$ contain no item below that median with probability $((1+\pi)/2)^m$, which is $10^{-4}$ at $\pi=.5$ and $.034$ at $\pi=.8$ for $m=32$. After a change that lifts every score above the old median the event is certain. The bound applies to the updates just after a burst begins; once the older part of the window holds the burst, its median is a defect score and a restart is less likely still.

\paragraph{CTA-R.} At every update, if the window holds at least $2m$ scores and the smallest of the last $m$ exceeds the median of the older ones, the window is cut to the last $m$ scores, and the CTA update then runs unchanged. We use $m=32$. Until its first restart CTA-R is CTA exactly. A change that lowers the scores triggers no restart; the anchor follows it within a few items already.

\paragraph{CTA-RS.} CTA-R, and from a restart until the window again holds $W$ scores every update re-estimates the scale of the normal scores from two low quantiles, the slope that LSA-C of \cref{app:study3} applies at every update:
\[
b=\frac{Q_{.5(1-\hat\pi)}(S)-Q_{.05(1-\hat\pi)}(S)}{Q_{.5}(C)-Q_{.05}(C)}\ \text{clipped to}\ [\tfrac12,2],\qquad \tau=Q_{.05(1-\hat\pi)}(S)+b\,\bigl(\tau_0-Q_{.05}(C)\bigr),
\]
with $S$ the window, $C$ the calibration scores and $\hat\pi$ CTA's own estimate. Afterwards $b$ is frozen until the next restart, and $b=1$ before the first. The scale is thus attributed to the appearance only in the items that follow a detected change. A burst that begins together with the change is absorbed into $b$, which \cref{prop:confound} says no score-only rule can avoid. CTA-RS (pre) lowers the two levels by the defect fraction estimated just before the change instead of $\hat\pi$.

\paragraph{Exploration (development).} Ten variants were replayed on the confirmatory data of Study 2 and on M2AD with the three detectors and PaDiM (the design document says thirteen, which counts three reference policies). Mixing CTA with the plain tail anchor, or switching to it when the threshold has moved by more than two MADs, lay between the two on every metric, as expected since CTA is the tail anchor plus compensation. The others were the restart with $m\in\{32,48\}$, the two scale variants with $m\in\{32,48\}$, one of them also with a bound of $1.5$, and a restart that re-learns the gap between anchor and threshold by matching the alarm rate before the change. The three policies above were carried forward with the values of the exploration, CTA-RS (pre) for description only. \Cref{tab:restartdev} gives their development results, recomputed with the registered code.

\begin{table}[t]
\caption{Development results on data seen before (not evidence): the registered policy set of this appendix on the \RstDevSynCategories\ confirmatory categories of Study 2 and on M2AD, three detectors. FPR: final threshold, after an appearance change at 5\% defects. FPR$_{400}$: false alarms actually raised on the 400 items after such a change. BE$_{400}$: balanced error actually made, mean over all conditions with a change. rise: FNR from A to C$_{80}$. FNR$_{\mathrm{D}80}$: a change and 60--80\% defects starting together. restarts: \% of runs with a restart after a change. delay in items, defined as in \cref{app:window}. On the synthetic data FPR and FPR$_{400}$ average the matched, unseen and new shifts, where \cref{app:window} reports the new shifts only.}
\label{tab:restartdev}
\centering\scriptsize\setlength{\tabcolsep}{2.5pt}
\resizebox{\textwidth}{!}{% Generated by claude_ext/v8_report.py
\begin{tabular}{@{}l ccccccccc ccccccccc@{}}
\toprule
 & \multicolumn{9}{c}{Synthetic shifts, data of Study 2 (14 categories)} & \multicolumn{9}{c}{M2AD} \\
\cmidrule(lr){2-10}\cmidrule(l){11-19}
Policy & WBE & OD & FPR & FPR$_{400}$ & BE$_{400}$ & rise$_{\mathrm{C}80}$ & FNR$_{\mathrm{D}80}$ & restarts & delay & WBE & OD & FPR & FPR$_{400}$ & BE$_{400}$ & rise$_{\mathrm{C}80}$ & FNR$_{\mathrm{D}80}$ & restarts & delay \\
\midrule
Fixed source quantile & 31.0 & 22.6 & 24.1 & 24.0 & 30.1 & $+0.0$ & 33.7 & -- & -- & 48.0 & 81.0 & 86.6 & 87.1 & 48.6 & $+0.0$ & 9.3 & -- & -- \\
Rolling quantile & 46.6 & 24.7 & 4.1 & 3.6 & 37.4 & $+38.5$ & 91.5 & -- & 40 & 48.3 & 11.4 & 5.4 & 10.3 & 48.3 & $+16.3$ & 93.0 & -- & 104 \\
Tail anchor, $r{=}.05$ & 29.6 & 9.5 & 3.9 & 8.9 & 29.3 & $+3.5$ & 56.6 & -- & 136 & 46.8 & 19.3 & 20.9 & 41.4 & 47.7 & $+4.8$ & 75.3 & -- & 136 \\
LSA (scale, every update) & 38.9 & 16.4 & 4.7 & 6.6 & 32.4 & $+26.2$ & 76.9 & -- & 56 & 47.6 & 10.5 & 7.0 & 26.6 & 48.7 & $+13.9$ & 89.7 & -- & 136 \\
CTA, $W{=}32$ & 29.9 & 9.7 & 3.5 & 5.5 & 29.4 & $+3.5$ & 57.3 & -- & 40 & 47.0 & 18.5 & 19.9 & 25.9 & 47.1 & $+4.3$ & 76.5 & -- & 40 \\
CTA & 28.9 & 9.4 & 3.9 & 9.5 & 29.3 & $+1.7$ & 54.7 & -- & 136 & 46.8 & 21.5 & 23.2 & 43.9 & 47.6 & $+3.5$ & 72.8 & -- & 136 \\
\midrule
\textbf{CTA-R} & 28.9 & 9.4 & 3.9 & 6.7 & 28.8 & $+1.7$ & 54.7 & 30 & 72 & 46.8 & 21.5 & 23.2 & 29.3 & 46.9 & $+3.5$ & 72.8 & 89 & 40 \\
\textbf{CTA-RS} & 30.3 & 9.9 & 4.9 & 7.5 & 29.3 & $+1.6$ & 56.9 & 30 & 72 & 47.2 & 13.2 & 12.6 & 21.1 & 48.0 & $+3.6$ & 84.7 & 89 & 104 \\
CTA-RS (pre) & 32.0 & 10.9 & 4.5 & 7.2 & 29.6 & $+1.8$ & 61.3 & 30 & 72 & 47.1 & 10.8 & 9.5 & 17.6 & 48.0 & $+3.6$ & 87.1 & 89 & 72 \\
\midrule
Labelled oracle (diagnostic) & 28.8 & 0.0 & 5.4 & -- & -- & $+0.0$ & 52.3 & -- & -- & 47.3 & 0.0 & 5.0 & -- & -- & $+0.0$ & 89.7 & -- & -- \\
\bottomrule
\end{tabular}
}
\end{table}

\paragraph{Confirmation data.} MPDD~\citep{jezek2021mpdd} has six categories of metal parts. It takes the protocol of Study 2: the same role rule, the twelve photometric shifts and the ten conditions. Its pools are small: 13--16 normal and 7--36 defective images per category in the audit set, and as many in the stream pool. RobustAD~\citep{pemula2025robustad} records two objects, a circuit board and a metal part, under the training condition and under \RstRobChanges\ changes: lighting, white balance, shadow, position, rotation, scale and background. It takes the protocol of Study 3 with one unit per object: memory bank and calibration from the training images, the pre-change stream from the test set recorded under the training condition, and every other test set as a target (30--60 normal and 20--45 defective images per half). A test set may pool two or three recorded settings, such as the light of three times of day. Neither dataset had been scored in this project. In a separate project other detector configurations had been scored on both for a different question. From it we knew their image AUROC on changed views (about 0.76 on RobustAD and 0.84--0.86 on MPDD) and that a fixed threshold loses its false-positive rate on RobustAD. MVTec AD~2 was considered and left out before any score, because its public test set has at most 12 normal images per lighting condition. The detectors are the three of the studies with unchanged recipes; PaDiM is reported separately. For the four frozen policies every run was also replayed by the frozen runner of Study 2 or 3, with results identical up to floating-point rounding (\RstMpddRunsChecked\ and \RstRobRunsChecked\ policy runs over the four detectors).

\paragraph{Predictions.} Five concern CTA-R on each dataset (R1--R5 in \cref{tab:restarthyp}): it raises fewer false alarms in the items after a change, it ends where CTA ends, it keeps CTA's invariance to a burst, it does not restart without a change, and it makes fewer errors over the conditions with a change. Five concern CTA-RS: its mean FPR after a change is closer to 5\%, it is closer to the oracle on the recorded changes, and as invariant as CTA when nothing changes, and it pays for this when a burst starts with the change (S4) and in the worst case (S5). The bootstrap resamples the six categories on MPDD. RobustAD has two objects, so it resamples the recorded changes within each; tests on conditions without a change (R3, R4, S3) then have no interval.

\begin{table}[t]
\caption{The eighteen predictions of the restart study, fixed before any score of MPDD or RobustAD existed. Differences in points with paired bootstrap 95\% intervals (2{,}000 resamples of the categories; on RobustAD of the recorded changes within each object). \checkmark: supported by the point estimate. The development columns show the same quantities on the data the policies were explored on.}
\label{tab:restarthyp}
\centering\scriptsize\setlength{\tabcolsep}{3pt}
\resizebox{\textwidth}{!}{% Generated by claude_ext/v8_report.py
\begin{tabular}{@{}l cc cc@{}}
\toprule
 & \multicolumn{2}{c}{Confirmation (untouched data)} & \multicolumn{2}{c}{Development (data seen before)} \\
\cmidrule(lr){2-3}\cmidrule(l){4-5}
Prediction (points) & MPDD & RobustAD & Study 2 data & M2AD \\
\midrule
R1. realised FPR after a change: CTA-R $-$ CTA $<0$ & $-0.4$ [$-0.9$, $-0.1$] \checkmark & $-13.4$ [$-18.0$, $-8.9$] \checkmark & $-2.9$ [$-4.2$, $-1.7$] & $-14.6$ [$-16.9$, $-12.1$] \\
R2. $|$WBE: CTA-R $-$ CTA$|\le 0.5$ & $+0.0$ [$+0.0$, $+0.0$] \checkmark & $+0.0$ [$+0.0$, $+0.0$] \checkmark & $+0.0$ [$+0.0$, $+0.0$] & $+0.0$ [$+0.0$, $+0.0$] \\
R3. FNR rise A$\to$C$_{80}$: CTA-R $-$ CTA $\le +0.5$ & $+0.0$ [$+0.0$, $+0.0$] \checkmark & $+0.0$ \checkmark & $+0.0$ [$+0.0$, $+0.0$] & $+0.0$ [$+0.0$, $+0.0$] \\
R4. false restarts of CTA-R $\le 2\%$ of runs & 0.0\% [0.0, 0.0] \checkmark & 0.0\% \checkmark & 0.2\% [0.0, 0.4] & 0.0\% [0.0, 0.1] \\
R5. realised balanced error, change conditions: CTA-R $-$ CTA $<0$ & $+0.3$ [$+0.1$, $+0.6$] $\times$ & $-0.1$ [$-0.6$, $+0.5$] \checkmark & $-0.5$ [$-1.2$, $+0.0$] & $-0.7$ [$-1.1$, $-0.4$] \\
\midrule
S1. $|$FPR after a change $-5|$: CTA-RS $-$ CTA $<0$ & $-0.5$ [$-0.8$, $-0.2$] \checkmark & $-3.7$ [$-11.4$, $+1.7$] \checkmark & $-1.0$ [$-1.5$, $+1.1$] & $-10.6$ [$-16.4$, $-4.3$] \\
S2. OD: CTA-RS $-$ CTA $<0$ & -- & $-4.5$ [$-10.8$, $+1.1$] \checkmark & -- & $-8.3$ [$-13.4$, $-3.2$] \\
S3. FNR rise A$\to$C$_{80}$: CTA-RS $-$ CTA $\le +0.5$ & $+0.0$ [$+0.0$, $+0.0$] \checkmark & $+0.0$ \checkmark & $+0.0$ [$+0.0$, $+0.0$] & $+0.0$ [$+0.0$, $+0.1$] \\
S4. FNR in D$_{80}$: CTA-RS $-$ CTA $>0$ (predicted cost) & $+3.1$ [$+0.3$, $+5.8$] \checkmark & $+3.8$ [$-0.6$, $+10.2$] \checkmark & $+2.2$ [$-0.2$, $+5.6$] & $+12.0$ [$+4.3$, $+19.6$] \\
S5. WBE: CTA-RS $-$ CTA $>0$ (predicted cost) & $+0.5$ [$-0.8$, $+1.4$] \checkmark & -- & $+1.4$ [$+0.1$, $+2.8$] & -- \\
\bottomrule
\end{tabular}
}
\end{table}

\begin{table}[t]
\caption{Confirmation on untouched data, three detectors. Columns as in \cref{tab:restartdev}; WBE and OD over ten conditions on MPDD and six on RobustAD.}
\label{tab:restart}
\centering\scriptsize\setlength{\tabcolsep}{2.5pt}
\resizebox{\textwidth}{!}{% Generated by claude_ext/v8_report.py
\begin{tabular}{@{}l ccccccccc ccccccccc@{}}
\toprule
 & \multicolumn{9}{c}{MPDD, synthetic shifts (6 categories)} & \multicolumn{9}{c}{RobustAD, 11 recorded changes} \\
\cmidrule(lr){2-10}\cmidrule(l){11-19}
Policy & WBE & OD & FPR & FPR$_{400}$ & BE$_{400}$ & rise$_{\mathrm{C}80}$ & FNR$_{\mathrm{D}80}$ & restarts & delay & WBE & OD & FPR & FPR$_{400}$ & BE$_{400}$ & rise$_{\mathrm{C}80}$ & FNR$_{\mathrm{D}80}$ & restarts & delay \\
\midrule
Fixed source quantile & 22.5 & 18.4 & 15.3 & 18.0 & 21.3 & $+0.0$ & 25.8 & -- & -- & 42.9 & 72.5 & 79.9 & 79.9 & 43.2 & $+0.0$ & 6.0 & -- & -- \\
Rolling quantile & 44.5 & 27.2 & 3.2 & 1.8 & 32.1 & $+49.7$ & 88.9 & -- & 40 & 48.8 & 35.8 & 5.4 & 8.2 & 46.4 & $+53.6$ & 92.1 & -- & 88 \\
Tail anchor, $r{=}.05$ & 28.6 & 14.3 & 1.7 & 4.9 & 25.9 & $+6.5$ & 55.8 & -- & 104 & 40.1 & 14.3 & 15.1 & 34.9 & 42.3 & $+8.7$ & 67.2 & -- & 136 \\
LSA (scale, every update) & 44.5 & 27.2 & 3.2 & 5.9 & 28.5 & $+41.8$ & 88.9 & -- & 56 & 44.7 & 31.1 & 6.0 & 20.6 & 43.8 & $+55.2$ & 83.7 & -- & 136 \\
CTA, $W{=}32$ & 29.5 & 15.0 & 1.4 & 3.8 & 27.3 & $+4.9$ & 57.0 & -- & 40 & 40.2 & 14.2 & 14.9 & 21.5 & 42.1 & $+8.4$ & 67.3 & -- & 40 \\
CTA & 28.3 & 14.2 & 1.7 & 5.1 & 25.7 & $+4.1$ & 52.8 & -- & 120 & 40.1 & 16.7 & 17.7 & 37.6 & 42.2 & $+3.7$ & 64.3 & -- & 136 \\
\midrule
\textbf{CTA-R} & 28.3 & 14.2 & 1.7 & 4.6 & 26.0 & $+4.1$ & 52.8 & 16 & 40 & 40.1 & 16.7 & 17.7 & 24.2 & 42.1 & $+3.7$ & 64.3 & 72 & 40 \\
\textbf{CTA-RS} & 28.7 & 13.4 & 2.2 & 5.1 & 25.1 & $+4.1$ & 55.9 & 16 & 40 & 41.7 & 12.2 & 14.0 & 20.4 & 41.8 & $+3.7$ & 68.1 & 72 & 120 \\
CTA-RS (pre) & 29.4 & 13.9 & 2.0 & 4.9 & 25.4 & $+4.1$ & 57.9 & 16 & 40 & 41.8 & 10.4 & 11.3 & 17.5 & 42.0 & $+3.7$ & 72.1 & 72 & 72 \\
\midrule
Labelled oracle (diagnostic) & 22.8 & 0.0 & 3.5 & -- & -- & $+0.0$ & 41.0 & -- & -- & 41.0 & 0.0 & 5.5 & -- & -- & $+0.0$ & 76.5 & -- & -- \\
\bottomrule
\end{tabular}
}
\end{table}

\begin{table}[t]
\caption{Point estimates of the tested differences (points) per detector, for PaDiM, and for the two subgroups of RobustAD that the design fixed from the file names. restarts: \% of runs with a restart after a change. WBE: CTA-RS $-$ CTA, which was not a test on RobustAD.}
\label{tab:restartdetail}
\centering\scriptsize\setlength{\tabcolsep}{4pt}
\resizebox{\textwidth}{!}{% Generated by claude_ext/v8_report.py
\begin{tabular}{@{}l cccccc ccccccc@{}}
\toprule
 & \multicolumn{6}{c}{MPDD} & \multicolumn{7}{c}{RobustAD} \\
\cmidrule(lr){2-7}\cmidrule(l){8-14}
 & restarts & R1 & R5 & S1 & S4 & S5 & restarts & R1 & R5 & S1 & S2 & S4 & WBE \\
\midrule
Three detectors (as tested) & 16 & $-0.4$ & $+0.3$ & $-0.5$ & $+3.1$ & $+0.5$ & 72 & $-13.4$ & $-0.1$ & $-3.7$ & $-4.5$ & $+3.8$ & $+1.7$ \\
\midrule
RN18-lite & 6 & $+0.0$ & $+0.2$ & $-0.1$ & $+0.3$ & $-0.7$ & 72 & $-12.2$ & $-0.4$ & $-4.4$ & $-5.7$ & $+3.0$ & $+1.2$ \\
WRN50-lite & 24 & $-0.6$ & $+0.4$ & $-1.0$ & $+6.3$ & $+2.4$ & 68 & $-13.3$ & $+0.1$ & $-4.7$ & $-4.6$ & $+7.1$ & $+2.4$ \\
PatchCore & 19 & $-0.7$ & $+0.3$ & $-0.4$ & $+2.8$ & $-0.3$ & 75 & $-14.7$ & $+0.0$ & $-2.1$ & $-3.2$ & $+1.2$ & $+1.3$ \\
\midrule
PaDiM & 0 & $+0.0$ & $+0.0$ & $+0.0$ & $+0.1$ & $+0.0$ & 83 & $-13.8$ & $-0.1$ & $-15.0$ & $-14.5$ & $+18.2$ & $+0.4$ \\
\midrule
Changes of the light (4), three detectors & -- & -- & -- & -- & -- & -- & 50 & $-8.9$ & $+0.2$ & $-3.6$ & $-3.4$ & $+2.5$ & $+1.2$ \\
Other changes (7), three detectors & -- & -- & -- & -- & -- & -- & 76 & $-15.5$ & $-0.5$ & $+0.1$ & $-2.7$ & $+1.7$ & $+1.5$ \\
\bottomrule
\end{tabular}
}
\end{table}

\begin{figure}[t]
\centering
\includegraphics[width=\textwidth]{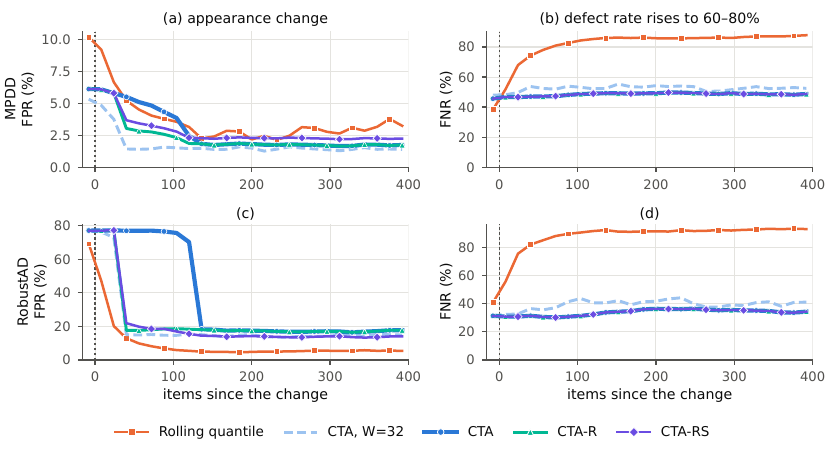}
\caption{Confirmation data: audit error of the current threshold, averaged over categories or recorded changes, seeds and the three detectors. (a, c) FPR after an appearance change at 5\% defects. (b, d) FNR after the defect rate rises to 60--80\% without an appearance change; there CTA-R and CTA-RS coincide with CTA.}
\label{fig:restart}
\end{figure}

\paragraph{CTA-R: what holds.} \RstConfirmPrimaryHeld\ of the \RstConfirmPrimaryTotal\ predictions hold (\cref{tab:restarthyp}). R2, R3 and R4 hold without variation: the final threshold of CTA-R equals CTA's in every run of both datasets, and no run without a change restarted, so their intervals are degenerate. R4 rests on \RstMpddStillRuns\ such runs on MPDD and \RstRobStillRuns\ on RobustAD; on the synthetic development data \RstDevSynCtaRFalseRestart\% of them restarted. The results that could have come out otherwise are R1 and R5.

On RobustAD the detectors have an audit AUROC of \RstRobAucIn\% under the training condition and \RstRobAucCross\% on average over the changes. The fixed threshold flags \RstRobFixedFprA\% of the normal items before a change and \RstRobFixedFprShift\% after one. CTA-R restarts in \RstRobCtaRRestartShift\% of the runs after a change at 5\% defects, on average \RstRobFirstRestart\ items after it, and the delay of the FPR falls from \RstRobCtaDelay\ to \RstRobCtaRDelay\ items (\cref{fig:restart}c). Over the 400 items after a change CTA raises false alarms on \RstRobCtaRealFpr\% of the normal items and CTA-R on \RstRobCtaRRealFpr\% (R1). On MPDD the synthetic shifts move the scores less: the fixed threshold flags \RstMpddFixedFprShift\% after a shift, CTA-R restarts in \RstMpddCtaRRestartShift\% of the runs, and the realised FPR falls from \RstMpddCtaRealFpr\% to \RstMpddCtaRRealFpr\%.

The gain on RobustAD comes from changes after which the detectors no longer separate. CTA-R restarts in at least half of the runs in \RstRobCellsRestart\ of the \RstRobCells\ combinations of detector and change, and the mean AUROC after the change is \RstRobCellsRestartAuc\% there and \RstRobCellsQuietAuc\% in the others. After the three changes of the metal part that leave the AUROC at 85--93\% the displacement stays below the trigger, and CTA-R is CTA (\cref{tab:restartpairs}). A shorter window is the simpler remedy and removes more of the delay: CTA with $W{=}32$ has a realised FPR of \RstRobCtaShortRealFpr\% on RobustAD and \RstMpddCtaShortRealFpr\% on MPDD. It pays with the invariance that the restart keeps (rise in FNR \RstRobCtaShortRise\ against \RstRobCtaRRise\ points on RobustAD, \RstMpddCtaShortRise\ against \RstMpddCtaRRise\ on MPDD).

\paragraph{CTA-R: what fails.} R5 fails on MPDD and holds on RobustAD only as an average of opposite effects. On MPDD the balanced error actually made over the conditions with a change is \RstMpddCtaRealBe\% for CTA and \RstMpddCtaRRealBe\% for CTA-R, the interval of the difference excludes zero, and the difference is positive in each of the seven conditions. CTA's threshold ends too high there (FPR \RstMpddCtaFprShift\% after a shift, oracle \RstMpddOracleFprShift\%), so reaching it sooner misses defects sooner: the realised FNR after a shift goes from \RstMpddCtaRealFnr\% to \RstMpddCtaRRealFnr\%. On RobustAD the registered difference is \RstRobDiffRFive\ points in favour of CTA-R, with an interval that includes zero. By condition (post hoc) it has two signs. At 5\% defects CTA-R's realised balanced error is \RstRobPostBeBCtaR\% against \RstRobPostBeBCta\% for CTA (\RstRobPostBeB): the false alarms that the restart removes are paid for with missed defects (realised FNR \RstRobCtaRRealFnr\% against \RstRobCtaRealFnr\%), because after these changes the detectors hardly separate. When a burst starts with the change, CTA-R is \RstRobPostBeDAbs\ points lower in both D and D$_{80}$. The restart shortens the time to CTA's threshold. It lowers the error only where that threshold is better than the stale one, and at the base defect rate it was not, on either dataset.

\begin{table}[t]
\caption{RobustAD by recorded change, three detectors, 5\% defects (condition B). AUROC after the change; shift: displacement of the median normal score in calibration MADs; FPR of the final threshold; FPR$_{400}$: false alarms on the 400 items after the change; restarts: \% of runs in which CTA-R restarts; $b$: scale learned by CTA-RS, mean over all runs (1 in a run without a restart) and range of that mean over the three detectors.}
\label{tab:restartpairs}
\centering\scriptsize\setlength{\tabcolsep}{4pt}
\resizebox{\textwidth}{!}{% Generated by claude_ext/v8_report.py
\begin{tabular}{@{}ll cc cccc cc cc@{}}
\toprule
 & & & & \multicolumn{4}{c}{FPR after the change} & \multicolumn{2}{c}{FPR$_{400}$} & & \\
\cmidrule(lr){5-8}\cmidrule(lr){9-10}
Object & Recorded change & AUROC & shift & Fixed & CTA & CTA-RS & oracle & CTA & CTA-R & restarts & $b$ (range) \\
\midrule
MetalParts & lighting & 93.3 & +0.7 & 17.2 & 19.3 & 19.3 & 8.3 & 12.8 & 12.8 & 0 & 1.00 (1.00--1.00) \\
 & position & 85.5 & +2.6 & 42.2 & 19.2 & 18.2 & 2.8 & 19.1 & 18.6 & 7 & 1.02 (1.00--1.05) \\
 & rotation & 88.6 & +3.1 & 42.2 & 22.9 & 21.7 & 6.7 & 20.5 & 20.4 & 7 & 1.02 (1.00--1.07) \\
 & scale & 68.8 & +6.0 & 66.1 & 43.1 & 26.6 & 8.3 & 49.9 & 47.2 & 47 & 1.31 (1.00--1.80) \\
 & background 1 & 53.3 & +16.2 & 100.0 & 12.9 & 2.9 & 2.2 & 45.9 & 26.0 & 100 & 1.52 (1.07--1.75) \\
 & background 2 & 50.0 & +23.7 & 100.0 & 8.2 & 0.0 & 2.2 & 46.9 & 27.6 & 100 & 1.56 (0.82--1.93) \\
\addlinespace[2pt]
PCB & lighting & 34.6 & +8.1 & 98.9 & 2.3 & 3.0 & 5.0 & 35.4 & 12.9 & 100 & 1.01 (0.86--1.25) \\
 & white balance & 57.0 & +8.3 & 99.4 & 2.7 & 10.3 & 3.3 & 34.4 & 11.6 & 100 & 0.83 (0.58--0.95) \\
 & rotation & 45.5 & +9.2 & 100.0 & 2.2 & 11.8 & 7.5 & 34.3 & 10.6 & 100 & 0.64 (0.50--0.84) \\
 & position & 35.4 & +6.3 & 98.3 & 0.0 & 5.5 & 5.0 & 32.2 & 10.8 & 100 & 0.72 (0.57--0.98) \\
 & shadow & 53.9 & +12.6 & 95.8 & 65.2 & 35.3 & 8.3 & 76.9 & 69.0 & 100 & 1.64 (1.21--2.00) \\
\bottomrule
\end{tabular}
}
\end{table}

\paragraph{CTA-RS.} All \RstConfirmSecondaryTotal\ predictions hold in the point estimate, the two costs included. S3 holds as R3 does. Of the other predictions only S1 and S4 on MPDD are supported by their intervals, and S4 is a cost. On RobustAD CTA-RS lowers the FPR after a change from \RstRobCtaFprShift\% to \RstRobCtaRSFprShift\% (oracle \RstRobOracleFprShift\%) and the OD from \RstRobCtaOd\ to \RstRobCtaRSOd, and when a burst starts with the change its FNR is \RstRobCtaRSFnrDx\% against \RstRobCtaFnrDx\%. The intervals of these three differences include zero. Its WBE is \RstRobCtaRSWbe\% against \RstRobCtaWbe\%. That difference was not a test on RobustAD; with the same bootstrap its interval excludes zero (\RstRobPostWbeRS, post hoc), and it is positive for each detector (\cref{tab:restartdetail}). The worst-case cost is thus the one effect of CTA-RS that the eleven changes establish, and the calibration gain is not. In the seven changes that do not concern the light the calibration error does not fall at all (\cref{tab:restartdetail}).

The registered calibration error is that of the mean FPR, in which errors of opposite sign cancel. On MPDD both means are below 5\%, so S1 says only that the mean FPR of CTA-RS is higher (\RstMpddCtaRSFprShift\% against \RstMpddCtaFprShift\%). Taken per category and condition (post hoc), the calibration error is \RstMpddPostCalCellCtaRS\ against \RstMpddPostCalCellCta\ points on MPDD (\RstMpddPostCalCell) and \RstRobPostCalCellCtaRS\ against \RstRobPostCalCellCta\ per recorded change on RobustAD (\RstRobPostCalCell).

The learned scale is not a property of the change alone. Among the \RstRobCellsRestart\ combinations of detector and change with frequent restarts it lies below one in \RstRobCellsScaleBelow\ and above one in \RstRobCellsScaleAbove, it reaches both bounds (\RstRobCellsScaleMin\ and \RstRobCellsScaleMax), and for \RstRobChangesScaleSplit\ changes the detectors disagree on its direction (\cref{tab:restartpairs}). Over all \RstRobCells\ combinations the FPR of CTA-RS is closer to 5\% than CTA's in \RstRobCellsRSCloser, further in \RstRobCellsRSFurther, all on the circuit board, and equal in \RstRobCellsRSEqual. Averaged over the detectors it removes part of CTA's excess false alarms where the scores widen (scale, shadow, background 1), and it overshoots on two changes of the circuit board where CTA's threshold was too high (white balance, rotation). CTA-RS (pre) is closer to the oracle on RobustAD (OD \RstRobCtaRSPreOd) and pays more when a burst starts with the change (FNR \RstRobCtaRSPreFnrDx\%). On MPDD the effects are small (FNR in D$_{80}$ \RstMpddCtaFnrDx\% to \RstMpddCtaRSFnrDx\%, WBE \RstMpddCtaWbe\% to \RstMpddCtaRSWbe\%, with the sign of the WBE difference depending on the detector).

\paragraph{The frozen policies on the new data.} These comparisons were not among the predictions. On RobustAD the result of Study 3 returns with detectors that separate before the change. At 60--80\% defects the rolling quantile's FNR rises by \RstRobQuantRise\ points, the plain tail anchor's by \RstRobTailRise\ and CTA's by \RstRobCtaRise\ (\cref{fig:restart}d shows the first and the last). CTA lowers the FPR after a recorded change from \RstRobFixedFprShift\% to \RstRobCtaFprShift\%. Without a burst the plain tail anchor does better, as on M2AD: its FPR after a change is \RstRobTailFprShift\% (CTA $-$ tail: \RstRobPostFprTail, post hoc) and its OD \RstRobTailOd\ against \RstRobCtaOd. What CTA adds is the smaller rise under a burst and the lower FNR when a burst starts with the change (\RstRobCtaFnrDx\% against \RstRobTailFnrDx\%). The two have the same WBE (\RstRobCtaWbe\%), below the fixed threshold's \RstRobFixedWbe\% and the rolling quantile's \RstRobQuantWbe\% (oracle \RstRobOracleWbe\%). Over the items after a change CTA's realised balanced error is \RstRobCtaRealBe\% and the fixed threshold's \RstRobFixedRealBe\%.

On MPDD CTA is worse than the fixed threshold: its WBE is \RstMpddCtaWbe\% against \RstMpddFixedWbe\% (oracle \RstMpddOracleWbe\%, rolling quantile \RstMpddQuantWbe\%). The synthetic shifts displace the MPDD scores little, and CTA's threshold is too high already without a change (FPR \RstMpddCtaFprA\% and FNR \RstMpddCtaFnrA\%, against \RstMpddFixedFprA\% and \RstMpddFixedFnrA\% for the fixed threshold). The low tail of the test images lies above that of the calibration images, and a tail anchor follows it. This is the too-high error of \cref{sec:real}, here on synthetic shifts. The invariance holds on MPDD as well (rise \RstMpddCtaRise\ points for CTA, \RstMpddTailRise\ for the plain tail anchor and \RstMpddQuantRise\ for the rolling quantile).

\paragraph{PaDiM.} With PaDiM \RstConfirmPadPrimaryHeld\ of the ten predictions on CTA-R and \RstConfirmPadSecondaryHeld\ of the eight on CTA-RS hold in the point estimate (\cref{tab:restartdetail}). On MPDD PaDiM separates poorly (audit AUROC \RstMpddPadAucIn\%) and the shifts hardly move its scores. CTA-R restarts in \RstMpddPadCtaRRestartShift\% of the runs there and coincides with CTA, so R1, R5 and S1 show no difference. On RobustAD PaDiM does not separate after a change (AUROC \RstRobPadAucCross\%). The restart and the scale act as with the memory-bank detectors: the realised FPR after a change falls from \RstRobPadCtaRealFpr\% to \RstRobPadCtaRRealFpr\% with CTA-R, CTA-RS lowers the calibration error from \RstRobPadCtaCalErr\ to \RstRobPadCtaRSCalErr\ points, and its FNR when a burst starts with the change is \RstRobPadCtaRSFnrDx\% against \RstRobPadCtaFnrDx\%. With this detector CTA itself has a higher WBE than the fixed threshold on RobustAD (\RstRobPadCtaWbe\% against \RstRobPadFixedWbe\%, oracle \RstRobPadOracleWbe\%), and the plain tail anchor a lower FPR after a change (\RstRobPadTailFprShift\% against \RstRobPadCtaFprShift\%).

\paragraph{Limits.} The confirmation rests on six small categories and on eleven recorded changes of two objects, and the exploration that preceded it used the data of Studies 2 and 3. The changes are abrupt, and they raise the scores or leave them nearly in place. A change that clearly lowers them, a gradual drift, a second change and a return to the first appearance were not tested; after a return CTA-RS would keep the scale it learned. CTA-RS also absorbs a burst that begins while the window refills, about one window after the change, which no condition here contains. The restart needs a change that lifts every recent score above the old median. In \cref{tab:restartpairs} it is rare at about three calibration MADs, mixed at six and the rule above; smaller changes are followed as slowly as before. Where it fired, the detectors had mostly lost their separation.

\end{document}